\makeatletter
\def\input@path{{./}{../}}
\makeatother
\documentclass[11pt]{article}
\usepackage[a4paper, total={17cm, 25cm}]{geometry}
\usepackage[english]{babel}
\usepackage{graphicx}
\usepackage{amsmath,amssymb,mathtools,bm,etoolbox,bbm,dsfont}
\usepackage{algpseudocode}
\usepackage{cleveref}
\usepackage{mathrsfs}
\usepackage[dvipsnames]{xcolor}
\usepackage{times}
\usepackage{amsthm}
\usepackage{placeins}
\usepackage{url}

\usepackage[authoryear,round]{natbib}

\newenvironment{keywords}
  {\par\small\noindent\textbf{Keywords: }}
  {\par}

\usepackage{tikz}
\usetikzlibrary{arrows.meta,positioning,calc,decorations.pathreplacing,shapes.callouts, fit}
\definecolor{palAction}{RGB}{223,155,53}           % A: warm ochre
\definecolor{palPercept}{RGB}{88,132,106}          % S: dark forest green
\definecolor{palUnlabelled}{RGB}{133,106,126}       % X: deep purple (no type label)
\definecolor{palUnassignedMemory}{RGB}{235,227,239} % L: lavender (side not assigned)
\definecolor{palAgentMemory}{RGB}{237,211,150}    % M, V: pale yellow
\definecolor{palEnvironmentMemory}{RGB}{199,218,205} % Z, W: pale sage
\definecolor{palActionBackground}{RGB}{250,238,217}
\definecolor{palPerceptBackground}{RGB}{228,236,231}
\definecolor{palEdge}{RGB}{88,91,95}              % arrows and node outlines
\definecolor{palMarginalEdge}{RGB}{133,106,126}    % edges induced by marginalization
\definecolor{palMarginalEdgeLight}{RGB}{206,187,214} % secondary induced edges
\definecolor{palAccentEdge}{RGB}{157,194,196}     % highlighted connections
\definecolor{palTimeLabel}{RGB}{133,106,126}
\definecolor{palAuxiliary}{RGB}{235,227,239}      % unclassified auxiliary nodes
\definecolor{fishEnv}{RGB}{78,120,150} 
\definecolor{fishSocial}{RGB}{207,122,26}%{171,104,118}

\colorlet{mred}{palAgentMemory}
\colorlet{mblue}{palAccentEdge}
\colorlet{mgreen}{palEnvironmentMemory}
\colorlet{mgray}{palAuxiliary}
\colorlet{morange}{palAction}
\colorlet{myellow}{palAgentMemory}

\DeclareRobustCommand{\PALMemoryCode}[3][4ex]{%
  \begingroup%
  \providecommand{\PALCodeRounds}{1}%
  \providecommand{\PALCodeTerminalAction}{0}%
  \providecommand{\PALTrimTrailingAgentMemory}{0}%
  \providecommand{\PALCodeActionText}{white}%
  \providecommand{\PALCodePerceptText}{white}%
  \providecommand{\PALCodeCellDraw}{white}%
  \def\palCodeMA{0}\def\palCodeMS{0}%
  \def\palCodeZA{0}\def\palCodeZS{0}%
  \ifstrequal{#2}{A}{\def\palCodeMA{1}}{}%
  \ifstrequal{#2}{S}{\def\palCodeMS{1}}{}%
  \ifstrequal{#2}{AS}{\def\palCodeMA{1}\def\palCodeMS{1}}{}%
  \ifstrequal{#3}{A}{\def\palCodeZA{1}}{}%
  \ifstrequal{#3}{S}{\def\palCodeZS{1}}{}%
  \ifstrequal{#3}{AS}{\def\palCodeZA{1}\def\palCodeZS{1}}{}%
  \pgfmathsetmacro{\palCodeActionX}{0.5*max(\palCodeMA,\palCodeZA)}%
  \pgfmathsetmacro{\palCodeMiddleX}{\palCodeActionX+0.5}%
  \pgfmathsetmacro{\palCodePerceptX}{\palCodeMiddleX+0.5*max(\palCodeMS,\palCodeZS)}%
  \pgfmathsetmacro{\palCodeCycleWidth}{\palCodePerceptX+0.5}%
  \pgfmathtruncatemacro{\palCodeLastRound}{\PALCodeRounds-1}%
  \pgfmathsetmacro{\palCodeTotalWidth}{\PALCodeRounds*\palCodeCycleWidth}%
  \ifnum\PALCodeTerminalAction=1
    \pgfmathsetmacro{\palCodeTotalWidth}{\palCodeTotalWidth+\palCodeMiddleX+0.5*\palCodeMS*(1-\PALTrimTrailingAgentMemory)}%
  \fi
  \begin{tikzpicture}[x=#1,y=#1,baseline=-0.5ex,
    pal code block/.style={draw=\PALCodeCellDraw,line width=0.18pt},
    pal code letter/.style={anchor=center,align=center,
      inner sep=0pt,outer sep=0pt,text=black,
      font=\fontsize{8}{9}\selectfont},
    pal code continuation/.style={pal code letter,text=black!65}]
    \foreach \palCodeRound in {0,...,\palCodeLastRound} {
    \begin{scope}[shift={({\palCodeRound*\palCodeCycleWidth},0)}]
    \path[pal code block,fill=palAction]
      (\palCodeActionX,-0.25) rectangle ({\palCodeActionX+0.5},0.25);
    \path[pal code block,fill=palPercept]
      (\palCodePerceptX,-0.25) rectangle ({\palCodePerceptX+0.5},0.25);
    \node[pal code letter,text=\PALCodeActionText]
      at ({\palCodeActionX+0.25},0) {$A$};
    \node[pal code letter,text=\PALCodePerceptText]
      at ({\palCodePerceptX+0.25},0) {$S$};
    \ifnum\palCodeMA=1
      \path[pal code block,fill=palAgentMemory] (0,0) rectangle (0.5,0.5);
      \node[pal code letter] at (0.25,0.25) {$M$};
    \fi
    \ifnum\palCodeZA=1
      \path[pal code block,fill=palEnvironmentMemory] (0,-0.5) rectangle (0.5,0);
      \node[pal code letter] at (0.25,-0.25) {$Z$};
    \fi
    \ifnum\palCodeMS=1
      \path[pal code block,fill=palAgentMemory]
        (\palCodeMiddleX,0) rectangle ({\palCodeMiddleX+0.5},0.5);
      \node[pal code letter] at ({\palCodeMiddleX+0.25},0.25) {$M$};
    \fi
    \ifnum\palCodeZS=1
      \path[pal code block,fill=palEnvironmentMemory]
        (\palCodeMiddleX,-0.5) rectangle ({\palCodeMiddleX+0.5},0);
      \node[pal code letter] at ({\palCodeMiddleX+0.25},-0.25) {$Z$};
    \fi
    \end{scope}
    }
    \ifnum\PALCodeTerminalAction=1
      \begin{scope}[shift={({\PALCodeRounds*\palCodeCycleWidth},0)}]
      \path[pal code block,fill=palAction]
        (\palCodeActionX,-0.25) rectangle ({\palCodeActionX+0.5},0.25);
      \node[pal code letter,text=\PALCodeActionText] at ({\palCodeActionX+0.25},0) {$A$};
      \ifnum\palCodeMA=1
        \path[pal code block,fill=palAgentMemory] (0,0) rectangle (0.5,0.5);
        \node[pal code letter] at (0.25,0.25) {$M$};
      \fi
      \ifnum\palCodeZA=1
        \path[pal code block,fill=palEnvironmentMemory] (0,-0.5) rectangle (0.5,0);
        \node[pal code letter] at (0.25,-0.25) {$Z$};
      \fi
      \ifnum\palCodeMS=1
      \ifnum\PALTrimTrailingAgentMemory=0
        \path[pal code block,fill=palAgentMemory]
          (\palCodeMiddleX,0) rectangle ({\palCodeMiddleX+0.5},0.5);
        \node[pal code letter] at ({\palCodeMiddleX+0.25},0.25) {$M$};
      \fi
      \fi
      \end{scope}
    \fi
    \node[pal code continuation,anchor=east] at (-0.15,0) {$\cdots$};
    \node[pal code continuation,anchor=west]
      at ({\palCodeTotalWidth+0.15},0) {$\cdots$};
    \path[use as bounding box] (0,-0.5) rectangle (\palCodeTotalWidth,0.5);
  \end{tikzpicture}%
  \endgroup%
}
\DeclareRobustCommand{\PALMemoryWindowCode}[4][5ex]{%
  \begingroup%
  \def\PALCodeRounds{#4}%
  \def\PALCodeTerminalAction{1}%
  \PALMemoryCode[#1]{#2}{#3}%
  \endgroup%
}
\DeclareRobustCommand{\PALOrderedBlocks}[2][3ex]{%
  \begingroup%
  \providecommand{\PALOrderedContinuation}{1}%
  \begin{tikzpicture}[x=#1,y=#1,baseline=-0.5ex,
    pal ordered block/.style={draw=palEdge!0,line width=0.18pt},
    pal ordered letter/.style={inner sep=0pt,outer sep=0pt,text=black,
      font=\fontsize{8}{9}\selectfont}]
    \foreach \palOrderedRole/\palOrderedLabel/\palOrderedLowerLabel
      [count=\palOrderedIndex from 0] in {#2} {%
      \def\palOrderedFill{palUnlabelled}%
      \def\palOrderedY{0}%
      \def\palOrderedText{white}%
      \ifdefstring{\palOrderedRole}{A}{\def\palOrderedFill{palAction}\def\palOrderedText{white}}{}%
      \ifdefstring{\palOrderedRole}{S}{\def\palOrderedFill{palPercept}\def\palOrderedText{white}}{}%
      \ifdefstring{\palOrderedRole}{L}{%
        \def\palOrderedFill{palUnassignedMemory}\def\palOrderedText{black}}{}%
      \ifdefstring{\palOrderedRole}{M}{%
        \def\palOrderedFill{palAgentMemory}\def\palOrderedY{0.5}\def\palOrderedText{black}}{}%
      \ifdefstring{\palOrderedRole}{Z}{%
        \def\palOrderedFill{palEnvironmentMemory}\def\palOrderedY{-0.5}\def\palOrderedText{black}}{}%
      \ifdefstring{\palOrderedRole}{B}{%
        \path[pal ordered block,fill=palAgentMemory]
          (\palOrderedIndex,0) rectangle ({\palOrderedIndex+1},1);
        \path[pal ordered block,fill=palEnvironmentMemory]
          (\palOrderedIndex,-1) rectangle ({\palOrderedIndex+1},0);
        \node[pal ordered letter]
          at ({\palOrderedIndex+0.5},0.5) {$\palOrderedLabel$};
        \node[pal ordered letter]
          at ({\palOrderedIndex+0.5},-0.5) {$\palOrderedLowerLabel$};
      }{%
        \path[pal ordered block,fill=\palOrderedFill]
          (\palOrderedIndex,{\palOrderedY-0.5}) rectangle
          ({\palOrderedIndex+1},{\palOrderedY+0.5});
        \node[pal ordered letter,text=\palOrderedText]
          at ({\palOrderedIndex+0.5},\palOrderedY) {$\palOrderedLabel$};
      }%
      \coordinate (pal ordered end) at ({\palOrderedIndex+1},0);
    }%
    \ifnum\PALOrderedContinuation=1\relax
      \node[pal ordered letter,text=black!65,anchor=east]
        at (-0.15,0) {$\cdots$};
      \node[pal ordered letter,text=black!65,anchor=west]
        at ([xshift=0.15*#1]pal ordered end) {$\cdots$};
    \fi
  \end{tikzpicture}%
  \endgroup%
}

\usepackage{tcolorbox}
\tcbuselibrary{breakable,skins}

\tcbset{
	reusableboxstyle/.style={
		enhanced,
		breakable,
		colback=blue!2,
		colframe=blue!55!black,
		colbacktitle=blue!12,
		coltitle=black,
		fonttitle=\bfseries,
		boxrule=0.7pt,
		arc=1mm,
		left=2mm,
		right=2mm,
		top=1.5mm,
		bottom=1.5mm,
		before skip=1em,
		after skip=1em
	}
}

\newtcolorbox{lbox}[2][]{
	reusableboxstyle,
	title={#2},
	#1
}

\newtheorem{indtheorem}{Theorem}

\newtheorem{inddefinition}{Definition}

\newtheorem{indlemma}{Lemma}

\newtheorem{indproposition}{Proposition}

\newtheorem{indcorollary}{Corollary}

\title{From Actions to Agents: Constructing canonical percept-action loops from causal models}

\author{J. Pazem$^{1,*}$, H. J. Briegel$^{1}$, and L. J. Fiderer$^{1}$ \\
\textit{\small{$^{1}$ University of Innsbruck, Institute for Theoretical Physics, Technikerstraße 21a, A-6020 Innsbruck, Austria}} \\
\small{$^{*}$ josephine.pazem@uibk.ac.at}}

\begin{document}

% Do not stretch display-math spacing on pages shortened by large figures.
\raggedbottom

\maketitle

\begin{abstract}
Characterizing natural and artificial systems in terms of their agential properties is an interdisciplinary challenge. 
Part of the difficulty is that, even for the same observable process, what we regard as the agent 
can depend on the scale of organization we consider and on where we draw the boundary between agent and environment. We therefore ask how alternative agent–environment representations can be constructed and compared. Our proposed framework uses a causal model to specify the behaviour that each representation must reproduce, including how the observable process responds to interventions. Within this framework, the modeller draws the agent–environment boundary by choosing which observable variables to treat as actions. Guided by three modelling principles---action primacy, memory-Markovianity, and causal consistency---we construct every candidate agent as a memory process that generates the selected actions. We show that, for any choice of actions, every finite acyclic reference model admits a canonical percept–action loop representation. We further establish how causal dependencies in the reference model constrain admissible memory architectures and provide an explicit construction for multi-agent models. A conditional independence result links our framework to Markov blanket accounts of individuality. As an example, we vary the choice of action variables in a model of schooling fish to obtain individual and collective descriptions of the same dynamics.
\end{abstract}


\section{Introduction} \label{sec:intro}

Recent advances in artificial intelligence have renewed interest in the conditions under which a
system should be regarded as an agent. Physical and philosophical accounts offer different answers
\citep{barandiaran2009defining, martinelli_taxonomy_2025, steward_whoaretheagents_2026}, with proposed
characterizations emphasizing individuality, normativity, goal-directedness, or adaptivity
\citep{barandiaran2009defining, orseau_agents_2018, kenton2023discovering}.

Applying these criteria presupposes specifying a system to be assessed as a possible agent---a
\emph{candidate-agent}---and its interactions with an environment. A statistical or causal
description of an observable process, however, does not by itself select such a
candidate-agent--environment organization. This work focuses on that prior modelling problem and
asks how such organizational accounts can be constructed systematically.

More specifically, we seek a faithful account of how selected variables of an observable process
can be generated by a candidate-agent's internal mechanisms through interaction with its
environment. Guided by the idea that information from past interactions must be carried forward in
physical states to influence later behaviour, we aim to make this persistence explicit through the
candidate-agent's evolving memory. We express these aims through three modelling principles that
our candidate-agent representations must satisfy:
\begin{enumerate}
	\item \emph{Action primacy.}
	Starting from selected variables, designated as actions, a candidate-agent representation must provide a causal explanation of their generation.
	\item \emph{Memory-Markovianity.}
A candidate-agent's internal dynamics depend causally on past interactions only through its current
memory and current interactions.
	\item \emph{Causal consistency.}
Candidate-agent representations preserve the causal description of the process being explained,
including its responses to interventions.
\end{enumerate}

Building on notions of conservative extension \citep{halpern2016appropriate} and causal consistency
\citep{rubenstein2017causal}, we develop a construction that realizes these principles in the setting
of ordered structural causal models (SCMs)\footnote{The use of deterministic structural equations with
exogenous random variables is a modelling choice that allows
one to represent stochastic dynamics. It entails no commitment
to the view that the behaviour of agents is fundamentally
deterministic \citep[see also p.~264, footnote~3]{pearl2009causality}.}. Once the modeller has selected the variables whose generation a candidate-agent is to explain, its internal memory organization is constructed around this explanatory target. Different candidate-agent organizations can thus be explored and compared as
alternative accounts of the same process. Constructing the internal memory organization around selected variables
contrasts with approaches that specify agent and environment components and their coupling
\citep{beer_dynamical_1995, tishby2010information,ay2014causal}, 
define actions and perceptions relative to chosen spatiotemporal entities \citep{biehl2017action},
or derive percept--action interfaces between given interacting processes \citep{rosas2020causal}.

{Given a fixed initial causal description, our construction offers modelling flexibility in three ways. First, varying the action set 
induces different candidate-agent--environment boundaries. 
Second, for a given choice of actions, the internal architecture of the candidate-agent can be altered by varying the placement of memory variables. Finally, for fixed actions and memory placements, multiple structural mechanisms are compatible with the reference SCM. Because the resulting models are constructed to remain consistent with the initial description, modellers can compare these alternatives and opt for a representation appropriate to their explanatory aims.}

Our contributions are as follows.
We derive a \emph{canonical percept--action loop (PAL) architecture}.
We prove that every finite acyclic reference SCM describing the
observable process admits a conservative realization in this
architecture, for any fixed causal ordering and %nonempty proper action set
choice of actions, after grouping each consecutive block of action
or non-action variables into a single variable.
 The graph structures of established PAL models \citep{ay2014causal, tishby2010information, montufar2015theory} are recovered through suitable restrictions on the reference model and marginalization of memory variables (Table~\ref{tab:pal-two-step-recovery}).
In particular, we identify causal paths that must occur in every PAL realization, clarifying when
restrictions on the PAL architecture impose restrictions on the reference process.

We also extend the framework to \emph{multi-agent modelling} by showing that candidate-agent models
for disjoint action sets and separate memories can be combined into a joint representation of the
same process.  We further connect the framework to \emph{Markov blanket approaches} by showing that,
under suitable conditions on the exogenous background, agent and environment memory histories are
conditionally independent given their interaction history (see Appendix \ref{cor:pal-markov-blanket}).

\par

\section{Construction of candidate-agent models}\label{sec:candidate-agent-construction}

We begin by translating our desiderata for candidate-agents, expressed through the modelling principles in
\Cref{sec:intro}, into the SCM setting
(see Appendix \ref{sec:SCMs} for precise definitions
of the basic SCM concepts and notation used in this work).
Our starting point is a finite acyclic \emph{reference SCM}
$\mathcal M_X$ together with a fixed causal ordering $X_1\prec\cdots\prec X_n$. We call the variables of $\mathcal M_X$ the \emph{reference variables}.

In the context of this work, the causal ordering is naturally interpreted in terms of physical time,
and we sometimes refer to it as a temporal ordering. The mathematical framework does not require
this interpretation. 

\begin{figure}[!t]
\centering
\definecolor{palCompactBordeaux}{RGB}{155,112,112} %128,0,32
\definecolor{palDeepGreen}{RGB}{131,185,146}
\definecolor{palLightOrange}{RGB}{234,190,80}
\definecolor{palDeepPurple}{RGB}{100,125,154} %55,17,84
\resizebox{\linewidth}{!}{%
\begin{tikzpicture}[
  x=1cm,y=1cm,
  hc node/.style={circle,draw=palEdge,line width=0.35pt,
    minimum size=4.5mm,inner sep=0pt,font=\scriptsize},
  hc reference/.style={hc node,fill=palUnlabelled,text=white},
  hc action/.style={hc node,fill=palAction,text=white},
  hc percept/.style={hc node,fill=palPercept,text=white},
  hc agent memory/.style={hc node,fill=palAgentMemory,text=black},
  hc environment memory/.style={hc node,fill=palEnvironmentMemory,text=black},
  hc edge/.style={draw=palEdge!90,line width=0.34pt,
    -{Stealth[length=1.9pt,width=2.1pt]},shorten >=0.4pt,shorten <=0.4pt},
  hc memory edge/.style={hc edge,draw=palMarginalEdge,line width=0.48pt},
  hc title/.style={font=\footnotesize\bfseries,align=center},
  hc frame/.style={rounded corners=1.3mm,line width=1.1pt},
  hc operation/.style={rounded corners=1mm,draw=palCompactBordeaux,
    fill=palCompactBordeaux!12,line width=1.4pt,
    inner xsep=2.5pt,inner ysep=3pt,align=center,
    font=\scriptsize\bfseries},
  hc construction/.style={draw=palCompactBordeaux,line width=0.65pt,
    -{Stealth[length=4pt,width=4.5pt]}},
  hc consistency/.style={draw=palCompactBordeaux,line width=0.65pt,
    rounded corners=1.5mm},
  hc input/.style={rounded corners=1.3mm,draw=palDeepPurple,
    line width=1.1pt,fill=white,align=center,inner xsep=4pt,inner ysep=3pt,
    font=\scriptsize},
  hc input arrow/.style={draw=palDeepPurple!70!black,line width=0.7pt,
    -{Stealth[length=3.5pt,width=4pt]}},
  hc code/.style={rectangle,draw=palEdge!45,line width=0.23pt,
    minimum width=5.3mm,minimum height=3.4mm,inner sep=0pt,
    font=\fontsize{6}{7}\selectfont}
]

% Three tightly cropped panels, read left to right.
\draw[hc frame,draw=palUnlabelled!30] (0,0) rectangle (5,-3.5);
\draw[hc frame,draw=palAction!30] (7.4,0) rectangle (12.6,-3.5);
\draw[hc frame,draw=palPercept!30] (15.4,0) rectangle (22.4,-3.5);
\node[hc title,text=palUnlabelled] at (2.5,-0.24) {Ordered Reference SCM};
\node[hc title,text=palAction] at (10,-0.24) {Ordered SCM with actions};
\node[hc title,text=palPercept] at (18.9,-0.24) {PAL realization};

% Reference DAG: the same thirteen edges as in the original figure.
\node[hc reference] (hr1) at (0.85,-0.79) {$X_1$};
\node[hc reference] (hr2) at (1.30,-1.64) {$X_2$};
\node[hc reference] (hr3) at (2.20,-0.84) {$X_3$};
\node[hc reference] (hr4) at (3.26,-1.30) {$X_4$};
\node[hc reference] (hr5) at (3.42,-2.17) {$X_5$};
\node[hc reference] (hr6) at (2.22,-2.31) {$X_6$};
\path[hc edge]
  (hr1) edge[bend right=16] (hr2)
  (hr1) edge[bend left=18] (hr3)
  (hr1) edge[bend right=7] (hr4)
  (hr1) edge[bend left=4] (hr5)
  (hr2) edge[bend right=7] (hr6)
  (hr2) edge[bend left=16] (hr3)
  (hr2) edge[bend left=4] (hr4)
  (hr2) edge[bend left=8] (hr5)
  (hr3) edge[bend left=18] (hr4)
  (hr3) edge[bend right=18] (hr5)
  (hr3) edge[bend left=2] (hr6)
  (hr4) edge[bend left=12] (hr5)
  (hr5) edge[bend left=18] (hr6);
\foreach \i in {1,...,6} {
  \node[hc code,fill=palUnlabelled,text=white]
    at ({1+0.6*(\i-1)},-3.04) {$X_{\i}$};
}

% Action selection preserves the reference DAG and its causal ordering.
\foreach \i in {1,...,6} {
  \ifodd\i
    \node[hc action] (ho\i) at ({7.90+0.84*(\i-1)},-1.67) {$X_{\i}$};
    \node[hc code,fill=palAction,text=white]
      at ({8.50+0.6*(\i-1)},-3.04) {$X_{\i}$};
  \else
    \node[hc percept] (ho\i) at ({7.90+0.84*(\i-1)},-1.67) {$X_{\i}$};
    \node[hc code,fill=palPercept,text=white]
      at ({8.50+0.6*(\i-1)},-3.04) {$X_{\i}$};
  \fi
}
\path[hc edge]
  (ho1) edge (ho2)
  (ho1) edge[bend left=40] (ho3)
  (ho1) edge[bend right=30] (ho4)
  (ho1) edge[bend left=40] (ho5)
  (ho2) edge[bend right=30] (ho6)
  (ho2) edge (ho3)
  (ho2) edge[bend right=30] (ho4)
  (ho2) edge[bend left=40] (ho5)
  (ho3) edge (ho4)
  (ho3) edge[bend left=30] (ho5)
  (ho3) edge[bend right=30] (ho6)
  (ho4) edge (ho5)
  (ho5) edge (ho6);

% Sparse PAL realization: preserve ownership regions and all original edges.
\begin{scope}[xshift=15.4cm]
\path[rounded corners=1mm,fill=palPerceptBackground!88,
  draw=palEnvironmentMemory,line width=0.45pt]
  (1.4,-1.21) -- (2.5,-1.21) -- (2.5,-1.90)
  -- (3.6,-1.90) -- (3.6,-1.21) -- (4.7,-1.21)
  -- (4.7,-1.90) -- (5.8,-1.90) -- (5.8,-1.21)
  -- (6.9,-1.21) -- (6.9,-2.57) -- (1.4,-2.57) -- cycle;
\path[rounded corners=1mm,fill=palActionBackground!82,
  draw=palAction,line width=0.45pt]
  (0.3,-1.90) -- (0.3,-0.53) -- (5.8,-0.53) -- (5.8,-1.90)
  -- (4.7,-1.90) -- (4.7,-1.21) -- (3.6,-1.21) -- (3.6,-1.90)
  -- (2.5,-1.90) -- (2.5,-1.21) -- (1.4,-1.21) -- (1.4,-1.90) -- cycle;
\node[font=\fontsize{6}{7}\selectfont\bfseries,text=palAction]
  at (1.17,-0.74) {candidate-agent};
\node[font=\fontsize{6}{7}\selectfont\bfseries,text=palPercept]
  at (6.25,-2.39) {environment};
\foreach \i in {1,...,6} {
  \ifodd\i
    \node[hc action] (hc\i) at ({0.85+1.1*(\i-1)},-1.64) {$X_{\i}$};
  \else
    \node[hc percept] (hc\i) at ({0.85+1.1*(\i-1)},-1.64) {$X_{\i}$};
  \fi
}
\node[hc agent memory] (hm3) at (2.50,-0.85) {$M_3$};
\node[hc agent memory] (hm4) at (3.60,-0.85) {$M_4$};
\node[hc agent memory] (hm5) at (4.70,-0.85) {$M_5$};
\node[hc environment memory] (hz4) at (3.60,-2.28) {$Z_4$};
\path[hc edge] (hc1) edge (hc2) (hc5) edge (hc6);
\path[hc memory edge]
  (hc1) edge[bend left=14] (hm3)
  (hc2) edge (hm3)
  (hm3) edge (hc3)
  (hm3) edge (hm4)
  (hc3) edge (hm4)
  (hm4) edge (hm5)
  (hc4) edge (hm5)
  (hm5) edge (hc5)
  (hc1) edge[bend right=18] (hz4)
  (hc2) edge[bend right=12] (hz4)
  (hc3) edge (hz4)
  (hz4) edge (hc4)
  (hz4) edge[bend right=18] (hc6);

% Both memories at position 4 are stacked, not causally linked.
  \begin{scope}[xshift=0.3cm]
\foreach \xx/\lab/\col in {
  0.80/X_1/palAction,1.4/X_2/palPercept,2.6/X_3/palAction,
  3.8/X_4/palPercept,5.0/X_5/palAction,5.6/X_6/palPercept} {
  \node[hc code,fill=\col,text=white] at (\xx,-3.02) {$\lab$};
}
\foreach \xx/\lab in {2.0/M_3,3.2/M_4,4.4/M_5} {
  \node[hc code,fill=palAgentMemory,text=black] at (\xx,-2.84) {$\lab$};
}
\node[hc code,fill=palEnvironmentMemory,text=black] at (3.2,-3.20) {$Z_4$};
  \end{scope}
\end{scope}

% One forward arrow per construction step; input arrows remain dark purple.
\draw[hc construction] (5,-1.67) -- (7.4,-1.67);
\draw[hc construction] (12.6,-1.67) --
  node[midway,hc operation,text width=2.1cm,minimum height=1.45cm,
    font=\footnotesize\bfseries] (hextend)
    {Memory-\\Markovian\\extension}
  (15.4,-1.67);
\node[hc operation,text width=1.8cm,font=\footnotesize\bfseries]
  (hselect) at (6.2,-1.67)
  {Action selection};
\node[hc input,text width=3.1cm] (hactions) at (6.2,0.78)
  {{\bfseries\color{palDeepPurple}Selected actions}\\[1pt]
   {\color{palDeepPurple}$A=\{X_1,X_3,X_5\}$}};
\node[hc input,text width=3.8cm] (hplacement) at (14,0.78)
  {{\bfseries\color{palDeepPurple}Memory placements}\\[1pt]
   {\color{palDeepPurple}$K_M=\{3,4,5\},\quad K_Z=\{4\}$}};
\draw[hc input arrow] (hactions.south) -- (hselect.north);
\draw[hc input arrow] (hplacement.south) -- (hextend.north);

% Conservativity is an undirected condition between the two SCMs.
\draw[hc consistency] (2.5,-3.5) -- (2.5,-4.03)
  -- (18.9,-4.03) -- (18.9,-3.5);
\node[hc operation,text width=2.5cm,font=\footnotesize\bfseries]
  at (10.7,-4.03) {Conservativity};
\end{tikzpicture}%
}
\caption{Construction of a PAL realization.
A PAL realization (right) is constructed from three ingredients: 
an ordered reference SCM (left), a selection of action variables, and memory placements 
for the candidate-agent and environment (top boxes).
The center panel shows the same reference SCM in its fixed causal order,
with selected actions in dark yellow and non-actions in dark green.
Given the memory placements, separate memory-Markovian requirements
for actions and non-actions specify a graph $G$ of permitted causal
dependencies among reference and memory variables. The structural mechanisms must respect 
these dependencies and satisfy causal consistency: structurally marginalizing all memory variables 
must recover the reference SCM (conservativity, bottom connection). The example already alternates actions and non-actions. Such alternation
can always be obtained, if desired,
by consecutive grouping
(Sec.~\ref{sec:action-selection})}.
\label{fig:pal-realization-steps-horizontal-compact}
\end{figure}
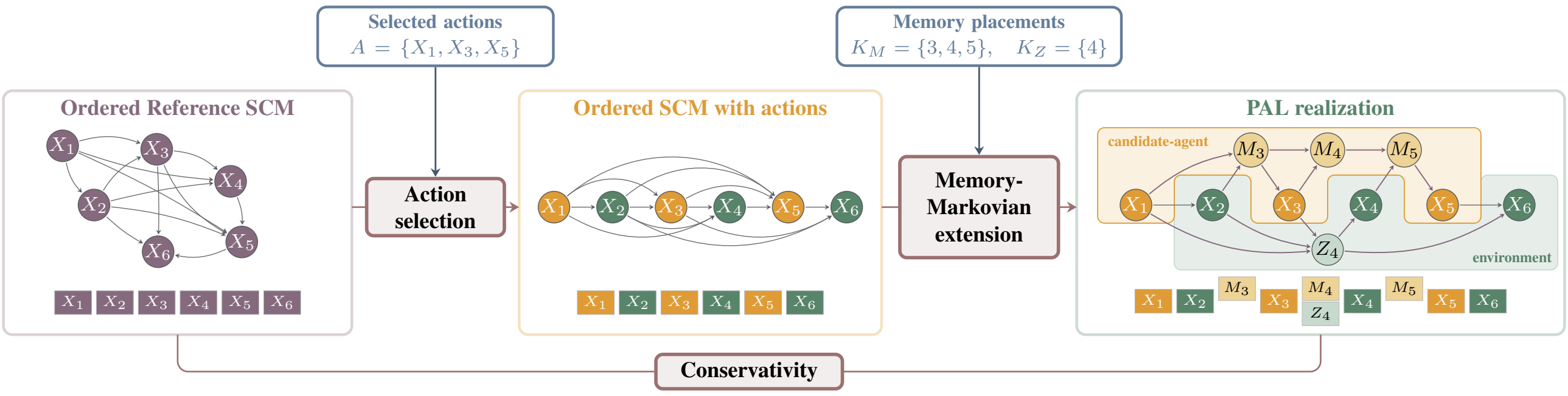

We first construct a candidate agent for one selected set of actions. Applying the same construction to the remaining variables will then supply its environment.
\Cref{fig:pal-realization-steps-horizontal-compact} summarizes the technical
construction: \emph{action selection} (Sec.~\ref{sec:action-selection}), \emph{memory-Markovian
extension} (Sec.~\ref{sec:memory-markovian-extension}), and the requirement of \emph{conservativity}
(Sec.~\ref{sec:conservativity}).
\par

% Compact horizontal alternative to pal_realization_line_inputs_revised.tex.
% The graphs, action selection, and sparse memory placement are unchanged.
% Total drawing aspect ratio is about 4:1; resize with the manuscript linewidth.

\subsection{Action selection and grouping}\label{sec:action-selection}

The modeller may choose any nonempty proper subset $A\subsetneq X$ as the set of action variables.
This \emph{action selection} specifies the variables whose generation the candidate-agent's
mechanisms must explain, in accordance with the principle of action primacy. In the PAL construction for a fixed reference SCM developed below, varying $A$ results in alternative candidate-agent--environment boundaries.
We show in Appendix \ref{sec:Markov-blankets} that previously proposed boundaries, namely Markov blankets \citep{friston2013life, clark_mb_2017, rosas2020causal}, are recovered by our construction.
After action selection, the ordered sequence of
reference variables consists of alternating maximal blocks of action and non-action variables.
\Cref{fig:grouping-memory-extension} illustrates consecutive blocks and groupings, and the subsequent memory-Markovian extension.

We next introduce consecutive grouping as an optional reorganization
of the reference SCM. It is useful for obtaining the alternating
action--non-action form used in the canonical PAL architecture
developed in \Cref{sec:Canonical-PAL-models}.
The construction combines each consecutive block of action or non-action
variables into a single vector-valued variable.
Grouping can also represent composite actions, such as a walk consisting of several steps, or
reflect situations in which variables can only be manipulated together. We define the construction
for arbitrary partitions of $X$, beginning with the notion of a consecutive block.

\begin{definition}[Consecutive block]\label{def:consecutive blocks}
	Let $X=(X_1,\ldots,X_n)$ have a fixed ordering $X_1\prec\cdots\prec X_n$, and let $S\subseteq X$.
	A \emph{consecutive block in $S$} is a set
	\begin{align}
		B=\{X_k:i\leq k\leq j\}\subseteq S,
		\qquad 1\leq i\leq j\leq n.
	\end{align}
	It is \emph{maximal} if it is not properly contained in another consecutive block in $S$.
\end{definition}

In other words, a consecutive block consists of variables in $S$ that follow one another without
gaps in the fixed causal ordering.

\begin{definition}[Consecutive grouping]
	\label{def:grouping}
	Let $\mathcal M_X=(X,E,f,\mathbb P_E)$ be an acyclic SCM with a fixed causal ordering $X_1\prec\cdots\prec X_n$.

	Given a partition $\mathcal B$ of $X$, let $B_1,\ldots,B_m$ be the maximal consecutive blocks
	contained in its members, ordered by the position of their first variable.
The \emph{consecutive grouping of $\mathcal M_X$ with respect to $\mathcal B$} is the SCM
\begin{align}
	\mathcal M_Y := (Y,E,g,\mathbb P_E),
	\qquad Y=(Y_1,\ldots,Y_m),
\end{align}
where $Y_k$ is the vector of variables in $B_k$ and $g$ collects the mechanisms obtained by
recursively evaluating the structural equations of all variables within each block following the
causal ordering.
\end{definition}

The grouped SCM remains acyclic because each mechanism depends only
on preceding blocks and the exogenous context.
The first two panels of
\Cref{fig:grouping-memory-extension} illustrate this operation for
$\mathcal B=\{A,X\setminus A\}$. Consecutive grouping preserves the observational distribution of the reference SCM and its
interventional distributions for perfect interventions on entire blocks. Perfect interventions on only part
of a block, however, are not represented as perfect interventions
in the grouped SCM. Grouping therefore restricts which interventions in the reference
model can be represented as perfect interventions in the grouped SCM.

\subsection{Memory-Markovian extension}\label{sec:memory-markovian-extension}

We represent internal generating mechanisms by extending the reference SCM with memory variables,
following the approach of \citet{halpern2016appropriate}. We formalize the principle of
memory-Markovianity by specifying memory placements and restricting the permitted causal parents.

\begin{definition}[Extension]

	\label{def:extension}
	Let $\mathcal M_X=(X,E,f,\mathbb P_E)$ and	$\mathcal M_Y=(Y,E,g,\mathbb P_E)$ be acyclic SCMs.

	We call $\mathcal M_Y$ an \emph{extension}	of $\mathcal M_X$ over $L$ if $Y=(X,L)$,	where $X$ and $L$ are disjoint.

\end{definition}

An extension introduces auxiliary endogenous variables and specifies mechanisms on the enlarged
variable set. We will specify the positions
of these auxiliary variables in the causal ordering through a
\emph{memory placement}. Their allowed dependencies and the preservation
requirement are imposed separately below.

\begin{definition}[Memory placement]
	\label{def:memory-placement}
	Let $\mathcal M_X$ be an acyclic SCM with a fixed causal ordering
	$X_1\prec\cdots\prec X_n$, and let $I=\{1,\ldots,n\}$.
	A \emph{memory placement} is a subset $K\subseteq I$, specifying variables
	$L_K=(L_i)_{i\in K}$. Its \emph{associated ordering} $\prec_K$ is obtained from the causal ordering
	of $X$ by inserting $L_i$ immediately before $X_i$ for each $i\in K$. A memory placement is said to
	be \emph{full} if $K=I$.
\end{definition}

The auxiliary variables $L_K$ represent memory at the chosen positions. We call the extended
version of the ordering notation a \emph{memory placement code}.
The right-hand panel of \Cref{fig:grouping-memory-extension} includes such a code.
The examples below distinguish full placement from a restricted placement with fewer memory
variables. Some memory placements may reflect modelling goals better than others.

\begingroup
\def\PALOrderedContinuation{0}
\begin{center}
\begin{tabular}{@{}ll@{}}
  Causal ordering of $X$: &
    \PALOrderedBlocks{X/{X_1},X/{X_{2}},X/{X_{3}},X/{X_{4}}}\\[4pt]
  Full memory placement $K= I$: &
    \PALOrderedBlocks{L/{L_1},X/{X_1},L/{L_{2}},X/{X_{2}},L/{L_{3}},X/{X_{3}},L/{L_{4}},X/{X_{4}}}\\[4pt]
  Restricted memory placement $K\subset I$: &
    \PALOrderedBlocks{L/{L_{1}},X/{X_1},X/{X_{2}},X/{X_{3}},L/{L_{4}},X/{X_4}}
\end{tabular}
\end{center}
\endgroup

For a chosen memory placement, memory-Markovianity restricts the endogenous parents of the selected
variables and memory variables. The transition from the middle to the right-hand
panel of \Cref{fig:grouping-memory-extension} illustrates this restriction.

\begin{definition}[Memory-Markovian extension]
	\label{def:memory-markovian-extension}
	\label{def:memory-markovian-extension-generalized}
	Let $\mathcal M_X=(X,E,f,\mathbb P_E)$ be an acyclic SCM with a fixed causal ordering
	$X_1\prec\cdots\prec X_n$, let $K\subseteq I$ be a memory placement, and let $A\subseteq X$.

An extension $\mathcal M_Y$ of $\mathcal M_X$ over $L_K$ is \emph{memory-Markovian for $A$ at
memory placement $K$} if $\prec_K$ is a causal ordering of $\mathcal M_Y$ and
	\begin{align} \label{eq:memory-markov-parents}
		\operatorname{pa}_{\mathcal M_Y}(V)
		\subseteq \{L_j\}\cup\{X_i:L_j\prec_K X_i\prec_K V\}
	\end{align}
	for every $V\in A\cup L_K$ with most recent preceding memory variable $L_j$.
	If no memory precedes $V$, all preceding reference variables are permitted parents.
\end{definition}

% Three-step construction combining consecutive grouping and a
% memory-Markovian extension in one consistent example.
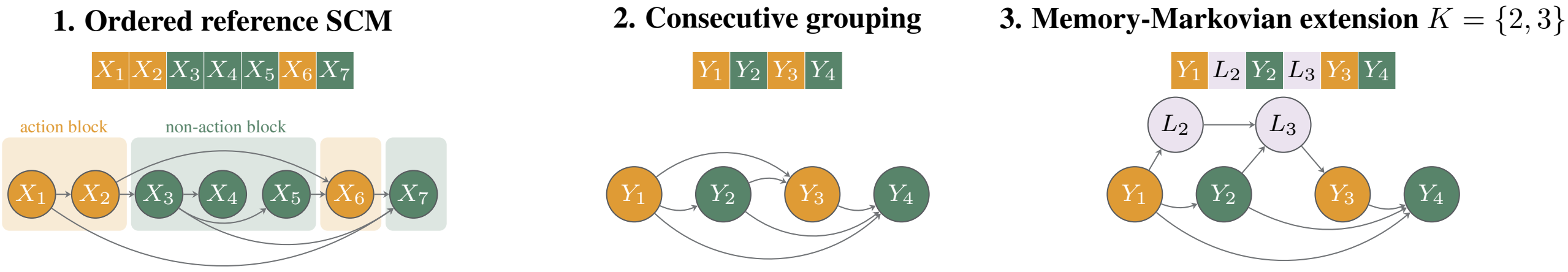
\begin{figure}[!t]
\centering
\resizebox{\linewidth}{!}{%
\begin{tikzpicture}[
  x=1cm,
  y=1cm,
  >=Stealth,
  process node/.style={circle,draw=palEdge,line width=0.42pt,
    minimum size=5.6mm,inner sep=0pt,font=\scriptsize,text=white},
  action node/.style={process node,fill=palAction},
  nonaction node/.style={process node,fill=palPercept},
  memory node/.style={process node,fill=palUnassignedMemory,text=black},
  block/.style={rounded corners=2.5pt,line width=0.55pt,
    fill opacity=0.20,draw opacity=0.75},
  graph edge/.style={draw=palEdge!85,
    -{Stealth[length=2pt,width=2.4pt]},line width=0.42pt},
  process arrow/.style={draw=palMarginalEdge,
    -{Stealth[length=5.5pt,width=6.5pt]},line width=1.7pt},
  process label/.style={rounded corners=1mm,draw=palMarginalEdge,
    fill=palMarginalEdge!10,line width=0.7pt,align=center,
    inner xsep=3pt,inner ysep=2.5pt,font=\scriptsize\bfseries,
    text=black},
  panel title/.style={font=\small\bfseries,align=center,text=black}
]
\def\PALOrderedContinuation{0}

% Step 1: ordered reference SCM and its maximal action/non-action blocks.
\path[block,fill=palAction] (-0.30,-0.43) rectangle (1.17,0.67);
\path[block,fill=palPercept] (1.22,-0.43) rectangle (3.4,0.67);
\path[block,fill=palAction] (3.45,-0.43) rectangle (4.17,0.67);
\path[block,fill=palPercept] (4.22,-0.43) rectangle (4.94,0.67);

\node[action node]    (x1) at (0.05,0) {$X_1$};
\node[action node]    (x2) at (0.80,0) {$X_2$};
\node[nonaction node] (x3) at (1.55,0) {$X_3$};
\node[nonaction node] (x4) at (2.30,0) {$X_4$};
\node[nonaction node] (x5) at (3.05,0) {$X_5$};
\node[action node]    (x6) at (3.80,0) {$X_6$};
\node[nonaction node] (x7) at (4.55,0) {$X_7$};

\draw[graph edge] (x1) -- (x2);
\draw[graph edge] (x1) to[bend right=35] (x7);
\draw[graph edge] (x2) -- (x3);
\draw[graph edge] (x2) to[bend left=30] (x6);
\draw[graph edge] (x3) -- (x4);
\draw[graph edge] (x3) to[bend right=35] (x5);
\draw[graph edge] (x3) to[bend right=35] (x7);
\draw[graph edge] (x5) -- (x6);
\draw[graph edge] (x6) -- (x7);

\node[panel title] at (2.30,2.05) {1. Ordered reference SCM};
\node[inner sep=0pt] at (2.30,1.46) {%
  \PALOrderedBlocks[2.55ex]{A/X_1/,A/X_2/,S/X_3/,S/X_4/,
    S/X_5/,A/X_6/,S/X_7/}};
\node[font=\fontsize{6}{7}\selectfont,text=palAction] at (0.43,0.8)
  {action block};
\node[font=\fontsize{6}{7}\selectfont,text=palPercept] at (2.34,0.8)
  {non-action block};

% Step 2: consecutive grouping into alternating vector-valued variables.
\node[action node,minimum size=6.5mm]    (y1) at (7.15,0) {$Y_1$};
\node[nonaction node,minimum size=6.5mm] (y2) at (8.20,0) {$Y_2$};
\node[action node,minimum size=6.5mm]    (y3) at (9.25,0) {$Y_3$};
\node[nonaction node,minimum size=6.5mm] (y4) at (10.30,0) {$Y_4$};

\draw[graph edge] (y1) to[bend right=24] (y2);
\draw[graph edge] (y1) to[bend left=38] (y3);
\draw[graph edge] (y1) to[bend right=43] (y4);
\draw[graph edge] (y2) to[bend left=24] (y3);
\draw[graph edge] (y2) to[bend right=38] (y4);
\draw[graph edge] (y3) to[bend right=24] (y4);

\node[panel title] at (8.72,2.05) {2. Consecutive grouping};
\node[inner sep=0pt] at (8.72,1.46) {%
  \PALOrderedBlocks[2.55ex]{A/Y_1/,S/Y_2/,A/Y_3/,S/Y_4/}};

% Step 3: memory-Markovian extension at placement K={3} for the action set.
\node[action node,minimum size=6.5mm]    (z1) at (13.05,0) {$Y_1$};
\node[memory node,minimum size=6.5mm]    (l2) at (13.53,0.82) {$L_2$};
\node[nonaction node,minimum size=6.5mm] (z2) at (14.10,0) {$Y_2$};
\node[action node,minimum size=6.5mm]    (z3) at (15.50,0) {$Y_3$};
\node[nonaction node,minimum size=6.5mm] (z4) at (16.55,0) {$Y_4$};
\node[memory node,minimum size=6.5mm]    (l3) at (14.8,0.82) {$L_3$};

% \draw[graph edge] (z1) to[bend left=22] (z2);
\draw[graph edge] (z1) to[bend right=20] (z2);
\draw[graph edge] (z1) -- (l2);
% \draw[graph edge] (l2) -- (z2);
\draw[graph edge] (l2) -- (l3);
% \draw[graph edge] (z1) to[bend left=28] (l3);
\draw[graph edge] (z2) -- (l3);
\draw[graph edge] (l3) -- (z3);
\draw[graph edge] (z1) to[bend right=40] (z4);
\draw[graph edge] (z2) to[bend right=28] (z4);
\draw[graph edge] (z3) to[bend right=22] (z4);

\node[panel title] at (14.80,2.05) {3. Memory-Markovian extension $K = \{2,3\}$};
\node[inner sep=0pt] at (14.80,1.46) {%
  \PALOrderedBlocks[2.55ex]{A/Y_1/,L/L_2,S/Y_2/,L/L_3/,A/Y_3/,S/Y_4/}};

\end{tikzpicture}%
}
\caption{Left: \textit{Consecutive blocks.} Maximal
consecutive action and non-action blocks are identified in the selected causal ordering for a choice of action variables. Middle: \textit{Consecutive grouping.} 
Each block is replaced by one vector-valued variable, producing an alternating action--non-action
ordering. Right: \textit{Memory-Markovian extension.} The grouped SCM is extended to be memory-Markovian for
$A_Y=\{Y_1,Y_3\}$ at memory placement $K=\{2,3\}$.}
\label{fig:grouping-memory-extension}
\end{figure}

	These restrictions implement memory-Markovianity by only permitting endogenous parents that are the
	most recent preceding memory and the reference variables occurring since that memory. Before the
	first memory, all preceding reference variables remain permissible. Thereby, the memory makes
	explicit how information from earlier interactions persists over time.  The restrictions specify allowed
	causal dependencies but leave the mechanisms undetermined. Recovery of the reference SCM is imposed
	separately through conservativity in the following subsection.

\subsection{Conservativity}\label{sec:conservativity}

We express our modelling principle of causal consistency through \emph{conservativity}, that is, structurally
marginalizing the auxiliary variables must recover the reference SCM. We first define the
structural marginalization.

\begin{definition}[Structural marginalization of an SCM]
	Let
	\begin{align}
		\mathcal M_Y
		=
		(Y,E,g,\mathbb P_E)
	\end{align}
	be an acyclic SCM with endogenous variables $Y=(X,L)$, where $X$ and $L$ are disjoint collections of variables.

	For each $X_i\in X$, recursively substitute the structural mechanisms of variables in $L$ into the
	structural mechanism $g_i$ of $X_i$ until no variable in $L$ remains. Denote the resulting mechanism
	by $g_i^X$ and write $g^X=(g_i^X)_{X_i\in X}$.

	The \emph{$X$-marginal} of $\mathcal M_Y$ is the SCM
	\begin{align}
		\mathcal M_Y^X
		:=
		(X,E,g^X,\mathbb P_E).
	\end{align}
\end{definition}

This definition is adapted from \citet[Definition~5.3]{bongers2021foundations}. Structural
marginalization is well-defined for acyclic SCMs and is associative,i.e., eliminating disjoint
collections successively yields the same SCM as eliminating their union
\citet[Proposition~5.4]{bongers2021foundations}. We use structural
marginalization to define conservative extensions,
adapting \citet{halpern2016appropriate}.

\begin{definition}[Conservative extension]
	\label{def:conservative extension}
	Let $\mathcal M_X=(X,E,f,\mathbb P_E)$ be an acyclic SCM and
	$\mathcal M_Y=(Y,E,g,\mathbb P_E)$ be an extension of $\mathcal{M}_X$ over $L$.
	The extension is \emph{conservative} if
	\begin{align}
		\mathcal M_Y^X=\mathcal M_X.
		\label{eq:conservative_extension}
	\end{align}
\end{definition}

Conservativity requires that recursively substituting the mechanisms
of the auxiliary variables recovers every
reference mechanism. It therefore preserves the reference model's predictions under perfect
interventions on reference variables \citep[Theorem~5.6]{bongers2021foundations}. If consecutive grouping has been applied first, these interventions
act on whole blocks of the reference variables.

\subsection{Candidate-agent models and their composition}\label{sec:candidate-agent-models}

A selected action set and a conservative memory-Markovian extension together specify a candidate-agent model.

\begin{definition}[Candidate-agent model]
	\label{def:candidate-agent}
	A \emph{candidate-agent model} for the selected action set
    $A\subseteq X$ is a conservative memory-Markovian extension of
	$\mathcal M_X$ for $A$ over memory variables $L$. The variables $A\cup L$, together with their
	structural mechanisms, constitute a \emph{candidate-agent for $A$}.
\end{definition}

Candidate-agents can be constructed in a modular fashion with respect to pairwise disjoint action sets, using disjoint memory sets. The resulting
candidate-agents can be combined in a joint model allowing the
framework to accommodate multi-agent settings. The following
proposition establishes this modularity of the candidate-agent construction
(proof in Appendix~\ref{proof:prop_composition_agents}).

\begin{proposition}[Composition and modularity of candidate-agents]
	\label{prop:candidate-agent-composition}
        Fix an acyclic reference SCM $\mathcal M_X$ and a causal ordering.
    Let $\mathcal N_1,\ldots,\mathcal N_r$ be candidate-agent models
    of $\mathcal M_X$ with respect to this ordering, with pairwise
    disjoint action sets $A_i\subseteq X$ and pairwise disjoint
    memory sets $M^{(i)}$.

	For each $J\subseteq\{1,\ldots,r\}$, put $M_J:=\bigcup_{i\in J}M^{(i)}$.
	Define $\mathcal P_J$ on $X\cup M_J$ by taking the mechanisms for $A_i\cup M^{(i)}$ from
	 $\mathcal N_i$ for each $i\in J$, and the mechanisms of $\mathcal M_X$ for all remaining variables
	in $X$.

	Then each $\mathcal P_J$ is a conservative extension of $\mathcal M_X$, and
	\begin{align}
		\mathcal P_I^{X\cup M_J}
		=
		\mathcal P_J,
		\qquad J\subseteq I\subseteq\{1,\ldots,r\}.
	\end{align}
\end{proposition}

In Appendix \ref{proof:prop_composition_agents}, we prove this statement recursively by constructing a set $I$ from another set $J$ by appending a new candidate-agent to it, while $\mathcal P_J$ is assumed to be a conservative extension of $\mathcal M_X$. The recursion hypothesis is confirmed thanks to the independence of each memory-Markovian extension and to the conservativity property of the last candidate-agent model.

\section{Canonical PAL models}\label{sec:Canonical-PAL-models}

\subsection{Main result}
Percept-action loops (PALs), also called sensorimotor loops, provide a fundamental framework to model
decision-making and behavior \citep{fuster_prefrontal_1990,
beer_dynamical_1995,tishby2010information,
ay2014causal,sutton_reinforcement_2020,kenton2023discovering}. They describe the cycle of an agent
interacting with an environment by alternating between receiving new sensory input from the
environment and emitting an action that can modify the dynamics of the environment. Whereas existing approaches often begin with an agent, such as \citet{beer_dynamical_1995} which relies on an initial agent-environment decomposition, and \citet{biehl2017action} which defines actions and perceptions from a chosen spatiotemporal entity, we proceed in the reverse order.

Our framework constructs such a PAL around an observable process,
modelled by an ordered reference SCM $\mathcal M_X$, based on a
choice of action variables. Let $A\subsetneq X$ be nonempty and
write $S:=X\setminus A$ for the non-action variables.
We apply the candidate-agent construction separately to $A$ and $S$,
using disjoint memory sets $M$ and $Z$ with respective memory
placements $K_M$ and $K_Z$. The candidate-agent generating $S$
represents the \emph{environment} of the candidate-agent generating $A$.
In this PAL representation, we call the variables in $S$
\emph{percepts}.

Combining the two candidate-agents yields a conservative extension
of $\mathcal M_X$ by Proposition \ref{prop:candidate-agent-composition}.
We call the resulting SCM a \emph{PAL realization}, illustrated
in \Cref{fig:pal-realization-steps-horizontal-compact}.

We next derive a \emph{canonical PAL architecture} for these
realizations. To this end, we use an alternating action--percept
ordering, obtained by consecutive grouping when needed
(Definition \ref{def:grouping}), and choose full memory placements for both
the candidate-agent and the environment,

\begin{align}
\label{eq:full-memory-placement-code}
\PALMemoryCode{AS}{AS}.
\end{align}
Collecting all endogenous dependencies permitted by memory-Markovianity
at these memory placements yields the \emph{canonical PAL graph}.
\Cref{fig:canonical-agent-environment-pal} shows its repeating pattern
and the possible beginnings and endings.

% Canonical PAL graph, using one index per observable event.
% The figure layout is an explicit TikZ canvas: edit the coordinates and
% scales below to reposition or resize the three components.
\par\smallskip
\noindent\begin{minipage}{\linewidth}
\makeatletter\def\@captype{figure}\makeatother
\centering
\begingroup
\def\n{0}\def\m{2}
\def\PALVariant{0}
\def\PALScale{1.30}
\def\PALSlicePitch{2}
\def\PALMemoryHeight{0.6}
\def\PALNodeDiameter{21pt}
\def\PALLineWidth{0.45pt}
\def\PALMemoryLabels{0}
\def\PALObservableLabels{0}
\def\PALNodeLabels{1}
\def\PALLabelFont{\tiny}
\def\PALActionNodeText{white}
\def\PALPerceptNodeText{white}
\def\PALMemoryNodeText{black}
\def\PALCodeActionText{white}
\def\PALCodePerceptText{white}
\def\PALCodeCellDraw{white}
\def\PALCenterInCell{1}
\def\PALTrimTrailingAgentMemory{1}
\pgfmathtruncatemacro{\PALFigureRounds}{\n+\m}
\pgfdeclarelayer{pal puzzle background}
\pgfsetlayers{pal puzzle background,main}

\begin{tikzpicture}[
  x=0.9cm,y=0cm,
  pal puzzle/.style={draw=palMarginalEdge,line width=0.8pt,
    fill=palUnassignedMemory!50,line join=round},
  pal component/.style={inner sep=0pt,outer sep=0pt},
  pal piece title/.style={font=\small\bfseries,text=palMarginalEdge,
    inner sep=0pt,outer sep=0pt},
  pal caption/.style={font=\footnotesize,align=center}
]
  % Editable layout controls.
  \def\LeftX{-2.50}
  \def\MiddleX{1.35}
  \def\RightX{11.5}
  \def\PanelY{0}
  \def\LeftWidth{2.6cm}
  \def\MiddleWidth{8.2cm}
  \def\RightWidth{2.6cm}
  \def\PuzzleBottomPadding{5pt}

  % Left boundary column: its inner edge supplies a tab to the centre piece.
  \node[pal component,anchor=north west] (left plot) at (\LeftX,\PanelY) {%
    \begin{minipage}{\LeftWidth}
      \centering
      \def\PALBoundaryFirst{A}\def\PALBoundaryEnd{0}
      \input{pal_miniatures/canonical_pal_boundary.tex}
      \par\vspace{1pt}
      {\footnotesize\ldots an action}
      \def\PALBoundaryFirst{S}\def\PALBoundaryEnd{0}
      \par\vspace{4pt}
      \input{pal_miniatures/canonical_pal_boundary.tex}
      \par\vspace{1pt}
      {\footnotesize\ldots a percept}
    \end{minipage}%
  };

  % Main graph.
  \node[pal component,anchor=north west] (middle plot) at (\MiddleX,\PanelY) {%
    \begin{minipage}{\MiddleWidth}
      \centering
      \input{pal_miniatures/mini_pal_network.tex}
      \par\vspace{2pt}
      \PALMemoryWindowCode[4.5ex]{AS}{AS}{\PALFigureRounds}
    \end{minipage}%
  };

  % Right boundary column: its inner edge receives a tab from the centre.
  \node[pal component,anchor=north west] (right plot) at (\RightX,\PanelY) {%
    \begin{minipage}{\RightWidth}
      \centering
      \def\PALBoundaryFirst{S}\def\PALBoundaryEnd{1}
      \input{pal_miniatures/canonical_pal_boundary.tex}
      \par\vspace{1pt}
      {\footnotesize\ldots an action}
      \def\PALBoundaryFirst{A}\def\PALBoundaryEnd{1}
      \par\vspace{4pt}
      \input{pal_miniatures/canonical_pal_boundary.tex}
      \par\vspace{1pt}
      {\footnotesize\ldots a percept}
    \end{minipage}%
  };

  % Headings identify the role of each complementary piece.
  \node[pal piece title,anchor=south] at
    ([yshift=6pt]left plot.north) {begins with\ldots};
  \node[pal piece title,anchor=south] at
    ([yshift=6pt]middle plot.north) {repeated pattern};
  \node[pal piece title,anchor=south] at
    ([yshift=6pt]right plot.north) {ends with\ldots};

  % All pieces use the lowest content edge plus the same padding.  This keeps
  % every graph and placement code inside its piece and aligns all bottoms.
  \coordinate (shared puzzle bottom) at
    ([yshift=-\PuzzleBottomPadding]current bounding box.south);

  % Shared seams make three complementary puzzle pieces.  The same curve is
  % traced by each neighbouring pair, so the tab and socket fit exactly.
  \coordinate (left seam top) at
    ($([yshift=5pt]left plot.north east)!0.5!
      ([yshift=5pt]middle plot.north west)$);
  \coordinate (left seam bottom) at
    (left seam top |- shared puzzle bottom);
  \coordinate (left seam mid) at
    ($(left seam top)!0.5!(left seam bottom)$);
  \coordinate (right seam top) at
    ($([yshift=5pt]middle plot.north east)!0.5!
      ([yshift=5pt]right plot.north west)$);
  \coordinate (right seam bottom) at
    (right seam top |- shared puzzle bottom);
  \coordinate (right seam mid) at
    ($(right seam top)!0.5!(right seam bottom)$);

  \begin{pgfonlayer}{pal puzzle background}
    % Left piece: a right-facing tab.
    \path[pal puzzle,rounded corners=2mm]
      ([xshift=-5pt,yshift=5pt]left plot.north west)
      -- (left seam top)
      -- ($(left seam mid)+(0,0.43cm)$)
      arc[start angle=90,end angle=-90,x radius=0.46cm,y radius=0.43cm]
      -- (left seam bottom)
      -- ($(left plot.south west |- shared puzzle bottom)+(-5pt,0)$)
      -- cycle;

    % Centre piece: a matching left socket and a right-facing tab.
    \path[pal puzzle,fill=white,rounded corners=2mm]
      (left seam top)
      -- (right seam top)
      -- ($(right seam mid)+(0,0.43cm)$)
      arc[start angle=90,end angle=-90,x radius=0.46cm,y radius=0.43cm]
      -- (right seam bottom)
      -- (left seam bottom)
      -- ($(left seam mid)+(0,-0.43cm)$)
      arc[start angle=-90,end angle=90,x radius=0.46cm,y radius=0.43cm]
      -- cycle;

    % Right piece: the socket complementary to the centre tab.
    \path[pal puzzle,rounded corners=2mm]
      (right seam top)
      -- ([xshift=5pt,yshift=5pt]right plot.north east)
      -- ($(right plot.south east |- shared puzzle bottom)+(5pt,0)$)
      -- (right seam bottom)
      -- ($(right seam mid)+(0,-0.43cm)$)
      arc[start angle=-90,end angle=90,x radius=0.46cm,y radius=0.43cm]
      -- cycle;
  \end{pgfonlayer}
\end{tikzpicture}
\endgroup
\caption{The canonical PAL graph.
	Center panel: A finite graph segment illustrating the repeated PAL pattern, in which an agent memory variable $M$ and an environment memory variable $Z$ are placed before each action or percept variable.
	Dark yellow denotes actions $A_t$ and pale yellow agent memory $M_t$, while dark green denotes percepts $S_t$ and pale green environment memory $Z_t$.
	Left and right panels: A canonical PAL graph may begin and end with either an action or a percept. Any canonical PAL graph has one of the two beginnings, one of the two endings, and, in between, a compatible finite segment of the repeated pattern.}
\label{fig:canonical-agent-environment-pal}
\end{minipage}
\par\smallskip

\begin{definition}[Canonical PAL model]
	\label{def:canonical-pal-model}
	The \emph{canonical PAL graphs} are the finite graphs of the form shown
	in	\cref{fig:canonical-agent-environment-pal}. Their vertex and edge sets are specified in
Appendix~\ref{app:canonical-pal-graph}.

	Given a canonical PAL graph $G$, an SCM is called a \emph{canonical PAL model on $G$} if its causal
	graph has the same labelled vertices as $G$ and contains only edges present in $G$.
\end{definition}
We note that a canonical PAL model may omit edges of the canonical graph because
its mechanisms need not depend on every permitted parent.

The canonical PAL graph implements memory-Markovianity for both subsystems---the
candidate-agent and the environment---under full memory placements.
Each action or percept has only its subsystem's immediately preceding
memory as a permitted endogenous parent. Each memory update may take
endogenous inputs only from the previous memory of the same subsystem
and the latest action or percept. The two memory processes therefore
interact only through actions and percepts.

Reactive responses, often represented by direct percept-to-action
influences \citep{salge2014changing, montufar2015theory}, are included
through memory variables that simply relay the latest percept.
Direct percept-to-action inputs can be recovered from the canonical PAL architecture under suitable
restrictions on the memory mechanisms (see also \Cref{tab:pal-two-step-recovery}).

We now show that every ordered acyclic reference SCM admits a
conservative realization in the canonical PAL architecture after
consecutive grouping.

\begin{theorem}[Canonical PAL realization]
	\label{thm:canonical-pal-realization}
	Let $\mathcal M_X$ be an acyclic SCM with a fixed causal ordering, and let $A\subsetneq X$ be
	a nonempty action set.
	Let $\mathcal M_Y$ be its action--non-action grouping.

	Then $\mathcal M_Y$ admits a conservative extension in canonical PAL form.
\end{theorem}
The proof is constructive: two memory-$Markovian$ extensions are built for actions and non-actions,
each assuming full memory placement. Each memory variable, associated either with the future
candidate-agent or environment, encodes the full history of all reference variables up to that
placement. In this way, each extension is both memory-Markovian and conservative.
Memory-Markovianity additionally guarantees that the causal graph corresponding to the resulting
model contains only edges in the canonical PAL graph on $Y$, because of the constraints it imposes
on the parent sets. A detailed proof is available in appendix
\ref{app:proof-canonical-pal-realization}.

\subsection{Relation to restricted memory placements}

In applications, it may be sufficient or more appropriate to represent
internal memory only at selected stages of the interaction. We therefore
consider PAL realizations with restricted memory placements.
The following proposition shows that each such realization can be
recovered by structural marginalization from a suitable 
PAL realization of the same reference SCM with the same action selection and a denser memory placement.

Fix an acyclic reference SCM $\mathcal M_X$ with causal ordering $X_1\prec\cdots\prec X_n$, let
$I=\{1,\ldots,n\}$, and fix an action set $A\subseteq X$.
For an agent--environment pair with memory placements $\boldsymbol K=(K_M,K_Z)$, write
\begin{equation}
  \label{eq:memory-placement-variables}
  L_{\boldsymbol K}:=M_{K_M}\cup Z_{K_Z},
  \qquad K_M,K_Z\subseteq I.
\end{equation}
Let $\mathcal{C}_{\boldsymbol K}(\mathcal M_X)$ denote the \emph{class of conservative extensions of
$\mathcal M_X$ over $L_{\boldsymbol K}$} at these memory placements, such that each extension is
composed of two separate memory-Markovian extensions, one over memory variables $M_{K_M}$ relative
to actions $A$ and the other over variables $Z_{K_Z}$ relative to percepts $S = X\setminus A$. Models in this class obey the same memory-placement and parent
restrictions, but may differ in their causal graphs and structural
mechanisms.

\begin{proposition}[Compatibility with memory marginalization]
  \label{prop:memory-placement-consistency}
  Let $\boldsymbol K=(K_M,K_Z)$ and $\boldsymbol R=(R_M,R_Z)$ satisfy $R_M\subseteq K_M$ and
  $R_Z\subseteq K_Z$.
  Write $L_{\boldsymbol R}:=M_{R_M}\cup Z_{R_Z}$.
  Then
  \begin{equation}
    \left\{
      \mathcal N^{X\cup L_{\boldsymbol R}}:
      \mathcal N\in\mathcal{C}_{\boldsymbol K}(\mathcal M_X)
    \right\}
    =\mathcal{C}_{\boldsymbol R}(\mathcal M_X).
    \label{eq:memory-placement-classes}
  \end{equation}
\end{proposition}

The proof, an explicit history construction, and a diagrammatic account are given
in Appendix \ref{app:proof-compatibility-memory-placements} and Appendix
\ref{sec:condensed-restricted-placement-figure}.

Thus, for given action and non-action variables that alternate in a given ordering, the canonical PAL graph provides a common larger architecture for all reference SCM with these variables and ordering.
PAL realizations at restricted memory placements are exactly those
obtained from suitable canonical PAL models by structurally
marginalizing the memories outside the chosen placements. More generally, Proposition \ref{prop:memory-placement-consistency} establishes compatibility across memory placements even when the reference variables do not alternate between actions and non-actions. Proposition \ref{prop:memory-placement-consistency} is also instrumental to recover alternative percept-action loop architectures proposed in the literature (see Appendix \ref{sec:existing-pal-models} and Table \ref{tab:pal-two-step-recovery} for a detailed overview).

\section[Necessity of the PAL structure]{Necessity of the PAL structure}
\label{sec:necessity-pal-structure}

Having defined PAL realizations with respect to full and restricted memory placements, we identify the causal paths they must inherit from the direct causal relations in the reference SCM.

\begin{theorem}[Necessity of PAL causal paths]\label{thm:necessity-PAL-paths}
Let $\mathcal M_X$ be an acyclic reference SCM with fixed causal
ordering $X_1\prec\cdots\prec X_m$ and action set $A\subseteq X$.
For arbitrary memory placements $\boldsymbol K=(K_M,K_Z)$, let
$\mathcal N\in\mathcal C_{\boldsymbol K}(\mathcal M_X)$ have causal
graph $G_{\mathcal N}$ and associated ordering $\prec_K$.

For every $X_i \in \operatorname{pa}_{\mathcal M_X}(X_j)$, let $H=M$ if $X_j\in A$ and $H=Z$ otherwise. 
Let $H_{k_1}\prec_K\cdots\prec_K H_{k_r}$ be all memory variables
of this family lying strictly between $X_i$ and $X_j$.
Then $G_{\mathcal N}$ contains the directed path
\begin{equation}\label{eq:necessary-paths}
    X_i \longrightarrow H_{k_1}
    \longrightarrow \cdots
    \longrightarrow H_{k_r}
    \longrightarrow X_j,
    \qquad r\geq 0.
\end{equation}
For $r=0$, this is the direct edge $X_i\to X_j$.\end{theorem}

We provide a proof in appendix \ref{app:proof_necessity_causal_paths}: while a conservative extension translates parent-child relations between two reference variables into paths, memory-Markovianity imposes that the path is supported exclusively by the memory variables in the family that generate the child and that are comprised between the parent and the child in the extended ordering. 

For a given memory placement, this result establishes that a long-range parent--child relation in the reference SCM forces a path between them and that it contains every intermediate memory of the family that generates the child. Theorem \ref{thm:necessity-PAL-paths} helps us identifying the constraints the reference SCMs must fulfill in order to recover percept-action loops in the literature (second column in Table \ref{tab:pal-two-step-recovery}).

Are there reference SCMs for which, given any memory placement, all the path requirements in equation \ref{eq:necessary-paths} can arise together for one model? We show that
such a model exists in the following corollary.

\begin{corollary}\label{cor:complete-pal-graph}
For every causal ordering $X_1\prec\cdots\prec X_m$ and action set $A\subseteq X$, there exists an
acyclic reference SCM $\mathcal M_X$ with binary endogenous variables and this ordering such that,
for every choice of memory placements $\boldsymbol K$, the causal graph of every $\mathcal
N\in\mathcal{C}_{\boldsymbol K}(\mathcal M_X)$ contains the path in equation
\ref{eq:necessary-paths} for every $1\leq i<j\leq m$.
\end{corollary}

This can be proven by constructing an example for such a reference model. Let each reference variable $X_i$ be the parity of all variables
that precede it in the causal order: $X_i = X_1 \oplus \dots \oplus X_{i-1}$, and $X_1 = E_1 \sim
Bern(1/2)$. Then, the parent set of each variable contains all the variables that precede it, and, by
Theorem \ref{thm:necessity-PAL-paths}, this requires all paths in the form of equation
\ref{eq:necessary-paths}. The corresponding PAL realization with respect to a full memory placement admits the canonical PAL graph in Figure \ref{fig:canonical-agent-environment-pal} as its causal graph.

Appendix \ref{sec:existing-pal-models} uses this result to compare the canonical
construction with causal and graphical accounts of percept--action loops in the literature.

\section{Examples}\label{sec:examples}

In this section, we illustrate the construction of the canonical PAL realizations with two examples. The first example builds intuition about possible interpretations of the candidate-agent extensions with a simple everyday scenario. The second demonstrates the applicability of the framework to real-world problems and shows its flexibility with respect to defining agent-environment boundaries via the choice of actions. We provide further examples in appendix \ref{sec:further-examples} to illustrate graphical features that differ from previous approaches to percept-action loops.

\subsection{PAL realizations for grocery shopping for full and restricted memory placements}

% Shared visual conventions for the intervention examples.
% Load after TikZ and pal_miniatures/figcolors.tex.
\tikzset{
  PALExampleMemory/.style={
    draw=palAgentMemory, fill=palAgentMemory!25, rounded corners=2pt,
    minimum height=10mm, text width=28mm, align=center,
    font=\small, inner sep=5pt
  },
  PALExampleEnv/.style={
    draw=palEnvironmentMemory, fill=palEnvironmentMemory!25, rounded corners=2pt,
    minimum height=10mm, text width=28mm, align=center,
    font=\small, inner sep=5pt
  },
  PALExampleAction/.style={
    draw=palAction!70!black, fill=palAction, text=white,
    rounded corners=2pt, minimum height=10mm,
    text width=26mm, align=center, font=\small, inner sep=5pt
  },
  PALExamplePercept/.style={
    draw=palPercept!80!black, fill=palPercept,text=white,
    rounded corners=2pt, minimum height=10mm,
    text width=26mm, align=center, font=\small, inner sep=5pt
  },
  PALExampleArrow/.style={
    -{Latex[length=2mm]}, draw=palEdge!60, line width=0.65pt
  },
  PALExampleFocus/.style={PALExampleArrow, line width=1.7pt},
  PALExampleReplaced/.style={PALExampleArrow, dashed, draw=black!55},
  PALExampleNote/.style={
    align=left, font=\footnotesize, text=black!85, inner sep=2pt
  }
}

% Application figure: supplied shopping illustration and three network views.
\begin{figure}[!t]
  \centering
  \begingroup
  \begin{tikzpicture}[x=1cm,y=1cm,
      app panel/.style={draw=black!18,fill=black!1,rounded corners=3pt},
      app title/.style={font=\small\bfseries,text=black!80},
      app label/.style={font=\scriptsize,align=center,text=black!75},
      tiny obs/.style={font=\tiny,minimum height=7mm,text width=11mm,
        align=center,inner sep=1.2pt},
      tiny memory/.style={circle,minimum size=5.5mm,inner sep=.3pt,
        font=\tiny},
      agent memory/.style={tiny memory,draw=palAgentMemory!70!black,
        fill=palAgentMemory!25},
      env memory/.style={tiny memory,draw=palEnvironmentMemory!70!black,
        fill=palEnvironmentMemory!25},
      net edge/.style={PALExampleArrow,draw=black!52,line width=.45pt},
      agent edge/.style={PALExampleArrow,draw=palAgentMemory!55!black,
        line width=.55pt},
      env edge/.style={PALExampleArrow,draw=palEnvironmentMemory!50!black,
        line width=.55pt},
      agent transfer/.style={PALExampleArrow,
        draw=palAgentMemory!78!black,line width=.78pt},
      env transfer/.style={PALExampleArrow,
        draw=palEnvironmentMemory!72!black,line width=.78pt},
      selected action/.style={PALExampleAction,minimum width=30mm,
        minimum height=5.5mm,rounded corners=2pt,font=\scriptsize,
        inner sep=1.2pt}]
    \path[use as bounding box] (-0.1,-3.70) rectangle (15.70,4.80);
    \filldraw[app panel] (0,-3.55) rectangle (4.55,4.65);
    \filldraw[app panel] (4.85,-3.55) rectangle (15.60,4.65);
    \node[app title] at (2.275,4.35) {Shopping list};
    \node[inner sep=0pt] at (2.275,1.5)
      {\includegraphics[width=3.85cm]{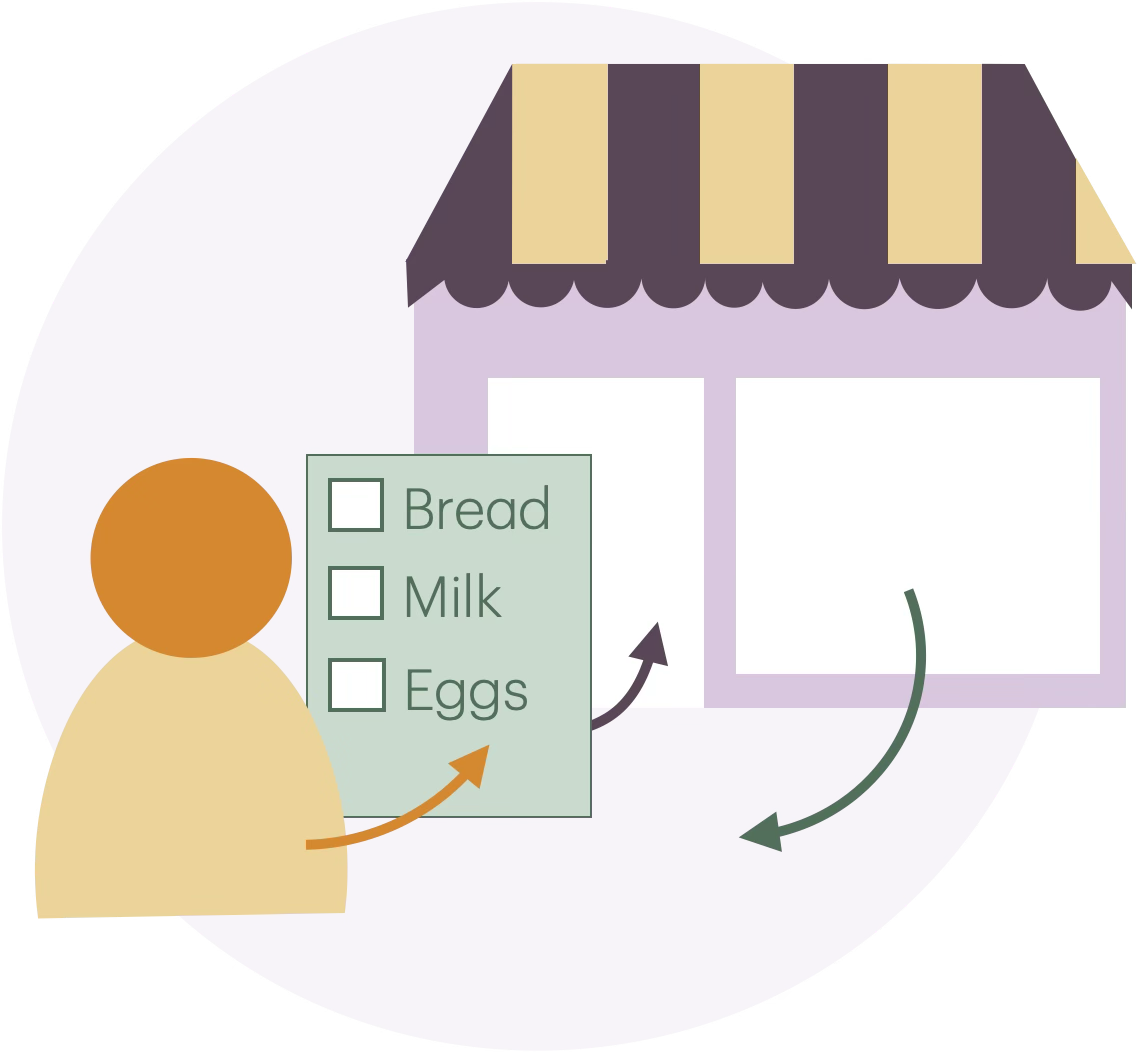}};
    \node[app label,font=\scriptsize\bfseries] at (2.275,-0.6)
      {Selected action variables:};
    \node[selected action] at (2.275,-1.25) {$A_2$: write list};
    \node[selected action] at (2.275,-1.95) {$A_4$: update list};
    \node[selected action] at (2.275,-2.65) {$A_6$: buy items};

    % Six-column grid for the edited reference network, with the same centre.
    \def\grxa{5.82}\def\grxb{7.58}\def\grxc{9.34}
    \def\grxd{11.10}\def\grxe{12.86}\def\grxf{14.62}
    % Interleaved grid for the two PAL networks.  Each memory column precedes
    % its observable column, so memories sit between consecutive observables
    % rather than being vertically aligned with them.  The complete pattern
    % is centred at x=10.225, the centre of the right-hand panel.
    \def\gcmone{5.56}\def\gcoone{6.38}
    \def\gcmtwo{7.20}\def\gcotwo{8.02}
    \def\gcmthree{8.84}\def\gcothree{9.66}
    \def\gcmfour{10.48}\def\gcofour{11.30}
    \def\gcmfive{12.12}\def\gcofive{12.94}
    \def\gcmsix{13.76}\def\gcosix{14.58}

    % ------------------------------------------------------------------
    % (a) Reference SCM: dedicated top band.
    \node[app label,font=\scriptsize\bfseries]
      at (10.225,4.25) {(a) Reference causal graph};
    \node[PALExamplePercept,tiny obs] (r-s1) at (\grxa,3.25)
      {$S_1$\\no milk, no bread};
    \node[PALExampleAction,tiny obs] (r-a2) at (\grxb,3.25)
      {$A_2$\\write list};
    \node[PALExamplePercept,tiny obs] (r-s3) at (\grxc,3.25)
      {$S_3$\\no eggs};
    \node[PALExampleAction,tiny obs] (r-a4) at (\grxd,3.25)
      {$A_4$\\update list};
    \node[PALExamplePercept,tiny obs] (r-s5) at (\grxe,3.25)
      {$S_5$\\list contents};
    \node[PALExampleAction,tiny obs,text width=12mm] (r-a6) at (\grxf,3.25)
      {$A_6$\\buy items};
    % Adjacent dependencies use the horizontal gaps between nodes.
    \draw[net edge] (r-s1) -- (r-a2);
    \draw[net edge] (r-s3) -- (r-a4);
    \draw[net edge] (r-a4) -- (r-s5);
    \draw[net edge] (r-s5) -- (r-a6);
    % Long dependencies occupy separate lanes.  Distinct target anchors keep
    % converging arrowheads visible rather than stacking them on one point.
    \draw[net edge,rounded corners=2pt]
      (r-s1) -- (\grxa,3.96) -- (14.71,3.96) -- (r-a6);
    \draw[net edge,rounded corners=2pt]
      (r-s3) -- (\grxc,3.82) -- (14.35,3.82) -- (r-a6);
    \draw[net edge,rounded corners=2pt]
      (r-a2) -- (\grxb,3.70) -- (\grxd,3.70) -- (r-a4);
    % \draw[net edge,rounded corners=2pt]
    \draw[net edge,rounded corners=2pt]
      (r-a2) -- (\grxb,2.63) -- (\grxe,2.63) -- (r-s5);
    % \draw[net edge,rounded corners=2pt]
    \draw[black!13,line width=.45pt] (5.08,2.40) -- (15.37,2.40);

    % ------------------------------------------------------------------
    % (b) Canonical full placement: dedicated middle band.
    \node[app label,font=\scriptsize\bfseries]
      at (10.225,2.17) {(b) Canonical PAL model};
    \foreach \i/\x in {1/\gcmone,2/\gcmtwo,3/\gcmthree,
                         4/\gcmfour,5/\gcmfive,6/\gcmsix}{
      \node[agent memory] (gm\i) at (\x,1.70) {$M_{\i}$};
      \node[env memory] (gz\i) at (\x,-0.10) {$Z_{\i}$};
    }
    \node[PALExamplePercept,tiny obs] (gs1) at (\gcoone,0.80)
      {$S_1$\\no milk, no bread};
    \node[PALExampleAction,tiny obs] (ga2) at (\gcotwo,0.80)
      {$A_2$\\write list};
    \node[PALExamplePercept,tiny obs] (gs3) at (\gcothree,0.80)
      {$S_3$\\no eggs};
    \node[PALExampleAction,tiny obs] (ga4) at (\gcofour,0.80)
      {$A_4$\\update list};
    \node[PALExamplePercept,tiny obs] (gs5) at (\gcofive,0.80)
      {$S_5$\\list contents};
    \node[PALExampleAction,tiny obs,text width=12mm] (ga6)
      at (\gcosix,0.80) {$A_6$\\buy items};
    \foreach \i/\j in {1/2,2/3,3/4,4/5,5/6}{
      \draw[agent edge] (gm\i) -- (gm\j);
      \draw[env edge] (gz\i) -- (gz\j);
    }
    % Cross-layer arrows are defined centre-to-centre.  TikZ clips the visible
    % strokes at the node boundaries while preserving the centre-based edge
    % direction; separate draw commands keep every arrowhead visible.
    \draw[agent transfer] (gs1) -- (gm2);
    \draw[agent transfer] (ga2) -- (gm3);
    \draw[agent transfer] (gs3) -- (gm4);
    \draw[agent transfer] (gs5) -- (gm6);
    \draw[env transfer] (ga2) -- (gz3);
    \draw[env transfer] (ga4) -- (gz5);
    \draw[agent transfer] (gm2) -- (ga2);
    \draw[agent transfer] (gm4) -- (ga4);
    \draw[agent transfer] (gm6) -- (ga6);
    \draw[env transfer] (gz1) -- (gs1);
    \draw[env transfer] (gz5) -- (gs5);
    \draw[black!13,line width=.45pt] (5.08,-0.72) -- (15.37,-0.72);

    % ------------------------------------------------------------------
    % (c) Restricted placement: dedicated bottom band.
    \node[app label,font=\scriptsize\bfseries]
      at (10.225,-1.02) {(c) PAL realization with restricted memory placement};
    \node[agent memory] (grm2) at (\gcmtwo,-1.50) {$M_2$};
    \node[agent memory] (grm3) at (\gcmthree,-1.50) {$M_3$};
    \node[PALExamplePercept,tiny obs] (grs1) at (\gcoone,-2.42)
      {$S_1$\\no milk, no bread};
    \node[PALExampleAction,tiny obs] (gra2) at (\gcotwo,-2.42)
      {$A_2$\\write list};
    \node[PALExamplePercept,tiny obs] (grs3) at (\gcothree,-2.42)
      {$S_3$\\no eggs};
    \node[PALExampleAction,tiny obs] (gra4) at (\gcofour,-2.42)
      {$A_4$\\update list};
    \node[PALExamplePercept,tiny obs] (grs5) at (\gcofive,-2.42)
      {$S_5$\\list contents};
    \node[PALExampleAction,tiny obs,text width=12mm] (gra6)
      at (\gcosix,-2.42) {$A_6$\\buy items};
    \draw[agent edge] (grm2)--(grm3);
    \draw[agent transfer]
      (grs1) -- (grm2);
    \draw[agent transfer]
      (grm2) -- (gra2);
    \draw[agent transfer]
      (gra2) -- (grm3);
    \draw[agent transfer]
      (grm3) to[out=-15,in=105] (gra4);
    \draw[agent transfer,rounded corners=2pt]
      (grm3) -- (9.20,-1.35) -- (14.25,-1.35) -- (gra6);
    \draw[agent edge] (grs5) -- (gra6);
    \draw[agent edge,rounded corners=2pt]
      (grs3) -- (\gcothree,-1.78) -- (\gcosix,-1.78) -- (gra6);
    \draw[env edge,rounded corners=2pt]
      (gra2) -- (\gcotwo,-3.17) -- (\gcofive,-3.17) -- (grs5);
    \draw[agent edge] (grs3) -- (gra4);
    \draw[env edge] (gra4) -- (grs5);
  \end{tikzpicture}
  \endgroup
  \caption{Application of the framework to a grocery planning example. Left: three action variables have been selected by the modeller.
  Right: (a) The reference SCM specifies causal dependencies among
observations and actions before introducing explicit memory variables.
(b) Combining candidate-agent and environment extensions with full
memory placements yields a canonical PAL realization. For example, the influence of the missing ingredients observed at $S_3$ on the final purchase $A_6$ must pass through the candidate-agent memories $M_4, M_5, M_6$.
(c) A PAL realization with restricted candidate-agent memory placement
and no explicit environment memories.
Both realizations preserve the reference SCM in (a), i.e., structurally
marginalizing their memory variables recovers its mechanisms.}
  \label{fig:application-groceries}
\end{figure}

Figure \ref{fig:application-groceries} depicts an example inspired from everyday life: grocery shopping. An individual observes missing ingredients in two occasions ($S_1$ and $S_3$), and writes these ingredients into a grocery list as a result ($A_2$ and $A_4$). The final purchases ($A_6$) depend on both the observed missing ingredients and on the content of the shopping list ($S_5$), which may include additional items for example. Each variable may be represented as a binary vector with one entry per possible pantry item, where value 1 represents a missing item in $S_1$ and $S_3$, an item added to the list in $A_2$ and $A_4$, an item on the list in $S_5$ and a purchased item in $A_6$. Each structural mechanism can, for example, set a variable's entry to 1 if it is 1 in at least one of its parent. Exogenous variables may add or omit items by flipping the corresponding entries.

To begin the construction of the canonical PAL models, some variables are selected as actions: ``write", ``update" and ``buy" intuitively fall into this category, as shown on the left panel of Figure \ref{fig:application-groceries}. The resulting ordered graph for the reference SCM is shown in Figure \ref{fig:application-groceries}(a). Next, candidate-agents are constructed via conservative memory-Markovian extensions with respect to given memory placements: full in (b) and restricted in (c). 

Figure \ref{fig:application-groceries}(b) exemplifies Theorem \ref{thm:canonical-pal-realization} by depicting the causal graph of the canonical PAL model corresponding to the reference SCM above it. The construction complies with Theorem \ref{thm:necessity-PAL-paths}, such that each direct long-range influence is replaced by a path mediated only by memory variables of the appropriate family. For example, the edge $S_3 \rightarrow A_6$ affecting an action variable is replaced by the path $S_3 \rightarrow M_4 \rightarrow M_5 \rightarrow M_6 \rightarrow A_6$ via the candidate-agent's memory. Similarly, the edge $A_2 \rightarrow S_5$ is replaced by the path $A_2 \rightarrow Z_3 \rightarrow Z_4 \rightarrow Z_5 \rightarrow S_5$ via the environment's memory. In this case, one may interpret the candidate-agent's memory as containing the intent to go grocery shopping from $M_1$ onwards, that a list was written (from $M_3$ onwards) and even some of the items needed. The environment's memory may explain the persistence of the shopping list from the moment it was written until it is consulted.

In Figure \ref{fig:application-groceries}(c), we represent a PAL realization with respect to a restricted memory placement. By Proposition \ref{prop:memory-placement-consistency}, this graph can be obtained in two ways, either starting from the given memory placement, or by marginalizing out the discarded memory variables in the canonical PAL model in (b) (see also Figure \ref{fig:pal-memory-marginalization}). Instead of explaining them all via memory variables, the last PAL realization represents some long-range influences with direct edges, such as $S_3 \rightarrow A_6$ and $A_2 \rightarrow S_5$. Both graphs ((b) and (c)) can correspond to conservative extensions of the reference SCM given appropriate structural mechanisms: modellers may opt for one or the other depending on their goals. Next, we illustrate how the modeller can obtain different candidate-agent--environment separations when starting from the same reference model.

% \subsection{The choice of actions determines the agent-environment boundary}
\subsection{Representing individual and collective candidate-agents in a school of fish by choosing their actions}
\input{pal_examples/school_of_fish_figure_v2}

    The study of collective behavior requires flexible models to represent decision-making at different scales in a consistent manner. We show that canonical PAL models possess this flexibility with a simplified example of a school of fish inspired by \citep{berdahl_emergent_2013,heins_collective_2026}. To explain the collective motion observed in their experiments on golden shiners, Berdahl et al. used a model in which fish swim faster in brighter regions and adjust their direction in response to nearby fish. We adapt their model to a school of three fish.

The top panel of Figure \ref{fig:application-school-of-fish} shows a reference SCM with three fish and two consecutive interaction rounds, each of duration $\Delta t$.
At time $t$, each fish $i \in \mathbb{I}= \{1,2,3\}$ is at location $\vec r_i^{(t)}$, where the light intensity takes value $l_i^{(t)}$, and fish $i$'s velocity $\vec v_i^{(t)}$ is updated. We write $R(t)=(\vec r_j^{(t)})_{j\in\mathbb I}$ and $V(t)=(\vec v_j^{(t)})_{j\in\mathbb I}$. The structural equations are as follows:
\begin{align}
  \vec r_i^{(t+1)} &= \vec r_i^{(t)}+\Delta t\,\vec v_i^{(t)}+\vec\epsilon_{r_i}(t+1),\\
  l_i^{(t+1)} &= \phi_l(\vec r_i^{(t+1)},t+1)+\epsilon_{l_i}(t+1),\\
  \vec v_i^{(t+1)} &= \nu_i(t+1)~ \vec{h}_i(t+1)+\vec\epsilon_{v_i}(t+1).
  \label{eq:fish velocities ref}
\end{align}
where each variable $x$ has its own noise $\epsilon_x(t)$, modeled as an exogenous variable in the reference SCM. $\phi_l$ is a function that describes the distribution of light in space and time. The factor $\nu_{i}(t+1)$, which determines the noise-free velocity of fish $i$, is a monotonically increasing function of the light intensity $l_{i}^{(t+1)}$. The heading vector $\vec{h}_i(t+1) = f_i(R(t+1), V(t))$ determines the direction of fish $i$ as a result of three social forces (orange edges): $\vec{{d}}_\text{repulsion}$ avoids collisions with the $n_{r}$ neighbors, $\vec{d}_\text{attraction}$ and $\vec{d}_{\text{orientation}}$ encourage target fish $i$ to stay close to $n_{a}$ other fish and to align its velocity with $n_{o}$ neighbors. Here, $n_{r},n_{o}\in\{0,1,2\}$ count the number of other fish within a relevant radius. If no other fish is within the relevant radius, fish $i$ continues in the same direction as before.

In the bottom panels of Figure \ref{fig:application-school-of-fish}, we construct the canonical PAL models induced by two different choices of actions: we either include the velocities of a single individual, fish 3 (left) or the velocities of all fish (right).  In the first case, percepts include current positions, light values, and velocities of peers. The structural mechanisms of the candidate-agent explain the generation of individual velocities with social and environmental forces:
  \begin{align}
  &M_S^{(t+1)} = (\pi_V(M_V^{(t)}), \vec{v}_3^{(t)}),\\
  &M_V^{(t+1)} = (M_S^{(t+1)}, \nu_3(t+1), \vec d_\text{repulsion}(t+1), \vec d_\text{attraction}(t+1), \vec d_\text{orientation}(t+1)),\\
  &\vec v_3^{(t+1)} = \tilde{f}_3(M_V^{(t+1)}) + \vec \epsilon_{v_3}(t+1)
  \end{align}
where $\pi_V$ is a function that extracts the velocity vectors $\vec{v}_1^{(t)}$ and $\vec{v}_2^{(t)}$ from $M_V^{(t)}$. A suitable choice of $\pi_V$ ensures that $M_S$-memories contain all velocity vectors, thereby guaranteeing conservativity. $M_V$-memories store the separate contributions to the next velocity vector, including $\nu_3$ and the social forces.  Finally, the function $\tilde f_i$ determines the final vector from these contributions, such that at all times, $\tilde f_i(M_V^{(t)}) = \nu_i(t) ~\vec{h}_i(t)$ in order to ensure conservativity.

In the second case, percepts include positions and light intensities, while all velocities are actions. The canonical PAL realization on the right affords an alternative explanation in terms of collective variables. For example, one can model individual fish as setting their velocities relative to the collective one via the following memory process:
\begin{align}
M_S^{t+1} &= (\bar v^{(t)}, \{ \vec{\delta v}_i^{(t)}\}_{i\in \mathbb{I}}) \\
M_V^{t+1} &= (\bar{h}(t+1), \{\vec{\delta h}_i(t+1), l_i^{(t+1)}\}_{i\in \mathbb{I}})\\
\vec v_i^{(t+1)} &= \nu_i(t+1) ~ (\bar h(t+1) + \vec{\delta h}_i(t+1)) + \vec{\epsilon}_{v_i}(t+1)
\end{align}
where individual deviations from the collective velocity are $\vec{\delta v}_i^{(t)} = \vec{v}_i^{(t)} - \bar v^{(t)}$, the collective heading is evaluated as $\bar h (t+1) = 1/3\sum_i f_i(R(t+1), V(t))$ and the individual heading deviations $f_i(R(t+1), V(t)) - \bar h(t+1)$, suggesting alternative decision dynamics. \citet{heins_collective_2026} also suggests that modelling the school at the collective level explains the displacement in terms of collective gradient sensing, even though individual fish only have access to local light intensities. Indeed, an estimate of the light gradient can be evaluated as $\widehat{\nabla l}(t) = \vec{g}(S^{(t)})$.

Each canonical PAL realization provides a different perspective on the fish dynamics. First, starting from the same reference SCM, selecting velocities of fish 3 as actions makes it the candidate-agent, whereas selecting all velocities at once results in a candidate-agent understood as the entire school of fish. Therefore, different choices of actions may yield alternative candidate-agent--environment boundaries and vary the description scale.

Further, each choice of actions may provide different explanatory insights in spite of starting from the same reference SCM. On the left, individual fish have access to the local light intensity at their position and actions are determined by environmental and social forces. On the right, velocities are determined with respect to the collective direction, and estimates of light gradients may inform this process. By Proposition \ref{prop:candidate-agent-composition}, one can also represent the school by associating each fish with a candidate-agent.

\section{Conclusion and Outlook}

We established a canonical form for percept–action loops (PALs) that provides a common architecture for modelling candidate-agents and their environments. As shown in Table~\ref{tab:pal-two-step-recovery} of Appendix~\ref{app:table_comparison}, all the causal PAL architectures we reviewed can be recovered from the canonical form through memory marginalization and additional causal assumptions.
The comparison makes explicit how these causal models differ in their memory placements and the causal dependencies they permit.

The architecture offers a flexible framework for constructing candidate-agent models around any choice of actions in a reference causal model. This choice can reflect the modeller’s explanatory aims, prior knowledge of the system, and desired level of description \citep{halpern2016appropriate,rubenstein2017causal}. In the fish-school example, selecting the velocity variables of one fish or of all fish as actions yields individual and collective representations of the same dynamics. For any such choice, the construction guarantees agreement with the reference model’s predictions under interventions on the observable variables.

By comparing PAL representations of the same observable process, we can ask how the agential properties we attribute to a candidate-agent depend on where we draw the agent--environment boundary. For example, we can apply the same information-theoretic measure of agent--environment interaction to each representation \citep{klyubin2007representations, abel_plasticity_2025, rosas2020causal, fiderer2026information}. We can also ask which of the resulting candidate-agents, if any, adapt their policies when the contingencies between their actions and their consequences change \citep{kenton2023discovering}.
This perspective could also inform the study of individuality \citep{krakauer2020information} and self-organization \citep{bertschinger_autonomy_2008, friston_strangeparticles_2023}, as well as questions of intention and normativity \citep{barandiaran2009defining, macdermott_measuring_2024, halpern_intention_2018, briegel2025projective}.

We envisage a two-stage approach to investigating agential properties in stochastic dynamical systems. The first is to obtain a reference SCM from the dynamical description, which requires choices about variables and resolution as well as assumptions about how interventions affect the underlying dynamics \citep{rubenstein_deterministicODEs_2018}. Our contribution addresses the second stage by showing how to construct and compare alternative agent–environment representations of the resulting reference SCM.

Even for a fixed reference SCM, action set, and memory placement, the memory state spaces and structural equations governing the candidate-agent and its environment need not be unique. This non-uniqueness motivates developing principled criteria for selecting among alternative memory representations. Where applicable, physical constraints and empirical tests of the proposed memory mechanisms may further narrow this choice. A promising direction for future work is therefore to seek representations that minimize a specified measure of representational complexity while satisfying causal consistency and memory-Markovianity. Minimal predictive representations \citep{shalizi2001computational,barnett2015computational} and minimum-description-length principles \citep{rissanen1978modeling} offer starting points for developing such criteria.

\section{Acknowledgments}

We gratefully acknowledge support from the European Union (ERC Advanced Grant, QuantAI, No. 101055129). The views and opinions expressed in this article are however those of the author(s) only and do not necessarily reflect those of the European Union or the European Research Council - neither the European Union nor the granting authority can be held responsible for them.

This research was also funded, in part, by the Austrian Science Fund (FWF) 10.55776/WIT9503323. For the purpose of open access, the author has applied a CC BY public copyright license to any Author Accepted Manuscript version arising from this submission.

We used OpenAI’s Astra and Sol models through Codex to help refine definitions and statements of results throughout the manuscript and to edit the prose for clarity and concision. We developed the proofs independently and used the models to review the arguments for gaps, inconsistencies and unclear statements.

\begingroup
\makeatletter
\def\input@path{{./}}
\makeatother
\bibliographystyle{plainnat}
\bibliography{mybib}

@article{barnett2015computational,
	title={{Computational mechanics of input--output processes: Structured
	transformations and the epsilon-transducer}},
	author={Barnett, Nix and Crutchfield, James P},
	journal={J. Stat. Phys.},
	volume={161},
	number={2},
	pages={404--451},
	year={2015},
	publisher={Springer},
	doi = {10.1007/s10955-015-1327-5},
	url = {https://doi.org/10.1007/s10955-015-1327-5}
}

@article{krakauer2020information,
	title={The information theory of individuality},
	author={Krakauer, David and Bertschinger, Nils and Olbrich, Eckehard and Flack, Jessica C and Ay, Nihat},
	journal={Theory in Biosciences},
	volume={139},
	pages={209--223},
	year={2020},
	publisher={Springer},
	doi={10.1007/s12064-020-00313-7},
	url={https://doi.org/10.1007/s12064-020-00313-7}
}

@incollection{ay2014causal,
	title={{On the Causal Structure of the Sensorimotor Loop}},
	author={Ay, Nihat and Zahedi, Keyan},
	booktitle={{Guided Self-Organization: Inception}},
	pages={261--294},
	year={2014},
	publisher={Springer},
	url={https://doi.org/10.1007/978-3-642-53734-9_9},
	doi={10.1007/978-3-642-53734-9_9}
}

@article{ay2015umwelt,
	title={{The Umwelt of an embodied agent—a measure-theoretic definition}},
	author={Ay, Nihat and L{\"o}hr, Wolfgang},
	journal={Theory in biosciences},
	volume={134},
	number={3--4},
	pages={105--116},
	year={2015},
	publisher={Springer},
	url={https://doi.org/10.1007/s12064-015-0217-3},
	doi={10.1007/s12064-015-0217-3}
}

@article{klyubin2007representations,
	title={{Representations of Space and Time in the Maximization of Information Flow in the Perception-Action Loop}},
	author={Klyubin, Alexander S and Polani, Daniel and Nehaniv, Chrystopher L},
	journal={Neural computation},
	volume={19},
	number={9},
	pages={2387--2432},
	year={2007},
	publisher={MIT Press},
	url={https://doi.org/10.1162/neco.2007.19.9.2387},
	doi={10.1162/neco.2007.19.9.2387}
}

@incollection{salge2014empowerment,
	title={{Empowerment--An Introduction}},
	 author={Salge, Christoph and Glackin, Cornelius and Polani, Daniel},
	editor={Prokopenko, Mikhail},
	bookTitle={Guided Self-Organization: Inception},
	year={2014},
	publisher={Springer},
	address={Berlin},
	pages={67--114},
	doi={10.1007/978-3-642-53734-9_4},
	url={https://doi.org/10.1007/978-3-642-53734-9_4}
}

@incollection{tishby2010information,
	title={{Information Theory of Decisions and Actions}},
	author={Tishby, Naftali and Polani, Daniel},
	booktitle={{Perception-Action Cycle: Models, Architectures, and Hardware}},
	editor={Cutsuridis, Vassilis and Hussain, Amir and Taylor, John G.},
	pages={601--636},
	year={2010},
	publisher={Springer},
	address={New York},
	doi={10.1007/978-1-4419-1452-1_19},
	url={https://doi.org/10.1007/978-1-4419-1452-1_19}
}

@article{fiderer2026information,
  title={{Information Thermodynamics of Agents: The Work Capacity of Channels with Memory}},
  author={Fiderer, Lukas J and Barth, Paul C and Smith, Isaac D and Briegel, Hans J},
  journal={Physical Review X},
  volume={16},
  number={4},
  pages={041004},
  year={2026},
  publisher={APS},
  doi = {10.1103/7nds-tjr8},
  url = {https://doi.org/10.1103/7nds-tjr8}
}

@book{briegel2025projective,
  title={{Projective Simulation in Action: Quantum-Mechanical Perspectives on the Problem of Agency}},
  author={Briegel, Hans J and M{\"u}ller, Thomas},
  year={2025},
  publisher={Springer Nature},
  place={Cham},
  doi = {10.1007/978-3-031-98119-7},
  url = {https://doi.org/10.1007/978-3-031-98119-7}
}

@book{pearl2009causality,
  title={Causality},
  author={Pearl, Judea},
  place={Cambridge},
  year={2009},
  publisher={Cambridge university press}
}

@article{lauritzen_independence_1990,
	title = {Independence properties of directed markov fields},
	volume = {20},
	copyright = {Copyright © 1990 Wiley Periodicals, Inc., A Wiley Company},
	issn = {1097-0037},
	url = {https://onlinelibrary.wiley.com/doi/abs/10.1002/net.3230200503},
	doi = {10.1002/net.3230200503},
	number = {5},
	urldate = {2026-08-12},
	journal = {Networks},
	author = {Lauritzen, S. L. and Dawid, A. P. and Larsen, B. N. and Leimer, H.-G.},
	year = {1990},
	pages = {491--505}
}

@article{bongers2021foundations,
	title = {{Foundations of Structural Causal Models with Cycles and Latent Variables}},
	author = {Bongers, Stephan and Forr{\'e}, Patrick and Peters, Jonas and Mooij, Joris M.},
	journal = {The Annals of Statistics},
	volume = {49},
	number = {5},
	pages = {2885--2915},
	year = {2021},
	publisher = {Institute of Mathematical Statistics},
	doi = {10.1214/21-AOS2064},
	url = {https://doi.org/10.1214/21-AOS2064}
}

@article{halpern2016appropriate,
	title = {{Appropriate Causal Models and the Stability of Causation}},
	author = {Halpern, Joseph Y.},
	journal = {The Review of Symbolic Logic},
	volume = {9},
	number = {1},
	pages = {76--102},
	year = {2016},
	month = {Mar},
	publisher = {Cambridge University Press},
	doi = {10.1017/S1755020315000246},
	url = {https://doi.org/10.1017/S1755020315000246}
}

@inproceedings{rubenstein2017causal,
	title = {{Causal Consistency of Structural Equation Models}},
	author = {Rubenstein, Paul K. and Weichwald, Sebastian and Bongers, Stephan and Mooij, Joris M. and Janzing, Dominik and Grosse-Wentrup, Moritz and Sch{\"o}lkopf, Bernhard},
	booktitle = {Proceedings of the Thirty-Third Conference on Uncertainty in Artificial Intelligence},
	year = {2017},
	publisher = {AUAI Press},
	note = {Paper 11},
	url = {https://www.auai.org/uai2017/proceedings/papers/11.pdf}
}

@article{biehl2018expanding,
	title = {{Expanding the Active Inference Landscape: More Intrinsic Motivations in the Perception-Action Loop}},
	author = {Biehl, Martin and Guckelsberger, Christian and Salge, Christoph and Smith, Sim{\'o}n C. and Polani, Daniel},
	journal = {Frontiers in Neurorobotics},
	volume = {12},
	pages = {45},
	year = {2018},
	month = {Aug},
	doi = {10.3389/fnbot.2018.00045},
	url = {https://www.frontiersin.org/journals/neurorobotics/articles/10.3389/fnbot.2018.00045/full}
}

@article{barandiaran2009defining,
  title = {{Defining Agency: Individuality, Normativity, Asymmetry, and Spatio-temporality in Action}},
  author = {Barandiaran, Xabier E. and Di Paolo, Ezequiel and Rohde, Marieke},
  journal = {Adaptive Behavior},
  volume = {17},
  number = {5},
  pages = {367--386},
  year = {2009},
  month = {Oct},
  publisher = {SAGE Publications},
  doi = {10.1177/1059712309343819},
  url = {https://doi.org/10.1177/1059712309343819}
}

@misc{abel_plasticity_2025,
	title = {Plasticity as the {Mirror} of {Empowerment}},
	url = {http://arxiv.org/abs/2505.10361},
	doi = {10.48550/arXiv.2505.10361},
	urldate = {2025-07-28},
	publisher = {arXiv},
	author = {Abel, David and Bowling, Michael and Barreto, André and Dabney, Will and Dong, Shi and Hansen, Steven and Harutyunyan, Anna and Khetarpal, Khimya and Lyle, Clare and Pascanu, Razvan and Piliouras, Georgios and Precup, Doina and Richens, Jonathan and Rowland, Mark and Schaul, Tom and Singh, Satinder},
	month = may,
	year = {2025},
	note = {arXiv:2505.10361 [cs]},
}

@inproceedings{rosas2020causal,
	title={{Causal Blankets: Theory and Algorithmic Framework}},
	author={Rosas, Fernando E. and Mediano, Pedro A. M. and Biehl, Martin and Chandaria, Shamil and Polani, Daniel},
	booktitle={Active Inference},
	series={Communications in Computer and Information Science},
	volume={1326},
	pages={187--198},
	year={2020},
	publisher={Springer},
	doi={10.1007/978-3-030-64919-7_19},
	url={https://doi.org/10.1007/978-3-030-64919-7_19}
}

@inproceedings{biehl2017action,
	title={{Action and perception for spatiotemporal patterns}},
	author={Biehl, Martin and Polani, Daniel},
	booktitle={Proceedings of the Fourteenth European Conference on Artificial Life},
	pages={68--75},
	year={2017},
	publisher={MIT Press},
	doi={10.1162/isal_a_015},
	url={https://doi.org/10.1162/isal_a_015}
}

@article{kenton2023discovering,
	title={{Discovering agents}},
	author={Kenton, Zachary and Kumar, Ramana and Farquhar, Sebastian and Richens, Jonathan and MacDermott, Matt and Everitt, Tom},
	journal={Artificial Intelligence},
	volume={322},
	pages={103963},
	year={2023},
	publisher={Elsevier},
	doi={10.1016/j.artint.2023.103963},
	url={https://doi.org/10.1016/j.artint.2023.103963}
}

@article{friston2013life,
	title={{Life as we know it}},
	author={Friston, Karl},
	journal={Journal of The Royal Society Interface},
	volume={10},
	number={86},
	pages={20130475},
	year={2013},
	publisher={The Royal Society},
	doi={10.1098/rsif.2013.0475},
	url={https://doi.org/10.1098/rsif.2013.0475}
}

@article{bouckaert_chain_1998,
	title = {On chain graph models for description of conditional independence structures},
	volume = {26},
	issn = {0090-5364, 2168-8966},
	url = {https://projecteuclid.org/journals/annals-of-statistics/volume-26/issue-4/On-chain-graph-models-for-description-of-conditional-independence-structures/10.1214/aos/1024691250.full},
	doi = {10.1214/aos/1024691250},
	number = {4},
	urldate = {2026-10-12},
	journal = {The Annals of Statistics},
	publisher = {Institute of Mathematical Statistics},
	author = {Studený, Milan and Bouckaert, Remco R.},
	month = aug,
	year = {1998},
	pages = {1434--1495}
}

@article{montufar2015theory,
	title = {{A Theory of Cheap Control in Embodied Systems}},
	author = {Mont{\'u}far, Guido and Ghazi-Zahedi, Keyan and Ay, Nihat},
	journal = {PLOS Computational Biology},
	volume = {11},
	number = {9},
	pages = {e1004427},
	year = {2015},
	publisher = {Public Library of Science},
	doi = {10.1371/journal.pcbi.1004427},
	url = {https://doi.org/10.1371/journal.pcbi.1004427}
}

@inproceedings{panella2016bayesian,
	title = {{Bayesian Learning of Other Agents' Finite Controllers for Interactive POMDPs}},
	author = {Panella, Alessandro and Gmytrasiewicz, Piotr},
	booktitle = {Proceedings of the Thirtieth AAAI Conference on Artificial Intelligence},
	pages = {2530--2536},
	year = {2016},
	publisher = {AAAI Press},
	doi = {10.1609/aaai.v30i1.10136},
	url = {https://doi.org/10.1609/aaai.v30i1.10136}
}

@techreport{toussaint2006probabilistic,
	title = {{Probabilistic inference for solving (PO)MDPs}},
	author = {Toussaint, Marc and Harmeling, Stefan and Storkey, Amos},
	institution = {School of Informatics, University of Edinburgh},
	type = {Informatics Research Report},
	number = {EDI-INF-RR-0934},
	year = {2006},
	url = {https://homepages.inf.ed.ac.uk/amos/publications/ToussaintetAl2006ProbabilisticInferenceForSolvingPOMDPs.pdf}
}

@inproceedings{verma1990equivalence,
	title = {{Equivalence and Synthesis of Causal Models}},
	author = {Verma, Thomas and Pearl, Judea},
	booktitle = {Proceedings of the Sixth Conference on Uncertainty in Artificial Intelligence},
	pages = {220--227},
	year = {1990},
	url = {https://ftp.cs.ucla.edu/tech-report/1991-reports/910020.pdf}
}

@incollection{pearl2004graphical,
	title = {{Graphical Models for Probabilistic and Causal Reasoning}},
	author = {Pearl, Judea},
	booktitle = {Computer Science Handbook},
	editor = {Tucker, Allen B.},
	edition = {2},
	chapter = {70},
	pages = {70-1--70-18},
	year = {2004},
	publisher = {CRC Press},
	url = {https://ftp.cs.ucla.edu/pub/stat_ser/r236-2nd-edition-2011.pdf}
}

@article{richardson2002ancestral,
	title = {{Ancestral graph Markov models}},
	author = {Richardson, Thomas and Spirtes, Peter},
	journal = {The Annals of Statistics},
	volume = {30},
	number = {4},
	pages = {962--1030},
	year = {2002},
	publisher = {Institute of Mathematical Statistics},
	doi = {10.1214/aos/1031689015},
	url = {https://doi.org/10.1214/aos/1031689015}
}

@article{virgo2022embracing,
	title = {{Embracing sensorimotor history: Time-synchronous and time-unrolled Markov blankets in the free-energy principle}},
	author = {Virgo, Nathaniel and Rosas, Fernando E. and Biehl, Martin},
	journal = {Behavioral and Brain Sciences},
	volume = {45},
	pages = {e215},
	year = {2022},
	publisher = {Cambridge University Press},
	doi = {10.1017/S0140525X22000334},
	url = {https://doi.org/10.1017/S0140525X22000334}
}

@article{ali2009markov,
	title = {{Markov equivalence for ancestral graphs}},
	author = {Ali, R. Ayesha and Richardson, Thomas S. and Spirtes, Peter},
	journal = {The Annals of Statistics},
	volume = {37},
	number = {5B},
	pages = {2808--2837},
	year = {2009},
	publisher = {Institute of Mathematical Statistics},
	doi = {10.1214/08-AOS626},
	url = {https://doi.org/10.1214/08-AOS626}
}

@article{salge2011digested,
	title = {{Digested Information as an Information Theoretic Motivation for Social Interaction}},
	author = {Salge, Christoph and Polani, Daniel},
	journal = {Journal of Artificial Societies and Social Simulation},
	volume = {14},
	number = {1},
	pages = {5},
	year = {2011},
	doi = {10.18564/jasss.1699},
	url = {https://doi.org/10.18564/jasss.1699}
}

@article{moller2023emergence,
	title = {{Emergence of common concepts, symmetries and conformity in agent groups---an information-theoretic model}},
	author = {M{\"o}ller, Marco and Polani, Daniel},
	journal = {Interface Focus},
	volume = {13},
	number = {3},
	pages = {20230006},
	year = {2023},
	publisher = {The Royal Society},
	doi = {10.1098/rsfs.2023.0006},
	url = {https://doi.org/10.1098/rsfs.2023.0006}
}

@article{zahedi2013linear,
	title = {{Linear combination of one-step predictive information with an external reward in an episodic policy gradient setting: a critical analysis}},
	author = {Zahedi, Keyan and Martius, Georg and Ay, Nihat},
	journal = {Frontiers in Psychology},
	volume = {4},
	pages = {801},
	year = {2013},
	publisher = {Frontiers},
	doi = {10.3389/fpsyg.2013.00801},
	url = {https://doi.org/10.3389/fpsyg.2013.00801}
}

@article{capdepuy2012perception,
	title = {{Perception--action loops of multiple agents: informational aspects and the impact of coordination}},
	author = {Capdepuy, Philippe and Polani, Daniel and Nehaniv, Chrystopher L.},
	journal = {Theory in Biosciences},
	volume = {131},
	number = {3},
	pages = {149--159},
	year = {2012},
	publisher = {Springer},
	doi = {10.1007/s12064-011-0143-y},
	url = {https://doi.org/10.1007/s12064-011-0143-y}
}

@article{guckelsberger2014effects,
	title = {{Effects of Anticipation in Individually Motivated Behaviour on Survival and Control in a Multi-Agent Scenario with Resource Constraints}},
	author = {Guckelsberger, Christian and Polani, Daniel},
	journal = {Entropy},
	volume = {16},
	number = {6},
	pages = {3357--3378},
	year = {2014},
	publisher = {MDPI},
	doi = {10.3390/e16063357},
	url = {https://doi.org/10.3390/e16063357}
}

@article{salge2017empowerment,
	title = {{Empowerment As Replacement for the Three Laws of Robotics}},
	author = {Salge, Christoph and Polani, Daniel},
	journal = {Frontiers in Robotics and AI},
	volume = {4},
	pages = {25},
	year = {2017},
	publisher = {Frontiers},
	doi = {10.3389/frobt.2017.00025},
	url = {https://doi.org/10.3389/frobt.2017.00025}
}

@article{tiomkin2025process,
	title = {{Process empowerment for robust intrinsic motivation}},
	author = {Tiomkin, Stas and Salge, Christoph and Polani, Daniel},
	journal = {Journal of Physics: Complexity},
	volume = {6},
	number = {3},
	pages = {035011},
	year = {2025},
	publisher = {IOP Publishing},
	doi = {10.1088/2632-072X/adf2ec},
	url = {https://doi.org/10.1088/2632-072X/adf2ec}
}

@inproceedings{vandijk2011lookahead,
	title = {{Look-Ahead Relevant Information: Reducing Cognitive Burden over Prolonged Tasks}},
	author = {van Dijk, Sander G. and Polani, Daniel},
	booktitle = {2011 IEEE Symposium on Artificial Life (ALIFE)},
	pages = {46--53},
	year = {2011},
	publisher = {IEEE},
	doi = {10.1109/ALIFE.2011.5954664},
	url = {https://doi.org/10.1109/ALIFE.2011.5954664}
}

@article{zahedi2013quantifying,
	title = {{Quantifying Morphological Computation}},
	author = {Zahedi, Keyan and Ay, Nihat},
	journal = {Entropy},
	volume = {15},
	number = {5},
	pages = {1887--1915},
	year = {2013},
	publisher = {MDPI},
	doi = {10.3390/e15051887},
	url = {https://doi.org/10.3390/e15051887}
}

@article{salge2014changing,
	title = {{Changing the Environment Based on Empowerment as Intrinsic Motivation}},
	author = {Salge, Christoph and Glackin, Cornelius and Polani, Daniel},
	journal = {Entropy},
	volume = {16},
	number = {5},
	pages = {2789--2819},
	year = {2014},
	publisher = {MDPI},
	doi = {10.3390/e16052789},
	url = {https://doi.org/10.3390/e16052789}
}

@article{kaelbling1998planning,
	title = {{Planning and acting in partially observable stochastic domains}},
	author = {Kaelbling, Leslie Pack and Littman, Michael L. and Cassandra, Anthony R.},
	journal = {Artificial Intelligence},
	volume = {101},
	number = {1--2},
	pages = {99--134},
	year = {1998},
	doi = {10.1016/S0004-3702(98)00023-X},
	url = {https://people.csail.mit.edu/lpk/papers/aij98-pomdp.pdf}
}

@misc{duan2016rl2,
	title = {{{RL}$^2$: Fast Reinforcement Learning via Slow Reinforcement Learning}},
	author = {Duan, Yan and Schulman, John and Chen, Xi and Bartlett, Peter L. and Sutskever, Ilya and Abbeel, Pieter},
	year = {2016},
	eprint = {1611.02779},
	archivePrefix = {arXiv},
	primaryClass = {cs.AI},
	doi = {10.48550/arXiv.1611.02779},
	url = {https://arxiv.org/abs/1611.02779}
}

@inproceedings{vaswani2017attention,
	title = {{Attention Is All You Need}},
	author = {Vaswani, Ashish and Shazeer, Noam and Parmar, Niki and Uszkoreit, Jakob and Jones, Llion and Gomez, Aidan N. and Kaiser, Lukasz and Polosukhin, Illia},
	booktitle = {Advances in Neural Information Processing Systems},
	volume = {30},
	year = {2017},
	url = {https://arxiv.org/abs/1706.03762}
}

@book{sutton_reinforcement_2020,
	address = {Cambridge, Massachusetts London, England},
	edition = {Second},
	series = {Adaptive computation and machine learning},
	title = {Reinforcement learning: an introduction},
	isbn = {978-0-262-03924-6},
	shorttitle = {Reinforcement learning},
	publisher = {The MIT Press},
	author = {Sutton, Richard S. and Barto, Andrew},
	year = {2018},
}

@article{fuster_prefrontal_1990,
	title = {Prefrontal {Cortex} and the {Bridging} of {Temporal} {Gaps} in the {Perception}-{Action} {Cycle}},
	volume = {608},
	issn = {1749-6632},
	url = {https://onlinelibrary.wiley.com/doi/abs/10.1111/j.1749-6632.1990.tb48901.x},
	doi = {10.1111/j.1749-6632.1990.tb48901.x},
	number = {1},
	urldate = {2026-11-03},
	journal = {Annals of the New York Academy of Sciences},
	author = {Fuster, Joaquin M.},
	year = {1990},
	pages = {318--336},
}

@incollection{clark_mb_2017,
	title = {How to {Knit} {Your} {Own} {Markov} {Blanket}: {Resisting} the {Second} {Law} with {Metamorphic} {Minds}},
	shorttitle = {How to {Knit} {Your} {Own} {Markov} {Blanket}},
	url = {http://www.predictive-mind.net/DOI?isbn=9783958573031},
	doi = {10.15502/9783958573031},
	urldate = {2024-06-06},
	booktitle = {Philosophy and Predictive Processing},
	publisher = {MIND Group},
	author = {Clark, Andy},
	editor = {Metzinger, Thomas and Wiese, Wanja},
	year = {2017}
}

@misc{macdermott_measuring_2024,
	title = {Measuring {Goal}-{Directedness}},
	url = {http://arxiv.org/abs/2412.04758},
	doi = {10.48550/arXiv.2412.04758},
	urldate = {2026-11-10},
	publisher = {arXiv},
	author = {MacDermott, Matt and Fox, James and Belardinelli, Francesco and Everitt, Tom},
	month = dec,
	year = {2024},
	note = {arXiv:2412.04758 [cs.AI]}
}

@misc{heins_collective_2026,
	title = {Collective {Sensing} as {Emergent} {Bayesian} {Inference}},
	url = {http://arxiv.org/abs/2610.04415},
	doi = {10.48550/arXiv.2610.04415},
	urldate = {2026-11-10},
	publisher = {arXiv},
	author = {Heins, Conor},
	month = oct,
	year = {2026},
	note = {arXiv:2610.04415 [nlin.AO]
version: 1}
}

@article{berdahl_emergent_2013,
	title = {Emergent {Sensing} of {Complex} {Environments} by {Mobile} {Animal} {Groups}},
	volume = {339},
	url = {https://www.science.org/doi/10.1126/science.1225883},
	doi = {10.1126/science.1225883},
	number = {6119},
	urldate = {2026-11-10},
	journal = {Science},
	publisher = {American Association for the Advancement of Science},
	author = {Berdahl, Andrew and Torney, Colin J. and Ioannou, Christos C. and Faria, Jolyon J. and Couzin, Iain D.},
	month = feb,
	year = {2013},
	pages = {574--576},
}

@misc{rubenstein_deterministicODEs_2018,
	title = {From {Deterministic} {ODEs} to {Dynamic} {Structural} {Causal} {Models}},
	url = {http://arxiv.org/abs/1608.08028},
	doi = {10.48550/arXiv.1608.08028},
	urldate = {2026-10-07},
	publisher = {arXiv},
	author = {Rubenstein, Paul K. and Bongers, Stephan and Schoelkopf, Bernhard and Mooij, Joris M.},
	month = jul,
	year = {2018},
	note = {arXiv:1608.08028 [cs.AI]},
}

@article{friston_strangeparticles_2023,
	title = {Path integrals, particular kinds, and strange things},
	volume = {47},
	issn = {15710645},
	url = {https://linkinghub.elsevier.com/retrieve/pii/S1571064523001094},
	doi = {10.1016/j.plrev.2023.08.016},
	urldate = {2026-03-04},
	journal = {Physics of Life Reviews},
	author = {Friston, Karl and Da Costa, Lancelot and Sakthivadivel, Dalton A.R. and Heins, Conor and Pavliotis, Grigorios A. and Ramstead, Maxwell and Parr, Thomas},
	month = dec,
	year = {2023},
	pages = {35--62},
}

@article{bertschinger_autonomy_2008,
	series = {Modelling {Autonomy}},
	title = {Autonomy: {An} information theoretic perspective},
	volume = {91},
	issn = {0303-2647},
	shorttitle = {Autonomy},
	url = {https://www.sciencedirect.com/science/article/pii/S0303264707001037},
	doi = {10.1016/j.biosystems.2007.05.018},
	number = {2},
	urldate = {2026-11-11},
	journal = {Biosystems},
	author = {Bertschinger, Nils and Olbrich, Eckehard and Ay, Nihat and Jost, Jürgen},
	month = feb,
	year = {2008},
	pages = {331--345},
}

@article{halpern_intention_2018,
	title = {Towards {Formal} {Definitions} of {Blameworthiness}, {Intention}, and {Moral} {Responsibility}},
	volume = {32},
	copyright = {Copyright (c)},
	issn = {2374-3468},
	url = {https://ojs.aaai.org/index.php/AAAI/article/view/11557},
	doi = {10.1609/aaai.v32i1.11557},
	number = {1},
	urldate = {2026-11-11},
	journal = {Proceedings of the AAAI Conference on Artificial Intelligence},
	author = {Halpern, Joseph and Kleiman-Weiner, Max},
	month = apr,
	year = {2018},
}

@article{steward_whoaretheagents_2026,
	title = {Who are the agents?},
	volume = {208},
	issn = {1573-0964},
	url = {https://doi.org/10.1007/s11229-026-05863-9},
	doi = {10.1007/s11229-026-05863-9},
	number = {5},
	urldate = {2026-11-05},
	journal = {Synthese},
	author = {Steward, Helen},
	month = oct,
	year = {2026},
	pages = {207},
}

@article{martinelli_taxonomy_2025,
	title = {A taxonomy of agents},
	volume = {28},
	issn = {1386-9795},
	url = {https://www.tandfonline.com/doi/full/10.1080/13869795.2025.2521296},
	doi = {10.1080/13869795.2025.2521296},
	number = {3},
	urldate = {2026-11-12},
	journal = {Philosophical Explorations},
	publisher = {Routledge},
	author = {Martinelli, Emanuele},
	month = sep,
	year = {2025},
	pages = {285--302},
}

@article{beer_dynamical_1995,
	title = {A dynamical systems perspective on agent-environment interaction},
	volume = {72},
	issn = {0004-3702},
	url = {https://www.sciencedirect.com/science/article/pii/000437029400005L},
	doi = {10.1016/0004-3702(94)00005-L},
	number = {1--2},
	urldate = {2026-11-12},
	journal = {Artificial Intelligence},
	author = {Beer, Randall D.},
	month = jan,
	year = {1995},
	pages = {173--215},
}

@misc{orseau_agents_2018,
	title = {Agents and {Devices}: {A} {Relative} {Definition} of {Agency}},
	shorttitle = {Agents and {Devices}},
	url = {http://arxiv.org/abs/1805.12387},
	doi = {10.48550/arXiv.1805.12387},
	urldate = {2026-10-02},
	publisher = {arXiv},
	author = {Orseau, Laurent and McGill, Simon McGregor and Legg, Shane},
	month = may,
	year = {2018},
	note = {arXiv:1805.12387 [cs.LG]},
}

@article{shalizi2001computational,
	title = {{Computational Mechanics: Pattern and Prediction, Structure and Simplicity}},
	author = {Shalizi, Cosma Rohilla and Crutchfield, James P.},
	journal = {Journal of Statistical Physics},
	volume = {104},
	issue = {3--4},
	pages = {817--879},
	numpages = {63},
	year = {2001},
	month = {Aug},
	publisher = {Springer},
	doi = {10.1023/A:1010388907793},
	url = {https://doi.org/10.1023/A:1010388907793}
}

@article{rissanen1978modeling,
	title = {{Modeling by shortest data description}},
	author = {Rissanen, Jorma},
	journal = {Automatica},
	volume = {14},
	issue = {5},
	pages = {465--471},
	numpages = {7},
	year = {1978},
	month = {Sep},
	publisher = {Elsevier},
	doi = {10.1016/0005-1098(78)90005-5},
	url = {https://doi.org/10.1016/0005-1098(78)90005-5}
}
\endgroup

\appendix

\section{Formalism of structural causal models (SCMs)}\label{sec:SCMs}

Our framework relies on structural causal models (SCM) \citep{pearl2009causality} and their graphical
representations. An SCM posits that a suitable set of \textit{endogenous} variables, denoted by $X$,
describes the relevant aspects of the system to predict, observe and intervene upon. They obey
deterministic functional relationships. Stochasticity is allowed in the model via a set $E$ of
\textit{exogenous} random variables with joint distribution $\mathbb{P}_E$. Throughout this work, we
assume that the set $X$ is finite. Variables in $X$ and $E$ have non-empty state spaces,
$\mathcal{X}$ and $\mathcal{E}$ referring to the Cartesian product of their respective state spaces.
In an SCM, the value each endogenous variable in $X$ takes is fully determined by the associated
structural mechanism, a function in the set $f$ defined on the full product space $\mathcal{X}
\times \mathcal{E}$. All state spaces are understood as measurable spaces and all functions between
states spaces are also assumed measurable. We adopt a definition of SCMs akin to that in
\citet{halpern2016appropriate}.

\begin{definition}[Structural Causal Model (SCM)]
A structural causal model (SCM) is a tuple
	\begin{align}
		\label{eq:scm-tuple}
		\mathcal M
		=
		(X,E,f,\mathbb P_E),
	\end{align}
where $X=(X_i)_{i\in\mathcal V}$ and $E=(E_j)_{j\in\mathcal U}$ are collections of endogenous and
exogenous variables, respectively, $\mathbb P_E$ is the joint distribution of the exogenous
variables, and $f=(f_i)_{i\in\mathcal V}$ is a collection of structural mechanisms defining
	\begin{align} \label{eq:def_structural_eq}
		X_i=f_i(X,E),
		\qquad i\in\mathcal V.
	\end{align}
\end{definition}

Throughout this work, we assume that the exogenous background, $(E, \mathbb{P}_E)$, is shared by
SCMs over endogenous variables $X$ that describe the same system. Keeping the exogenous context
fixed simplifies the comparison and construction of model transformations. It does not restrict the
class of individual SCMs: models originally defined over different exogenous backgrounds $U$ and $V$
can be represented over a common background $E=(U,V)$, equipped with a joint distribution whose
marginals coincide with the original distributions. Each model then depends only on its original
exogenous variables.

In general, for each endogenous variable $X_i$ in $X$, a subset only of the endogenous variables
actually have a non-trivial, direct causal influence on $X_i$. This subset is called the parent set
of $X_i$ in the model $\mathcal{M}$.

\begin{definition}[Parents and causal graph]
	Let $\mathcal M=(X,E,f,\mathbb P_E)$ be an SCM.
	For each $X_i\in X$, the \emph{parent set} $\operatorname{pa}_{\mathcal M}(X_i)$ is the smallest
	subset of $X$ such that there exists a function $h_i$ satisfying
\begin{align}
	\label{eq:structural-mechanism-parents}
	f_i(X,E)
	=
	h_i\bigl(\operatorname{pa}_{\mathcal M}(X_i),E\bigr),
\end{align}
for every assignment of $X$ and $E$.

	The \emph{causal graph} $G_{\mathcal M}$ has vertex set $X$ and contains an edge $X_j\to X_i$ if
	and only if $	X_j\in\operatorname{pa}_{\mathcal M}(X_i)$.
\end{definition}
Each structural mechanism for a variable of interest therefore admits a minimal form (see \citet[p.
318]{pearl2009causality} and \citet[Definition 2.10]{bongers2021foundations}) as a function of its
parent set only and of the exogenous variables. The parents are the variables that bear a
non-trivial functional relationship to this variable and are often interpreted as the set of its
direct causes.  This definition of structural mechanisms licenses a graphical representation of the
model that summarizes the direct causal influences between the endogenous variables that describe
the system according to the SCM.

It is also useful to reverse the picture, and to construct a graph that summarizes all causal
influences realized over an entire class of SCMs defined over variables $X$.

\begin{definition}[Union causal graph]
	\label{def:union-causal-graph}
	Let $\mathfrak M$ be a family of SCMs with the same endogenous variables $X$.
	For each $X_i\in X$, define
	\begin{align}
		\label{eq:union-parent-set}
		\operatorname{pa}_{\mathfrak M}(X_i)
		:=
		\bigcup_{\mathcal M\in\mathfrak M}
		\operatorname{pa}_{\mathcal M}(X_i).
	\end{align}
	The \emph{union causal graph} $G_{\mathfrak M}$ has vertex set $X$ and contains an edge $X_j\to
	X_i$ if and only if $	X_j\in\operatorname{pa}_{\mathfrak M}(X_i)$.
\end{definition}

A union graph represents the possible causal dependencies achieved across a model class, rather than
those of a single model. While each edge is present in at least one model of the class, all edges
need not be realized simultaneously in any one SCM in the family. The edge set of the causal graph
$G_\mathcal{M}$ associated with a specific SCM $\mathcal{M}$ in the model family is a subset of the
maximal graph. These union causal graphs constitute the foundation for canonical percept-action
loops (PAL) networks that we propose.

Causal graphs are also a convenient tool to investigate certain properties of SCMs. In particular,
characterizing paths in the graph provides information about causal ordering and solvability.

\begin{definition}[Acyclic SCM and causal ordering]
	An SCM $\mathcal M$ is \emph{acyclic} if its causal graph $G_{\mathcal M}$ contains no directed
	cycles, including	self-loops.
    A \emph{causal ordering} of an acyclic SCM $\mathcal M$ is a total ordering $X_1\prec\cdots\prec
    X_n$ such that
	\begin{align}
		\label{eq:causal-ordering-parent-condition}
		\operatorname{pa}_{\mathcal M}(X_i)
		\subseteq \{X_1,\ldots,X_{i-1}\},
		\qquad i=1,\ldots,n.
	\end{align}
\end{definition}
For acyclic SCMs, evaluating the structural equations in a causal
ordering yields a unique solution for each exogenous assignment
and hence a unique joint distribution for the given exogenous
distribution. Further, acyclicity is preserved under perfect interventions
and structural marginalization \citep{bongers2021foundations}.

Finally, causal models provide predictions beyond observations only: they allow to model
interventions on the system as well.

\begin{definition}[Perfect intervention]
	Let $\mathcal M=(X,E,f,\mathbb P_E)$ be an SCM with endogenous variables $X=(X_i)_{i\in\mathcal
	V}$.
	For $I\subseteq\mathcal V$ and an assignment $x_I=(x_i)_{i\in I}\in\mathcal X_I
	:=\prod_{i\in I}\mathcal X_i$, the \emph{perfect intervention} 	$\iota:=\operatorname{do}(X_I=x_I)$
	yields the intervened SCM $\mathcal M^\iota:=(X,E,f^\iota,\mathbb P_E)$, where
	$f^\iota=(f_i^\iota)_{i\in\mathcal V}$ is given by
	\begin{align}
		\label{eq:perfect-intervention-mechanisms}
		f_i^\iota(X,E)
		:=
		\begin{cases}
			x_i, & i\in I,\\
			f_i(X,E), & i\notin I.
		\end{cases}
	\end{align}
	The case $I=\varnothing$ is called the \emph{null intervention}, denoted by
	$\operatorname{do}(\varnothing)$, and leaves $\mathcal M$ unchanged.
\end{definition}

Interventions are actions carried by an external experimenter that can constrain the values of
certain endogenous variables of the model. As a result, the distribution of downstream variables can
be modified even though structural mechanisms over non-intervened upon variables are unchanged.
Perfect interventions in particular replace the structural mechanisms of the variables intervened
upon by specific deterministic values. As a result of this operation, the causal graph is also
modified. It is a subgraph of the causal graph for the null intervention, and therefore, is also
acyclic and admits a unique solution for every assignment of $E$. We write $\mathbb P_{X,E}^{\iota}$
for the joint distribution obtained by drawing $E\sim\mathbb P_E$ and solving the structural
equations of $\mathcal M^\iota$, and $\mathbb P_X^{\iota}$ for its marginal on $X$.

\section{Additional construction details}

\subsection{Restricted memory placements}\label{sec:condensed-restricted-placement-figure}

\begin{figure}[htb]
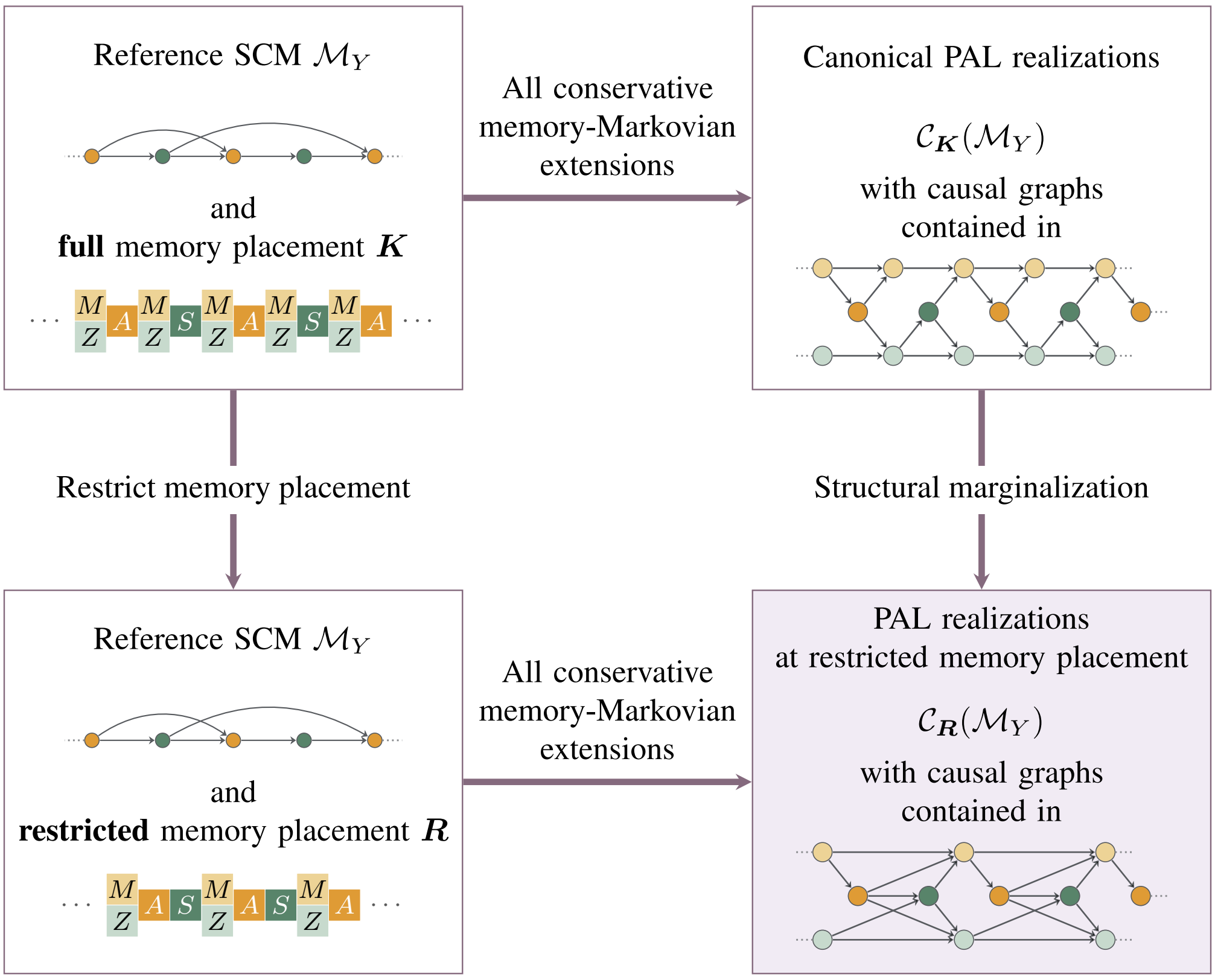

    \centering
     % The compatibility proposition illustrated for a grouped reference SCM.
% Full memory placement above; both memories retained only before actions below.
% Prepare the codes and graphs outside the outer TikZ picture.
\ifdefined\PALPlacementFullCodeBox\else%
  \newsavebox{\PALPlacementFullCodeBox}%
  \newsavebox{\PALPlacementRestrictedCodeBox}%
  \newsavebox{\PALPlacementFullGraphBox}%
  \newsavebox{\PALPlacementRestrictedGraphBox}%
  \newsavebox{\PALPlacementReferenceGraphBox}%
\fi%
\begingroup%
\def\PALTrimTrailingAgentMemory{1}%
\sbox{\PALPlacementFullCodeBox}{%
  \small\PALMemoryWindowCode[4.4ex]{AS}{AS}{2}}%
\sbox{\PALPlacementRestrictedCodeBox}{%
  \small\PALMemoryWindowCode[4.4ex]{A}{A}{2}}%
\def\n{0}\def\m{2}%
\def\PALScale{1}%
\def\PALSlicePitch{1.55}%
\def\PALMemoryHeight{0.48}%
\def\PALNodeDiameter{6pt}%
\def\PALLineWidth{0.5pt}%
\def\PALMemoryLabels{0}%
\def\PALObservableLabels{0}%
\def\PALCenterInCell{1}%
\def\PALVariant{0}%
\sbox{\PALPlacementFullGraphBox}{%
  \input{pal_miniatures/mini_pal_network.tex}}%
\def\PALVariant{5}%
\sbox{\PALPlacementRestrictedGraphBox}{%
  \input{pal_miniatures/mini_pal_network.tex}}%
% The same schematic reference DAG is used in both left boxes.
% Its five nodes match the observable window of the PAL thumbnails.
\sbox{\PALPlacementReferenceGraphBox}{%
  \begin{tikzpicture}[
    x=1cm,y=1cm,
    reference dot/.style={circle,draw=palEdge,line width=0.3pt,
      minimum size=4.5pt,inner sep=0pt,outer sep=0pt},
    reference edge/.style={draw=palEdge,-{Stealth[length=1.8pt,width=2.5pt]},
      line width=0.4pt,shorten >=0.25pt,shorten <=0.25pt},
    reference continuation/.style={densely dotted,line width=0.55pt,palEdge!70}]
    \foreach \j in {0,...,4} {
      \ifodd\j
        \node[reference dot,fill=palPercept] (reference \j)
          at ({0.775*\j},0) {};
      \else
        \node[reference dot,fill=palAction] (reference \j)
          at ({0.775*\j},0) {};
      \fi
    }
    \foreach \j in {0,...,3} {
      \pgfmathtruncatemacro{\jnext}{\j+1}
      \draw[reference edge] (reference \j) -- (reference \jnext);
    }
    \draw[reference edge] (reference 0) to[bend left=35] (reference 2);
    \draw[reference edge] (reference 1) to[bend left=30] (reference 4);
    \draw[reference continuation] (reference 0) -- ++(-0.3,0);
    \draw[reference continuation] (reference 4) -- ++(0.3,0);
  \end{tikzpicture}}%
\begin{tikzpicture}[
  placement object/.style={rectangle,draw=palUnlabelled,line width=0.45pt,
    align=center,text width=4.6cm,minimum height=4.2cm,inner sep=6pt,
    font=\small},
  placement arrow/.style={draw=palUnlabelled,-{Stealth[length=5pt, width=5pt]},line width=2pt},
  placement label/.style={font=\small,align=center,inner sep=3pt},
  placement title/.style={placement label,text width=4.8cm},
  placement illustration/.style={inner sep=0pt,outer sep=0pt}]
  \node[placement object] (inputK) at (0,0) {};
  \node[placement object] (outputK) at (8.2,0) {};
  \node[placement object] (inputR) at (0,-6.4) {};
  \node[placement object,fill=palUnassignedMemory!70, draw=palUnlabelled] (outputR)
    at (8.2,-6.4) {};

  \node[placement title] at (0,1.55)
    {Reference SCM $\mathcal M_Y$};
  \node[placement illustration] at (0,0.65)
    {\usebox{\PALPlacementReferenceGraphBox}};
  \node[placement title] at (0,-0.35)
    {and \\ \textbf{full} memory placement $\boldsymbol K$};
  \node[placement illustration] at (0,-1.35)
    {\usebox{\PALPlacementFullCodeBox}};

  \node[placement title] at (8.2,1.55)
    {Canonical PAL realizations};
  \node[placement label] at (8.2,0.65)
    {$\mathcal{C}_{\boldsymbol K}(\mathcal M_Y)$};
  \node[placement title] at (8.2,-0.1)
    {with causal graphs\\contained in};
  \node[placement illustration] at (8.2,-1.25)
    {\usebox{\PALPlacementFullGraphBox}};

  \node[placement title] at (0,-4.85)
    {Reference SCM $\mathcal M_Y$};
  \node[placement illustration] at (0,-5.75)
    {\usebox{\PALPlacementReferenceGraphBox}};
  \node[placement title] at (0,-6.75)
    {and\\ \textbf{restricted} memory placement $\boldsymbol R$};
  \node[placement illustration] at (0,-7.75)
    {\usebox{\PALPlacementRestrictedCodeBox}};

  \node[placement title] at (8.2,-4.85)
    {PAL realizations \\ at restricted memory placement};
  \node[placement label] at (8.2,-5.75)
    {$\mathcal{C}_{\boldsymbol R}(\mathcal M_Y)$};
  \node[placement title] at (8.2,-6.5)
    {with causal graphs\\contained in};
  \node[placement illustration] at (8.2,-7.65)
    {\usebox{\PALPlacementRestrictedGraphBox}};

  \draw[placement arrow] (inputK.east) --
    node[placement label,above=3pt,text width=3.05cm]
    {All conservative\\memory-Markovian\\extensions} (outputK.west);
  \draw[placement arrow] (inputR.east) --
    node[placement label,above=3pt,text width=3.05cm]
    {All conservative\\memory-Markovian\\extensions} (outputR.west);
  \draw[placement arrow] (inputK.south) --
    node[placement label,fill=white]
    {Restrict memory placement}
    (inputR.north);
  \draw[placement arrow] (outputK.south) --
    node[placement label,fill=white]
    {Structural marginalization}
    (outputR.north);
\end{tikzpicture}%
\endgroup%
     \caption{Two equivalent routes to PAL realizations on restricted memory placements
     (Proposition \ref{prop:memory-placement-consistency}). Both start from an ordered reference SCM, an action
     selection, and a full memory placement (top left). The top route first constructs canonical PAL
     realizations as in \Cref{fig:pal-realization-steps-horizontal-compact}, then structurally marginalizes
     memories outside the restricted placement. The bottom route first restricts the placement, then
     constructs the corresponding PAL realizations. Both routes yield the same class of
     realizations.}
     \label{fig:pal-memory-marginalization}
\end{figure}

Proposition \ref{prop:memory-placement-consistency} in the main text establishes that PAL realizations with different memory placements are compatible via structural marginalization. As a result, there are two ways to derive a PAL graph with respect to a restricted memory placement, which we show in Figure \ref{fig:pal-memory-marginalization}. One way is to first restrict the full memory placement, and then to construct a compatible memory-Markovian extension on the chosen memory variables (lower path in Figure \ref{fig:pal-memory-marginalization}. Alternatively, one can first build the canonical PAL graph, and structurally marginalize the memory variables that are not retained by the chosen memory placement (top path in Figure \ref{fig:pal-memory-marginalization}). These constructions are also exemplified in Figure \ref{fig:application-school-of-fish} in the main text.

\section{Relation to existing models of percept-action loops}\label{sec:existing-pal-models}

\subsection{Recovering other causal and graphical accounts of percept--action loops} \

Multiple definitions have been proposed for percept-action loops using the causality formalism. In this section, we compare how PAL realizations compare to alternative approaches. We summarize
this comparison in Table \ref{tab:pal-two-step-recovery}, where the target percept-action loop networks
are shown in the third column.

% Comparison of memory marginalizations and restrictions for literature PAL models.
% The spacing and caption placement follow the single-column CLeaR/JMLR layout.
\begin{table}[p]
\centering
\caption{Comparison of PAL realizations with existing causal percept--action loop graphs. Starting
from the canonical PAL graph in Figure~\ref{fig:canonical-agent-environment-pal}, crossed nodes in
the first column are marginalized. The second column gives restrictions that remove the additional
light-purple edges, the third shows the resulting PAL realization, and the fourth lists matching
models from the literature.}
\label{tab:pal-two-step-recovery}
\vspace{2pt}
\begingroup
% Table-only layout: center the visible DAG and multiline cell contents.
% Input within the comparison table's local group.
\def\PALCenterInCell{1}
\providecommand{\PALTableStack}[2][c]{%
  \begingroup\mathsurround=0pt
  $\vcenter{\hbox{\shortstack[#1]{#2}}}$%
  \endgroup}
% Fit wide tables without enlarging compact ones after removing blank margins.
\providecommand{\PALFitTable}[1]{%
  \begingroup
  \sbox0{#1}%
  \ifdim\wd0>\linewidth
    \resizebox{\linewidth}{!}{\usebox0}%
  \else
    \usebox0%
  \fi
  \endgroup}

\providecommand{\PALReference}[2]{#1~\cite{#2}}
\newcommand{\PALTableHeader}[1]{%
  \parbox[c]{\linewidth}{\centering\bfseries #1}}
\newcommand{\PALGraphCell}[1]{%
  \parbox[c]{\linewidth}{\centering\resizebox{0.94\linewidth}{!}{#1}}}
% Result graphs have asymmetric visual weight because of their continuation
% marks.  Use nearly all available width and shift the resized box slightly
% left, while retaining enough padding to keep the complete graph in the cell.
\newcommand{\PALResultGraphCell}[1]{%
  \parbox[c]{\linewidth}{\centering
    \makebox[\linewidth][c]{\hspace*{-1.25pt}%
      \resizebox{0.96\linewidth}{!}{#1}%
      \hspace*{1.25pt}}}}
\newcommand{\PALRestrictionCell}[1]{%
  \parbox[c]{\linewidth}{\vspace{6pt}\raggedright #1\par\vspace{6pt}}}
\newcommand{\PALLiteratureCell}[1]{%
  \parbox[c]{\linewidth}{\vspace{2pt}\raggedright #1\par\vspace{2pt}}}
\newcommand{\PALTwoStepPanel}[2]{%
  \begingroup
  \endlinechar=-1\relax
  \def\PALFullRecoveryCase{#1}\def\PALFullRecoveryStage{#2}%
  \def\PALFullRecoveryScale{0.85}%
  \input{pal_miniatures/mini_pal_full_recovery.tex}%
  \endgroup}
\newcommand{\PALMarginalPanel}[1]{%
  \begingroup
  \endlinechar=-1\relax
  \def\PALFullRecoveryCase{#1}\def\PALFullRecoveryStage{2}%
  \def\PALFullRecoveryMarginalDisplay{1}%
  \def\PALFullRecoveryScale{0.85}%
  \input{pal_miniatures/mini_pal_full_recovery.tex}%
  \endgroup}
\newcommand{\PALTwoStepResult}[1]{%
  \begingroup
  \endlinechar=-1\relax
  \ifnum#1=0
    \def\PALFullRecoveryCase{0}\def\PALFullRecoveryStage{2}%
    \def\PALFullRecoveryScale{0.85}%
    \input{pal_miniatures/mini_pal_full_recovery.tex}%
  \else
    \def\PALRecoveryCase{#1}\def\PALRecoveryMarked{0}%
    \def\PALRecoveryScale{0.85}%
    % Shared renderer for the paired diagrams in the graphical comparison table.
% Cases: 0 full, 1 Ay-type, 2 Biehl 2018, 3 Biehl--Polani,
%        4 Klyubin, 5 reactive, 6 Salge with memory, 7 Moller--Polani,
%        8 fully observable reactive (van Dijk--Polani).
% Marked=1 shows the canonical construction; Marked=0 its retained PAL.
% Both panels use the same interior time window and node positions.
\begingroup
\providecommand{\PALRecoveryCase}{1}
\providecommand{\PALRecoveryMarked}{1}
\providecommand{\PALRecoveryScale}{0.94}
% Show three complete cycles in the literature rows, retaining the existing
% two-cycle full-form panel. Keep the same overall width in both cases.
\providecommand{\PALRecoveryCycles}{3}
\ifnum\PALRecoveryCase=0 \def\PALRecoveryCycles{2}\fi
\pgfmathtruncatemacro{\PRLast}{\PALRecoveryCycles-1}
\pgfmathtruncatemacro{\PRLastTransition}{\PALRecoveryCycles-2}
\pgfmathsetmacro{\PRPitch}{3.3/(\PALRecoveryCycles-0.5)}
\def\PRDot#1#2#3#4{%
  \node[pr dot,fill=#4] (#1) at (#2,#3) {};}
\def\PREdgeCross#1{%
  \draw[white,line width=1.7pt]
    ([xshift=-1.7pt,yshift=-1.7pt]#1) -- ([xshift=1.7pt,yshift=1.7pt]#1)
    ([xshift=-1.7pt,yshift=1.7pt]#1) -- ([xshift=1.7pt,yshift=-1.7pt]#1);
  \draw[black,line width=0.55pt]
    ([xshift=-1.7pt,yshift=-1.7pt]#1) -- ([xshift=1.7pt,yshift=1.7pt]#1)
    ([xshift=-1.7pt,yshift=1.7pt]#1) -- ([xshift=1.7pt,yshift=-1.7pt]#1);}
\def\PRNodeCross#1{%
  \node[inner sep=0pt,outer sep=0pt,text=black,font=\normalsize]
    at (#1.center) {$\times$};}
% A removed input is drawn only in the marked panel. The fourth argument
% positions its cross away from crossings with other arrows.
\def\PRArrow#1#2#3#4{%
  \ifnum#3=1
    \ifnum\PALRecoveryMarked=1
      \draw[pr edge,palEdge!60] (#1) -- coordinate[pos=#4] (pr cross) (#2);
      \PREdgeCross{pr cross}
    \fi
  \else
    \draw[pr edge] (#1) -- (#2);
  \fi}
\begin{tikzpicture}[
  x=1cm,y=1cm,scale=\PALRecoveryScale,
  baseline={([yshift=-0.5ex]current bounding box.center)},
  pr dot/.style={circle,draw=palEdge,line width=0.3pt,minimum size=4.9pt,
    inner sep=0pt,outer sep=0pt},
  pr edge/.style={draw=palEdge,-{Stealth[length=2.2pt,width=2.7pt]},line width=0.4pt,
    shorten >=0.5pt,shorten <=0.5pt},
  pr continuation/.style={densely dotted,line width=0.5pt,palEdge!70}]

\foreach \k in {0,...,\PRLast} {
  \pgfmathsetmacro{\prx}{\PRPitch*\k}
  \PRDot{A\k}{\prx}{0}{palAction}
  \PRDot{S\k}{\prx+0.5*\PRPitch}{0}{palPercept}
}

\ifnum\PALRecoveryCase=8
  % The percept is the fully observed world state; no memories remain.
  \foreach \k in {0,...,\PRLast} {\PRArrow{A\k}{S\k}{0}{0.5}}
  \foreach \k in {0,...,\PRLastTransition} {
    \pgfmathtruncatemacro{\kp}{\k+1}
    \PRArrow{S\k}{A\kp}{0}{0.5}
    \draw[pr edge] (S\k) to[bend right=30] (S\kp);
  }
\else
\ifnum\PALRecoveryCase=0
  % Full canonical form: memories immediately before both interfaces.
  \foreach \k in {0,1} {
    \pgfmathsetmacro{\prx}{2.2*\k}
    \PRDot{M\k}{\prx-0.55}{0.65}{palAgentMemory}
    \PRDot{N\k}{\prx+0.55}{0.65}{palAgentMemory}
    \PRDot{Z\k}{\prx-0.55}{-0.65}{palEnvironmentMemory}
    \PRDot{W\k}{\prx+0.55}{-0.65}{palEnvironmentMemory}
    \PRArrow{M\k}{A\k}{0}{0.5}
    \PRArrow{M\k}{N\k}{0}{0.5}
    \PRArrow{A\k}{N\k}{0}{0.5}
    \PRArrow{Z\k}{W\k}{0}{0.5}
    \PRArrow{A\k}{W\k}{0}{0.5}
    \PRArrow{W\k}{S\k}{0}{0.5}
  }
  \PRArrow{N0}{M1}{0}{0.5}
  \PRArrow{S0}{M1}{0}{0.5}
  \PRArrow{W0}{Z1}{0}{0.5}
  \PRArrow{S0}{Z1}{0}{0.5}
  \foreach \id in {M0,Z0} {\draw[pr continuation] (\id) -- ++(-0.25,0);}
  \foreach \id in {N1,W1} {\draw[pr continuation] (\id) -- ++(0.25,0);}
\else
  % The temporal reductions retain one memory per subsystem and cycle.
  \def\prmphase{0}
  \def\przphase{1}
  \ifnum\PALRecoveryCase=3 \def\przphase{0}\fi
  \ifnum\PALRecoveryCase=4 \def\prmphase{1}\fi
  \ifnum\PALRecoveryCase=7 \def\prmphase{1}\fi
  \def\prpostagent{0}\def\prcutaction{0}
  \ifnum\PALRecoveryCase=4 \def\prpostagent{1}\fi
  \ifnum\PALRecoveryCase=7 \def\prpostagent{1}\def\prcutaction{1}\fi
  \foreach \k in {0,...,\PRLast} {
    \pgfmathsetmacro{\prx}{\PRPitch*\k}
    \pgfmathsetmacro{\prmx}{\prx+\PRPitch*(-0.25+0.5*\prmphase)}
    \pgfmathsetmacro{\przx}{\prx+\PRPitch*(-0.25+0.5*\przphase)}
    \PRDot{Z\k}{\przx}{-0.65}{palEnvironmentMemory}
    \ifnum\PALRecoveryCase=5
      \ifnum\PALRecoveryMarked=1
        % The whole memory is a percept copy and is eliminated.
        \PRDot{M\k}{\prmx}{0.65}{palPercept}
      \fi
    \else
      \ifnum\PALRecoveryCase=6
        \ifnum\PALRecoveryMarked=1
          % A small compound node M=(Q,B): only its percept-colored B part is removed.
          \node[rectangle,rounded corners=4pt,draw=palEdge!70,line width=0.3pt,
            minimum width=8pt,minimum height=16pt,inner sep=0pt,outer sep=0pt]
            (M\k) at (\prmx,0.65) {};
          \node[pr dot,minimum size=5.2pt,fill=palAgentMemory]
            (Q\k) at ([yshift=4pt]M\k.center) {};
          \node[pr dot,minimum size=5.2pt,fill=palPercept]
            (B\k) at ([yshift=-4pt]M\k.center) {};
        \else
          \PRDot{M\k}{\prmx}{0.65}{palAgentMemory}
        \fi
      \else
        \PRDot{M\k}{\prmx}{0.65}{palAgentMemory}
      \fi
    \fi
  }

  % Environmental structure, including the common omitted percept feedback.
  \foreach \k in {0,...,\PRLastTransition} {
    \pgfmathtruncatemacro{\kp}{\k+1}
    \PRArrow{Z\k}{Z\kp}{0}{0.5}
    \PRArrow{S\k}{Z\kp}{1}{0.69}
    \ifnum\przphase=0 \PRArrow{A\k}{Z\kp}{0}{0.5}\fi
  }
  \foreach \k in {0,...,\PRLast} {
    \PRArrow{Z\k}{S\k}{0}{0.5}
    \ifnum\przphase=0
      \PRArrow{A\k}{S\k}{1}{0.5}
    \else
      \PRArrow{A\k}{Z\k}{0}{0.5}
    \fi
  }

  % Within-slice agent inputs, repeated in every visible cycle.
  \foreach \k in {0,...,\PRLast} {
    \ifnum\prpostagent=1
      \PRArrow{A\k}{M\k}{\prcutaction}{0.5}
    \else
      \ifnum\PALRecoveryCase=5
        \ifnum\PALRecoveryMarked=1 \PRArrow{M\k}{A\k}{0}{0.5}\fi
      \else
        \ifnum\PALRecoveryCase=6
          \ifnum\PALRecoveryMarked=1
            \PRArrow{Q\k}{A\k}{0}{0.5}
            \PRArrow{B\k}{A\k}{0}{0.5}
          \else
            \PRArrow{M\k}{A\k}{0}{0.5}
          \fi
        \else
          \PRArrow{M\k}{A\k}{0}{0.5}
        \fi
      \fi
    \fi
  }

  % Agent transitions, including the same restrictions and substitutions
  % at both successive steps of the longer time window.
  \foreach \k in {0,...,\PRLastTransition} {
    \pgfmathtruncatemacro{\kp}{\k+1}
    \ifnum\prpostagent=1
      \PRArrow{M\k}{M\kp}{0}{0.5}
      \PRArrow{M\k}{A\kp}{0}{0.5}
      \PRArrow{S\k}{M\kp}{0}{0.5}
      \PRArrow{S\k}{A\kp}{0}{0.5}
    \else
      \ifnum\PALRecoveryCase=5
        \ifnum\PALRecoveryMarked=1
          \PRArrow{S\k}{M\kp}{0}{0.5}
          \PRArrow{M\k}{M\kp}{1}{0.40}
          \PRArrow{A\k}{M\kp}{1}{0.57}
        \else
          \PRArrow{S\k}{A\kp}{0}{0.5}
        \fi
      \else
        \ifnum\PALRecoveryCase=6
          \ifnum\PALRecoveryMarked=1
            \PRArrow{Q\k}{Q\kp}{0}{0.5}
            \PRArrow{S\k}{Q\kp}{0}{0.5}
            \PRArrow{S\k}{B\kp}{0}{0.5}
            \PRArrow{A\k}{M\kp}{1}{0.57}
          \else
            \PRArrow{M\k}{M\kp}{0}{0.5}
            \PRArrow{S\k}{M\kp}{0}{0.5}
            \PRArrow{S\k}{A\kp}{0}{0.5}
          \fi
        \else
          \PRArrow{M\k}{M\kp}{0}{0.5}
          \PRArrow{S\k}{M\kp}{0}{0.5}
          \ifnum\PALRecoveryCase=2
            \PRArrow{A\k}{M\kp}{0}{0.5}
          \else
            \PRArrow{A\k}{M\kp}{1}{0.57}
          \fi
        \fi
      \fi
    \fi
  }

  \foreach \id in {Z0} {\draw[pr continuation] (\id) -- ++(-0.25,0);}
  \draw[pr continuation] (Z\PRLast) -- ++(0.25,0);
  \ifnum\PALRecoveryCase=5
    \ifnum\PALRecoveryMarked=1
      \foreach \k in {0,...,\PRLast} {\PRNodeCross{M\k}}
    \fi
  \else
    \draw[pr continuation] (M0.west) -- ++(-0.25,0);
    \draw[pr continuation] (M\PRLast.east) -- ++(0.25,0);
  \fi
  \ifnum\PALRecoveryCase=6
    \ifnum\PALRecoveryMarked=1
      \foreach \k in {0,...,\PRLast} {\PRNodeCross{B\k}}
    \fi
  \fi
\fi
\fi

\draw[pr continuation] (A0) -- ++(-0.25,0);
\draw[pr continuation] (S\PRLast) -- ++(0.25,0);
% The same canvas in each column keeps corresponding node rows aligned.
\path[use as bounding box] (-0.87,-0.96) rectangle (3.65,0.96);
\end{tikzpicture}%
\endgroup%
%
  \fi
  \endgroup}
\scriptsize
\setlength{\tabcolsep}{2pt}
\renewcommand{\arraystretch}{1.08}
\PALFitTable{%
\begin{tabular}{|p{0.23\linewidth}|p{0.24\linewidth}|p{0.21\linewidth}|p{0.28\linewidth}|}
  \PALTableHeader{\rule{0pt}{2.4ex}\PALTableStack{Memory variables\\to marginalize}} &
    \PALTableHeader{\rule{0pt}{2.4ex}\PALTableStack{Restrictions / assumptions\\on reference model}} &
    \PALTableHeader{\rule{0pt}{2.4ex}\PALTableStack{Final\\PAL realization}} &
    \PALTableHeader{\rule{0pt}{2.4ex}References}\\[2pt]
  \hline
  \PALGraphCell{%
  \begingroup
  \endlinechar=-1\relax
  \def\PALFullRecoveryCase{1}\def\PALFullRecoveryStage{2}%
  \def\PALFullRecoveryMarginalDisplay{1}%
  \def\PALFullRecoveryScale{0.85}%
  \input{pal_miniatures/mini_pal_full_recovery.tex}%
  \endgroup} &
    \PALRestrictionCell{No direct causal influences between action variables or between non-action variables, of the type $A_t \rightarrow A_{t+k}$ or $S_t\rightarrow S_{t+k}$ for $k>1$.}
 & \PALResultGraphCell{\PALTwoStepResult{1}} &
    \PALLiteratureCell{\PALTableStack[l]{\PALReference{Fig.~4}{ay2014causal}\\
    \PALReference{Fig.~3}{ay2015umwelt}\\
    \PALReference{Eq.~(11)}{tishby2010information}\\
    \PALReference{App.~C.1}{montufar2015theory}\\
    {\PALReference{Fig.~1}{zahedi2013linear}}\\
    {\PALReference{Fig.~1(b)}{zahedi2013quantifying}}}}\\[2pt]\hline
  \PALGraphCell{%
  \begingroup
  \endlinechar=-1\relax
  \def\PALFullRecoveryCase{2}\def\PALFullRecoveryStage{2}%
  \def\PALFullRecoveryMarginalDisplay{1}%
  \def\PALFullRecoveryScale{0.85}%
  \input{pal_miniatures/mini_pal_full_recovery.tex}%
  \endgroup} &
    \PALRestrictionCell{No direct causal influences between non-action variables of the type $S_t\rightarrow S_{t+k}$ for $k>1$.}
 & \PALResultGraphCell{\PALTwoStepResult{2}} &
    \PALLiteratureCell{\PALReference{Fig.~1}{biehl2018expanding}}\\[2pt]\hline
  \PALGraphCell{%
  \begingroup
  \endlinechar=-1\relax
  \def\PALFullRecoveryCase{4}\def\PALFullRecoveryStage{2}%
  \def\PALFullRecoveryMarginalDisplay{1}%
  \def\PALFullRecoveryScale{0.85}%
  \input{pal_miniatures/mini_pal_full_recovery.tex}%
  \endgroup} &
    \PALRestrictionCell{No direct long-range mechanisms between non-action variables, e.g. $S_t\rightarrow S_{t+k}$ for $k>1$.} & \PALResultGraphCell{\PALTwoStepResult{4}} &
    \PALLiteratureCell{\PALReference{Fig.~1}{klyubin2007representations}}\\[2pt]\hline
  \PALGraphCell{%
  \begingroup
  \endlinechar=-1\relax
  \def\PALFullRecoveryCase{7}\def\PALFullRecoveryStage{2}%
  \def\PALFullRecoveryMarginalDisplay{1}%
  \def\PALFullRecoveryScale{0.85}%
  \input{pal_miniatures/mini_pal_full_recovery.tex}%
  \endgroup} &
    \PALRestrictionCell{No direct causal influences between action variables or between non-action variables, of the type $A_t \rightarrow A_{t+k}$ or $S_t\rightarrow S_{t+k}$ for $k>1$.}& \PALResultGraphCell{\PALTwoStepResult{7}} &
    \PALLiteratureCell{\PALReference{Fig.~1}{moller2023emergence}}\\[2pt]\hline
  \PALGraphCell{%
  \begingroup
  \endlinechar=-1\relax
  \def\PALFullRecoveryCase{8}\def\PALFullRecoveryStage{2}%
  \def\PALFullRecoveryMarginalDisplay{1}%
  \def\PALFullRecoveryScale{0.85}%
  \input{pal_miniatures/mini_pal_full_recovery.tex}%
  \endgroup} &
    \PALRestrictionCell{Each action depends only on the preceding percept, and each percept depends only on the preceding percept and current action.}& \PALResultGraphCell{\PALTwoStepResult{8}} &
    \PALLiteratureCell{\PALReference{Fig.~1(b)}{vandijk2011lookahead}}\\[2pt]\hline
  \PALGraphCell{%
  \begingroup
  \endlinechar=-1\relax
  \def\PALFullRecoveryCase{5}\def\PALFullRecoveryStage{2}%
  \def\PALFullRecoveryMarginalDisplay{1}%
  \def\PALFullRecoveryScale{0.85}%
  \input{pal_miniatures/mini_pal_full_recovery.tex}%
  \endgroup} &
    \PALRestrictionCell{No direct causal influences from percept or action variables to future action variables, of the type $A_t \rightarrow A_{t+k}$ or $S_t\rightarrow A_{t+k}$ for $k>1$, nor from percept to future percepts, $S_t \rightarrow S_{t+k}, ~k>1$.} & \PALResultGraphCell{\PALTwoStepResult{5}} &
    \PALLiteratureCell{\PALTableStack[l]{\PALReference{Fig.~4.1(a)}{salge2014empowerment}\\
    \PALReference{Fig.~2}{montufar2015theory}\\
    {\PALReference{Fig.~1}{capdepuy2012perception}}\\
    {Fig.\,1\,\cite{guckelsberger2014effects}}\\
    {\PALReference{Fig.~1}{salge2017empowerment}}\\
    {\PALReference{Fig.~1}{salge2014changing}}\\
    {\PALReference{Fig.~1}{tiomkin2025process}}}}\\[2pt]\hline
  \PALGraphCell{%
  \begingroup
  \endlinechar=-1\relax
  \def\PALFullRecoveryCase{6}\def\PALFullRecoveryStage{2}%
  \def\PALFullRecoveryMarginalDisplay{1}%
  \def\PALFullRecoveryScale{0.85}%
  \input{pal_miniatures/mini_pal_full_recovery.tex}%
  \endgroup} &
    \PALRestrictionCell{No direct causal influences between action variables or between non-action variables, of the type $A_t \rightarrow A_{t+k}$ or $S_t\rightarrow S_{t+k}$ for $k>1$. \\ The path $S\rightarrow M \rightarrow A$ can be split into a direct mechanism from $S$ to $A$ and another one mediated by $M$.} & \PALResultGraphCell{\PALTwoStepResult{6}} &
    \PALLiteratureCell{\PALTableStack[l]{\PALReference{Fig.~4.1(b)}{salge2014empowerment}\\
    {\PALReference{Fig.~1}{salge2011digested}}}}\\[2pt]\hline
\end{tabular}%
}
\endgroup
\end{table}

We observe that all surveyed models operate on a restricted memory placement that assigns at most
one memory variable per interaction round for each subsystem. Models with memory variables adopt
either of the following two conventions. Either both candidate-agent's and environment's memory
variables are synchronized and both are placed in front of the percept
\citep{klyubin2007representations, moller2023emergence}, or they alternate and environment's memories
precede percepts while candidate-agent memories precede actions \citep{ay2014causal, ay2015umwelt,
tishby2010information, montufar2015theory, zahedi2013linear, zahedi2013quantifying,
salge2014empowerment, salge2017empowerment}. Some authors study the case where candidate-agents have
no memory variables \citep{salge2014empowerment, montufar2015theory, capdepuy2012perception,
guckelsberger2014effects, salge2017empowerment, tiomkin2025process} while others assign memory
variable to neither the candidate-agent nor the environment \citep{vandijk2011lookahead}.

In our framework, this choice of convention is implemented by choosing the right memory placement
for both the candidate-agent and the environment. More specifically, by Proposition
\ref{prop:memory-placement-consistency}, starting from the canonical instance, PAL models with such
memory placements are achieved by marginalizing out the memories that are not retained in the target
network. We describe this step in the first column of Table \ref{tab:pal-two-step-recovery}, where
nodes that are marginalized out are crossed, corresponding edges have been deleted and the edges
that result from the marginalization procedure are drawn in purple (light or dark).

Even though memory placements are appropriately reproduced, marginalization of a canonical PAL model
may yield more edges (see light purple edges in the first column of Table
\ref{tab:pal-two-step-recovery}) than those contained in the target graphs. Theorem \ref{thm:necessity-PAL-paths} explains the presence of these additional edges: long-range mechanisms between a parent and a child node in the reference model are mediated by paths along the relevant memory variables in the PAL realization, if a memory variable is placed between them.
Therefore, to remove these compulsory paths from the memory-Markovian
conservative extension, we need additional assumptions on the parent-child relationships allowed in
the reference SCM, which we summarize in the second column of Table \ref{tab:pal-two-step-recovery}.
For example, in the first row, we must constrain the current action or percept to have no direct
influence on future actions or percepts, respectively, in order to recover a target PAL realization
with no edges from actions to candidate-agent's memory, or from percepts to environment's memory.
While Table \ref{tab:pal-two-step-recovery} establishes that existing percept-action loop architectures can be recovered from canonical PAL models with structural marginalization and relevant assumptions, Corollary \ref{cor:complete-pal-graph} shows that there exists models where these assumptions do not hold and the full PAL architecture is required to ensure causal consistency.

\subsection{Bayesian networks and statistical independencies} \label{app:table_comparison}

A widespread approach to percept-action loops relies on Bayesian networks rather than causal models
\citep{klyubin2007representations, fiderer2026information, toussaint2006probabilistic,
panella2016bayesian}. A directed acyclic graph encodes the factorization of a given joint
probability distribution over a set of random variables, where each arrow represents a permitted
dependency within this factorization. The global Markov property then translates graphical
independence criteria, namely \textit{d-separation} between two sets of nodes conditioned on a third
one, into conditional statistical independence between these sets.

Let us consider \emph{Markovian} PAL models for the purpose of comparing them with their Bayesian
network counterparts. More specifically, a PAL model can become \emph{Markovian} when each structural mechanism has its own
exogenous disturbance and these disturbances are mutually independent
\citep[Sec.~70.4]{pearl2004graphical}, i.e. their joint distribution factorizes completely
$\mathbb{P}_E = \prod_{V\in Y\cup M \cup Z} \mathbb{P}_{E_V}$. To avoid confusions with memory-Markovianity, we refer to
Markovian PAL models as \textit{statistically Markovian}. This assumption allows us to infer
conditional independencies from the causal graph using d-separation
\citep[Sec.~70.3]{pearl2004graphical}. Thereafter, we show that such a dependency
diagnosis is also compatible with PAL realizations with restricted memory placements under the assumption of statistical Markovianity.

\begin{corollary}[Necessary conditional independencies]
  \label{cor:pal-necessary-independencies}
Fix a grouped reference SCM $\mathcal M_Y$, its causal ordering and action set, and a pair of memory
placements $\boldsymbol K$.
Let $G$ be the PAL graph of permitted endogenous parents on $V=Y\cup L_{\boldsymbol K}$ obtained
from the canonical PAL graph by structurally marginalizing all memory variables not retained by
$\boldsymbol K$.
Every memory-Markovian extension $\mathcal N\in\mathcal{C}_{\boldsymbol K}(\mathcal M_Y)$ that is
also statistically Markovian, satisfies
  \begin{equation}
    U\perp_d W\mid C \text{ in }G
    \quad\Longrightarrow\quad
    U\perp W\mid C
    \label{eq:pal-d-separation}
  \end{equation}
in its distribution in the absence of interventions, for all pairwise disjoint $U,W,C\subseteq V$.
Here $\perp_d$ denotes d-separation.
\end{corollary}

We provide a proof of this statement in appendix
\ref{app:proof-necessary-conditional-independencies}.  We call the set of independencies described
by equation \ref{eq:pal-d-separation} \textit{canonical conditional independencies}.

% Direct comparison of three literature Bayesian networks with canonical PALs
% having the corresponding memory placements.
\begin{figure}[tbp]
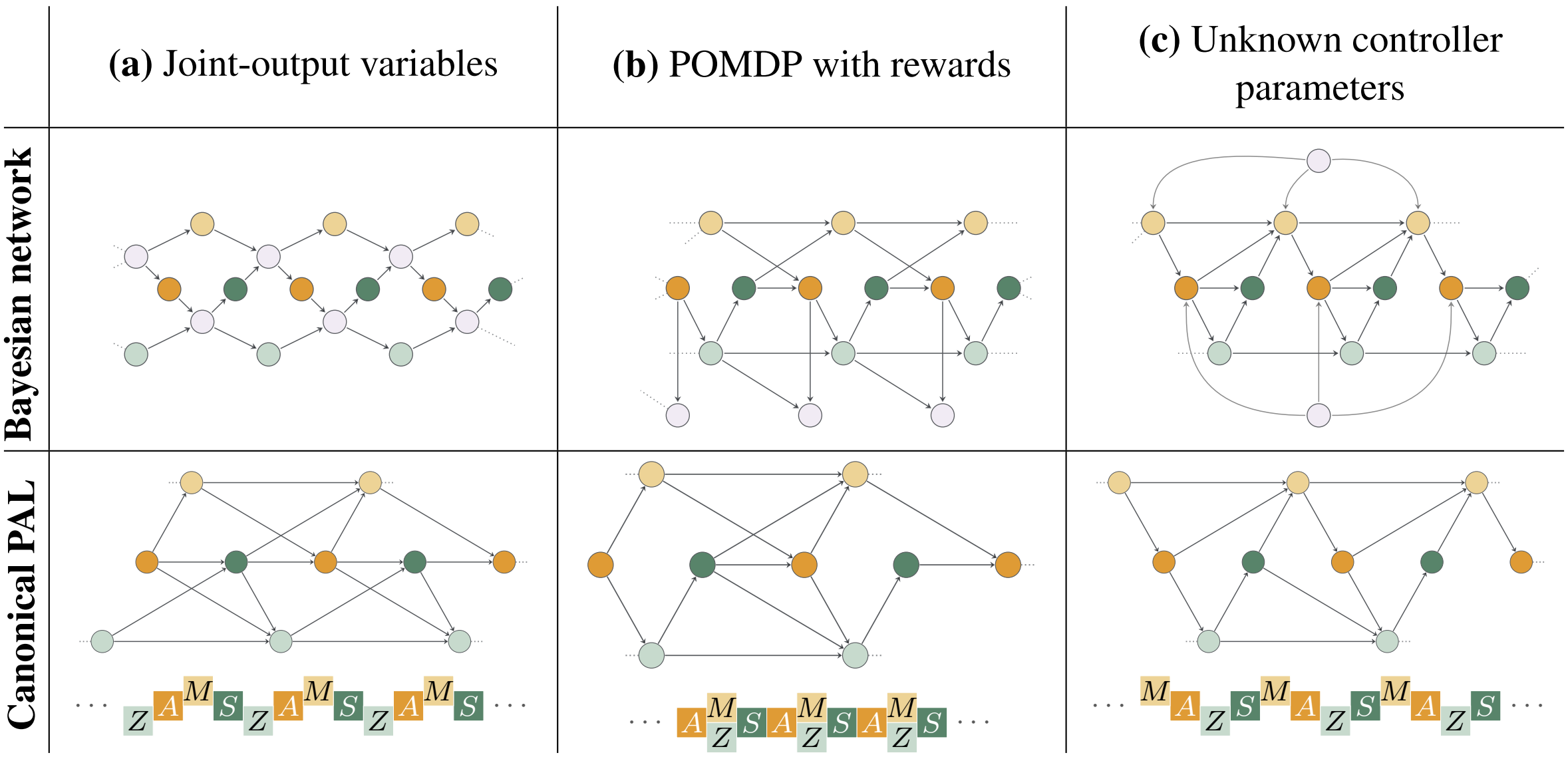

\centering
\begingroup
\setlength{\tabcolsep}{3pt}
\renewcommand{\arraystretch}{1}

% Shared settings for the canonical PAL row.
\def\n{0}\def\m{2}
\def\PALScale{1.25}
\def\PALSlicePitch{2.25}
\def\PALMemoryHeight{1.}
\def\PALNodeDiameter{10pt}
\def\PALLineWidth{0.45pt}
\def\PALMemoryLabels{0}
\def\PALObservableLabels{0}
\def\PALCenterInCell{1}

% Shared settings for the literature-network row and placement codes.
\def\PALBNScale{0.50}
\def\PALBNNodeDiameter{8pt}
\def\PALBNRowSpacing{1.5}
\def\PALCodeRounds{3}
\def\PALCodeTerminalAction{0}

\begin{tabular}{@{}c|c|c|c@{}}
  & \parbox[c][1.2cm][c]{0.285\linewidth}{\centering
      \textbf{(a)} Joint-output variables}
  & \parbox[c][1.2cm][c]{0.285\linewidth}{\centering
      \textbf{(b)} POMDP with rewards}
  & \parbox[c][1.2cm][c]{0.285\linewidth}{\centering
      \textbf{(c)} Unknown controller parameters}\\
      \hline
  \raisebox{-0.6\height}{\rotatebox{90}{\textbf{Bayesian network}}}
  & \raisebox{-0.2\height}{\begin{minipage}[c][3.2cm][c]{0.285\linewidth}
      \centering
      \def\PALBNExample{0}
      \resizebox{0.96\linewidth}{!}{%
        % Bayesian PAL examples, each with three complete interaction rounds.
% PALBNExample: 0 Fiderer; 1 Toussaint; 2 Panella--Gmytrasiewicz.
% All are interior windows. Dotted lines denote continuation.
% Requires TikZ, arrows.meta, and the manuscript's figcolors.tex.
% Set \PALBNRowSpacing before input to adjust vertical row separation only:
% values above one spread the rows; values below one compress them.
\begingroup
\providecommand{\PALBNExample}{0}
\providecommand{\PALBNScale}{1}
\providecommand{\PALBNNodeDiameter}{4pt}
\providecommand{\PALBNRowSpacing}{2}
\def\BNDot#1#2#3#4{%
  \node[bn dot,fill=#4] (#1) at (#2,{#3*\PALBNRowSpacing}) {};}
\begin{tikzpicture}[x=1cm,y=1cm,scale=\PALBNScale,
  bn dot/.style={circle,draw=palEdge,line width=0.3pt,
    minimum size=\PALBNNodeDiameter,inner sep=0pt,outer sep=0pt},
  bn edge/.style={draw=palEdge,-{Stealth[length=1.9pt,width=2.2pt]},
    line width=0.35pt,shorten >=0.6pt,shorten <=0.6pt},
  bn parameter/.style={bn edge,draw=black!45},
  bn continuation/.style={densely dotted,line width=0.4pt,palEdge!70}]

% Action and percept spacings are identical in all three panels.
\foreach \k in {0,1,2} {
  \BNDot{A\k}{3.2*\k}{0}{palAction}
  \BNDot{S\k}{3.2*\k+1.6}{0}{palPercept}
}

\ifcase\PALBNExample
  % Fiderer: M^star_t=(A_t,M_t), Z^star_t=(S_t,Z_{t+1}).
  % Agent memory is before each percept; environment memory before each action.
  \foreach \k in {0,1,2} {
    \BNDot{M\k}{3.2*\k+0.8}{1.05}{palAgentMemory}
    \BNDot{Z\k}{3.2*\k-0.8}{-1.05}{palEnvironmentMemory}
    \BNDot{J\k}{3.2*\k-0.8}{0.525}{palUnassignedMemory!70}
    \BNDot{K\k}{3.2*\k+0.8}{-0.525}{palUnassignedMemory!70}
  }
  \foreach \k in {0,1,2} {
    \path[bn edge] (J\k) edge (A\k) (J\k) edge (M\k)
      (A\k) edge (K\k) (Z\k) edge (K\k) (K\k) edge (S\k);
    \ifnum\k<2
      \pgfmathtruncatemacro{\kp}{\k+1}
      \path[bn edge] (K\k) edge (Z\kp)
        (M\k) edge (J\kp) (S\k) edge (J\kp);
    \fi
  }
  \draw[bn continuation] (J0) -- ++(-0.55,{0.18*\PALBNRowSpacing});
  \draw[bn continuation] (J0) -- ++(-0.55,{-0.18*\PALBNRowSpacing});
  \draw[bn continuation] (Z0) -- ++(-0.55,{0.18*\PALBNRowSpacing});
  \draw[bn continuation] (M2) -- ++(0.65,{-0.2*\PALBNRowSpacing});
  \draw[bn continuation] (S2) -- ++(0.55,{0.18*\PALBNRowSpacing});
  \draw[bn continuation] (K2) -- ++(1.15,{-0.38*\PALBNRowSpacing});
\or
  % Toussaint Fig. 7(a): b_t=M_t, y_t=S_t, a_t=A_{t+1}, x_t=Z_t.
  % Reward R_k corresponds to r_{k-1}: its parents are A_k and Z_{k-1}.
  \foreach \k in {0,1,2} {
    \BNDot{M\k}{3.2*\k+0.8}{1.05}{palAgentMemory}
    \BNDot{Z\k}{3.2*\k+0.8}{-1.05}{palEnvironmentMemory}
    \BNDot{R\k}{3.2*\k}{-2.05}{palUnassignedMemory!70}
  }
  \foreach \k in {0,1,2} {
    \path[bn edge] (A\k) edge (Z\k) (Z\k) edge (S\k)
      (A\k) edge (R\k);
    \ifnum\k<2
      \pgfmathtruncatemacro{\kp}{\k+1}
      \path[bn edge] (M\k) edge (M\kp) (S\k) edge (M\kp)
        (M\k) edge (A\kp) (S\k) edge (A\kp)
        (Z\k) edge (Z\kp) (Z\k) edge (R\kp);
    \fi
  }
  % The first reward's environment parent lies outside this interior window.
  \draw[bn continuation] (R0) -- ++(-0.9,{0.4*\PALBNRowSpacing});
  \foreach \id in {M0,Z0} {
    \draw[bn continuation] (\id) -- ++(-1.05,0);}
  \draw[bn continuation] (M0) -- ++(-0.65,{-0.35*\PALBNRowSpacing});
  \draw[bn continuation] (A0) -- ++(-0.55,{0.18*\PALBNRowSpacing});
  \draw[bn continuation] (A0) -- ++(-0.55,{-0.18*\PALBNRowSpacing});
  \foreach \id in {M2,Z2} {
    \draw[bn continuation] (\id) -- ++(1.05,0);}
  \draw[bn continuation] (S2) -- ++(0.55,{0.18*\PALBNRowSpacing});
  \draw[bn continuation] (S2) -- ++(0.55,{-0.18*\PALBNRowSpacing});
\or
  % Panella--Gmytrasiewicz Fig. 1(right), reindexed to action--percept rounds:
  % M_t=q_t, A_t=a_t, Z_t=s_{t+1}, S_t=omega^j_{t+1}.
  % M_{t+1}=tau(M_t,A_t,S_t); A_t is drawn using theta(M_t).
  % Observer observation leaves and fixed prior hyperparameters are omitted.
  % Shared parameter arrows are drawn first, behind the PAL edges.
  \BNDot{Tau}{3.2}{2.05}{palUnassignedMemory!70}
  \BNDot{Theta}{3.2}{-2.05}{palUnassignedMemory!70}
  \foreach \k in {0,1,2} {
    \BNDot{M\k}{3.2*\k-0.8}{1.05}{palAgentMemory}
    \BNDot{Z\k}{3.2*\k+0.8}{-1.05}{palEnvironmentMemory}
  }
  \path[bn parameter]
    (Tau) edge[out=175,in=90] (M0)
    (Tau) edge[out=220,in=90] (M1)
    (Tau) edge[out=5,in=90] (M2)
    (Theta) edge[out=90,in=-90] (A1);
  \draw[bn parameter] (Theta)
    .. controls (-0.1,{-2.05*\PALBNRowSpacing})
       and (0,{-0.8*\PALBNRowSpacing}) .. (A0);
  \draw[bn parameter] (Theta)
    .. controls (6.5,{-2.05*\PALBNRowSpacing})
       and (6.4,{-0.8*\PALBNRowSpacing}) .. (A2);
  \foreach \k in {0,1,2} {
    \path[bn edge] (M\k) edge (A\k)
      (A\k) edge (Z\k) (Z\k) edge (S\k) (A\k) edge (S\k);
    \ifnum\k<2
      \pgfmathtruncatemacro{\kp}{\k+1}
      \path[bn edge] (A\k) edge (M\kp) (S\k) edge (M\kp)
        (Z\k) edge (Z\kp);
    \fi
  }
  \path[bn edge] (M0) edge (M1) (M1) edge (M2);
  \draw[bn continuation] (M0) -- ++(-0.55,0);
  \draw[bn continuation] (M0) -- ++(-0.55,{-0.35*\PALBNRowSpacing});
  \draw[bn continuation] (Z0) -- ++(-1.05,0);
  \draw[bn continuation] (M2) -- ++(1.05,0);
  \draw[bn continuation] (Z2) -- ++(1.05,0);
  \draw[bn continuation] (S2) -- ++(0.55,{0.35*\PALBNRowSpacing});
\fi

% A common canvas aligns the PAL rows and codes across the three panels.
\pgfresetboundingbox
\path[use as bounding box]
  (-1.45,{-2.5*\PALBNRowSpacing})
  rectangle (8.7,{2.5*\PALBNRowSpacing});
\end{tikzpicture}
\endgroup%
      }%\par\smallskip
      % \PALMemoryCode[17pt]{S}{A}
    \end{minipage}}
  & \raisebox{-0.2\height}{\begin{minipage}[c]{0.285\linewidth}
      \centering
      \def\PALBNExample{1}
      \resizebox{0.96\linewidth}{!}{%
        % Bayesian PAL examples, each with three complete interaction rounds.
% PALBNExample: 0 Fiderer; 1 Toussaint; 2 Panella--Gmytrasiewicz.
% All are interior windows. Dotted lines denote continuation.
% Requires TikZ, arrows.meta, and the manuscript's figcolors.tex.
% Set \PALBNRowSpacing before input to adjust vertical row separation only:
% values above one spread the rows; values below one compress them.
\begingroup
\providecommand{\PALBNExample}{0}
\providecommand{\PALBNScale}{1}
\providecommand{\PALBNNodeDiameter}{4pt}
\providecommand{\PALBNRowSpacing}{2}
\def\BNDot#1#2#3#4{%
  \node[bn dot,fill=#4] (#1) at (#2,{#3*\PALBNRowSpacing}) {};}
\begin{tikzpicture}[x=1cm,y=1cm,scale=\PALBNScale,
  bn dot/.style={circle,draw=palEdge,line width=0.3pt,
    minimum size=\PALBNNodeDiameter,inner sep=0pt,outer sep=0pt},
  bn edge/.style={draw=palEdge,-{Stealth[length=1.9pt,width=2.2pt]},
    line width=0.35pt,shorten >=0.6pt,shorten <=0.6pt},
  bn parameter/.style={bn edge,draw=black!45},
  bn continuation/.style={densely dotted,line width=0.4pt,palEdge!70}]

% Action and percept spacings are identical in all three panels.
\foreach \k in {0,1,2} {
  \BNDot{A\k}{3.2*\k}{0}{palAction}
  \BNDot{S\k}{3.2*\k+1.6}{0}{palPercept}
}

\ifcase\PALBNExample
  % Fiderer: M^star_t=(A_t,M_t), Z^star_t=(S_t,Z_{t+1}).
  % Agent memory is before each percept; environment memory before each action.
  \foreach \k in {0,1,2} {
    \BNDot{M\k}{3.2*\k+0.8}{1.05}{palAgentMemory}
    \BNDot{Z\k}{3.2*\k-0.8}{-1.05}{palEnvironmentMemory}
    \BNDot{J\k}{3.2*\k-0.8}{0.525}{palUnassignedMemory!70}
    \BNDot{K\k}{3.2*\k+0.8}{-0.525}{palUnassignedMemory!70}
  }
  \foreach \k in {0,1,2} {
    \path[bn edge] (J\k) edge (A\k) (J\k) edge (M\k)
      (A\k) edge (K\k) (Z\k) edge (K\k) (K\k) edge (S\k);
    \ifnum\k<2
      \pgfmathtruncatemacro{\kp}{\k+1}
      \path[bn edge] (K\k) edge (Z\kp)
        (M\k) edge (J\kp) (S\k) edge (J\kp);
    \fi
  }
  \draw[bn continuation] (J0) -- ++(-0.55,{0.18*\PALBNRowSpacing});
  \draw[bn continuation] (J0) -- ++(-0.55,{-0.18*\PALBNRowSpacing});
  \draw[bn continuation] (Z0) -- ++(-0.55,{0.18*\PALBNRowSpacing});
  \draw[bn continuation] (M2) -- ++(0.65,{-0.2*\PALBNRowSpacing});
  \draw[bn continuation] (S2) -- ++(0.55,{0.18*\PALBNRowSpacing});
  \draw[bn continuation] (K2) -- ++(1.15,{-0.38*\PALBNRowSpacing});
\or
  % Toussaint Fig. 7(a): b_t=M_t, y_t=S_t, a_t=A_{t+1}, x_t=Z_t.
  % Reward R_k corresponds to r_{k-1}: its parents are A_k and Z_{k-1}.
  \foreach \k in {0,1,2} {
    \BNDot{M\k}{3.2*\k+0.8}{1.05}{palAgentMemory}
    \BNDot{Z\k}{3.2*\k+0.8}{-1.05}{palEnvironmentMemory}
    \BNDot{R\k}{3.2*\k}{-2.05}{palUnassignedMemory!70}
  }
  \foreach \k in {0,1,2} {
    \path[bn edge] (A\k) edge (Z\k) (Z\k) edge (S\k)
      (A\k) edge (R\k);
    \ifnum\k<2
      \pgfmathtruncatemacro{\kp}{\k+1}
      \path[bn edge] (M\k) edge (M\kp) (S\k) edge (M\kp)
        (M\k) edge (A\kp) (S\k) edge (A\kp)
        (Z\k) edge (Z\kp) (Z\k) edge (R\kp);
    \fi
  }
  % The first reward's environment parent lies outside this interior window.
  \draw[bn continuation] (R0) -- ++(-0.9,{0.4*\PALBNRowSpacing});
  \foreach \id in {M0,Z0} {
    \draw[bn continuation] (\id) -- ++(-1.05,0);}
  \draw[bn continuation] (M0) -- ++(-0.65,{-0.35*\PALBNRowSpacing});
  \draw[bn continuation] (A0) -- ++(-0.55,{0.18*\PALBNRowSpacing});
  \draw[bn continuation] (A0) -- ++(-0.55,{-0.18*\PALBNRowSpacing});
  \foreach \id in {M2,Z2} {
    \draw[bn continuation] (\id) -- ++(1.05,0);}
  \draw[bn continuation] (S2) -- ++(0.55,{0.18*\PALBNRowSpacing});
  \draw[bn continuation] (S2) -- ++(0.55,{-0.18*\PALBNRowSpacing});
\or
  % Panella--Gmytrasiewicz Fig. 1(right), reindexed to action--percept rounds:
  % M_t=q_t, A_t=a_t, Z_t=s_{t+1}, S_t=omega^j_{t+1}.
  % M_{t+1}=tau(M_t,A_t,S_t); A_t is drawn using theta(M_t).
  % Observer observation leaves and fixed prior hyperparameters are omitted.
  % Shared parameter arrows are drawn first, behind the PAL edges.
  \BNDot{Tau}{3.2}{2.05}{palUnassignedMemory!70}
  \BNDot{Theta}{3.2}{-2.05}{palUnassignedMemory!70}
  \foreach \k in {0,1,2} {
    \BNDot{M\k}{3.2*\k-0.8}{1.05}{palAgentMemory}
    \BNDot{Z\k}{3.2*\k+0.8}{-1.05}{palEnvironmentMemory}
  }
  \path[bn parameter]
    (Tau) edge[out=175,in=90] (M0)
    (Tau) edge[out=220,in=90] (M1)
    (Tau) edge[out=5,in=90] (M2)
    (Theta) edge[out=90,in=-90] (A1);
  \draw[bn parameter] (Theta)
    .. controls (-0.1,{-2.05*\PALBNRowSpacing})
       and (0,{-0.8*\PALBNRowSpacing}) .. (A0);
  \draw[bn parameter] (Theta)
    .. controls (6.5,{-2.05*\PALBNRowSpacing})
       and (6.4,{-0.8*\PALBNRowSpacing}) .. (A2);
  \foreach \k in {0,1,2} {
    \path[bn edge] (M\k) edge (A\k)
      (A\k) edge (Z\k) (Z\k) edge (S\k) (A\k) edge (S\k);
    \ifnum\k<2
      \pgfmathtruncatemacro{\kp}{\k+1}
      \path[bn edge] (A\k) edge (M\kp) (S\k) edge (M\kp)
        (Z\k) edge (Z\kp);
    \fi
  }
  \path[bn edge] (M0) edge (M1) (M1) edge (M2);
  \draw[bn continuation] (M0) -- ++(-0.55,0);
  \draw[bn continuation] (M0) -- ++(-0.55,{-0.35*\PALBNRowSpacing});
  \draw[bn continuation] (Z0) -- ++(-1.05,0);
  \draw[bn continuation] (M2) -- ++(1.05,0);
  \draw[bn continuation] (Z2) -- ++(1.05,0);
  \draw[bn continuation] (S2) -- ++(0.55,{0.35*\PALBNRowSpacing});
\fi

% A common canvas aligns the PAL rows and codes across the three panels.
\pgfresetboundingbox
\path[use as bounding box]
  (-1.45,{-2.5*\PALBNRowSpacing})
  rectangle (8.7,{2.5*\PALBNRowSpacing});
\end{tikzpicture}
\endgroup%
      }%\par\smallskip
      % \PALMemoryCode[17pt]{S}{S}
    \end{minipage}}
  & \raisebox{-0.2\height}{\begin{minipage}[c]{0.285\linewidth}
      \centering
      \def\PALBNExample{2}
      \resizebox{0.96\linewidth}{!}{%
        % Bayesian PAL examples, each with three complete interaction rounds.
% PALBNExample: 0 Fiderer; 1 Toussaint; 2 Panella--Gmytrasiewicz.
% All are interior windows. Dotted lines denote continuation.
% Requires TikZ, arrows.meta, and the manuscript's figcolors.tex.
% Set \PALBNRowSpacing before input to adjust vertical row separation only:
% values above one spread the rows; values below one compress them.
\begingroup
\providecommand{\PALBNExample}{0}
\providecommand{\PALBNScale}{1}
\providecommand{\PALBNNodeDiameter}{4pt}
\providecommand{\PALBNRowSpacing}{2}
\def\BNDot#1#2#3#4{%
  \node[bn dot,fill=#4] (#1) at (#2,{#3*\PALBNRowSpacing}) {};}
\begin{tikzpicture}[x=1cm,y=1cm,scale=\PALBNScale,
  bn dot/.style={circle,draw=palEdge,line width=0.3pt,
    minimum size=\PALBNNodeDiameter,inner sep=0pt,outer sep=0pt},
  bn edge/.style={draw=palEdge,-{Stealth[length=1.9pt,width=2.2pt]},
    line width=0.35pt,shorten >=0.6pt,shorten <=0.6pt},
  bn parameter/.style={bn edge,draw=black!45},
  bn continuation/.style={densely dotted,line width=0.4pt,palEdge!70}]

% Action and percept spacings are identical in all three panels.
\foreach \k in {0,1,2} {
  \BNDot{A\k}{3.2*\k}{0}{palAction}
  \BNDot{S\k}{3.2*\k+1.6}{0}{palPercept}
}

\ifcase\PALBNExample
  % Fiderer: M^star_t=(A_t,M_t), Z^star_t=(S_t,Z_{t+1}).
  % Agent memory is before each percept; environment memory before each action.
  \foreach \k in {0,1,2} {
    \BNDot{M\k}{3.2*\k+0.8}{1.05}{palAgentMemory}
    \BNDot{Z\k}{3.2*\k-0.8}{-1.05}{palEnvironmentMemory}
    \BNDot{J\k}{3.2*\k-0.8}{0.525}{palUnassignedMemory!70}
    \BNDot{K\k}{3.2*\k+0.8}{-0.525}{palUnassignedMemory!70}
  }
  \foreach \k in {0,1,2} {
    \path[bn edge] (J\k) edge (A\k) (J\k) edge (M\k)
      (A\k) edge (K\k) (Z\k) edge (K\k) (K\k) edge (S\k);
    \ifnum\k<2
      \pgfmathtruncatemacro{\kp}{\k+1}
      \path[bn edge] (K\k) edge (Z\kp)
        (M\k) edge (J\kp) (S\k) edge (J\kp);
    \fi
  }
  \draw[bn continuation] (J0) -- ++(-0.55,{0.18*\PALBNRowSpacing});
  \draw[bn continuation] (J0) -- ++(-0.55,{-0.18*\PALBNRowSpacing});
  \draw[bn continuation] (Z0) -- ++(-0.55,{0.18*\PALBNRowSpacing});
  \draw[bn continuation] (M2) -- ++(0.65,{-0.2*\PALBNRowSpacing});
  \draw[bn continuation] (S2) -- ++(0.55,{0.18*\PALBNRowSpacing});
  \draw[bn continuation] (K2) -- ++(1.15,{-0.38*\PALBNRowSpacing});
\or
  % Toussaint Fig. 7(a): b_t=M_t, y_t=S_t, a_t=A_{t+1}, x_t=Z_t.
  % Reward R_k corresponds to r_{k-1}: its parents are A_k and Z_{k-1}.
  \foreach \k in {0,1,2} {
    \BNDot{M\k}{3.2*\k+0.8}{1.05}{palAgentMemory}
    \BNDot{Z\k}{3.2*\k+0.8}{-1.05}{palEnvironmentMemory}
    \BNDot{R\k}{3.2*\k}{-2.05}{palUnassignedMemory!70}
  }
  \foreach \k in {0,1,2} {
    \path[bn edge] (A\k) edge (Z\k) (Z\k) edge (S\k)
      (A\k) edge (R\k);
    \ifnum\k<2
      \pgfmathtruncatemacro{\kp}{\k+1}
      \path[bn edge] (M\k) edge (M\kp) (S\k) edge (M\kp)
        (M\k) edge (A\kp) (S\k) edge (A\kp)
        (Z\k) edge (Z\kp) (Z\k) edge (R\kp);
    \fi
  }
  % The first reward's environment parent lies outside this interior window.
  \draw[bn continuation] (R0) -- ++(-0.9,{0.4*\PALBNRowSpacing});
  \foreach \id in {M0,Z0} {
    \draw[bn continuation] (\id) -- ++(-1.05,0);}
  \draw[bn continuation] (M0) -- ++(-0.65,{-0.35*\PALBNRowSpacing});
  \draw[bn continuation] (A0) -- ++(-0.55,{0.18*\PALBNRowSpacing});
  \draw[bn continuation] (A0) -- ++(-0.55,{-0.18*\PALBNRowSpacing});
  \foreach \id in {M2,Z2} {
    \draw[bn continuation] (\id) -- ++(1.05,0);}
  \draw[bn continuation] (S2) -- ++(0.55,{0.18*\PALBNRowSpacing});
  \draw[bn continuation] (S2) -- ++(0.55,{-0.18*\PALBNRowSpacing});
\or
  % Panella--Gmytrasiewicz Fig. 1(right), reindexed to action--percept rounds:
  % M_t=q_t, A_t=a_t, Z_t=s_{t+1}, S_t=omega^j_{t+1}.
  % M_{t+1}=tau(M_t,A_t,S_t); A_t is drawn using theta(M_t).
  % Observer observation leaves and fixed prior hyperparameters are omitted.
  % Shared parameter arrows are drawn first, behind the PAL edges.
  \BNDot{Tau}{3.2}{2.05}{palUnassignedMemory!70}
  \BNDot{Theta}{3.2}{-2.05}{palUnassignedMemory!70}
  \foreach \k in {0,1,2} {
    \BNDot{M\k}{3.2*\k-0.8}{1.05}{palAgentMemory}
    \BNDot{Z\k}{3.2*\k+0.8}{-1.05}{palEnvironmentMemory}
  }
  \path[bn parameter]
    (Tau) edge[out=175,in=90] (M0)
    (Tau) edge[out=220,in=90] (M1)
    (Tau) edge[out=5,in=90] (M2)
    (Theta) edge[out=90,in=-90] (A1);
  \draw[bn parameter] (Theta)
    .. controls (-0.1,{-2.05*\PALBNRowSpacing})
       and (0,{-0.8*\PALBNRowSpacing}) .. (A0);
  \draw[bn parameter] (Theta)
    .. controls (6.5,{-2.05*\PALBNRowSpacing})
       and (6.4,{-0.8*\PALBNRowSpacing}) .. (A2);
  \foreach \k in {0,1,2} {
    \path[bn edge] (M\k) edge (A\k)
      (A\k) edge (Z\k) (Z\k) edge (S\k) (A\k) edge (S\k);
    \ifnum\k<2
      \pgfmathtruncatemacro{\kp}{\k+1}
      \path[bn edge] (A\k) edge (M\kp) (S\k) edge (M\kp)
        (Z\k) edge (Z\kp);
    \fi
  }
  \path[bn edge] (M0) edge (M1) (M1) edge (M2);
  \draw[bn continuation] (M0) -- ++(-0.55,0);
  \draw[bn continuation] (M0) -- ++(-0.55,{-0.35*\PALBNRowSpacing});
  \draw[bn continuation] (Z0) -- ++(-1.05,0);
  \draw[bn continuation] (M2) -- ++(1.05,0);
  \draw[bn continuation] (Z2) -- ++(1.05,0);
  \draw[bn continuation] (S2) -- ++(0.55,{0.35*\PALBNRowSpacing});
\fi

% A common canvas aligns the PAL rows and codes across the three panels.
\pgfresetboundingbox
\path[use as bounding box]
  (-1.45,{-2.5*\PALBNRowSpacing})
  rectangle (8.7,{2.5*\PALBNRowSpacing});
\end{tikzpicture}
\endgroup%
      }%\par\smallskip
      %\PALMemoryCode[17pt]{A}{S}
    \end{minipage}}
  \\ \hline

  \raisebox{-0.6\height}{\rotatebox{90}{\textbf{Canonical PAL}}}
  & \raisebox{-0.2\height}{\begin{minipage}[c]{0.285\linewidth}
      \centering
      \begingroup
      \def\PALVariant{8}% Agent before percepts; environment before actions.
      \def\PALTrimTrailingAgentMemory{1}
      \resizebox{0.96\linewidth}{!}{%
        \input{pal_miniatures/mini_pal_network.tex}%
      }\par\smallskip
      \PALMemoryCode[17pt]{S}{A}
      \endgroup
    \end{minipage}}
  & \raisebox{-0.2\height}{\begin{minipage}[c]{0.285\linewidth}
      \centering
      \begingroup
      \def\PALVariant{6}% Both memory families before percepts.
      \def\PALTrimTrailingAgentMemory{1}
      \resizebox{0.96\linewidth}{!}{%
        \input{pal_miniatures/mini_pal_network.tex}%
      }\par\smallskip
      \PALMemoryCode[17pt]{S}{S}
      \endgroup
    \end{minipage}}
  & \raisebox{-0.2\height}{\begin{minipage}[c]{0.285\linewidth}
      \centering
      \begingroup
      \def\PALVariant{7}% Agent before actions; environment before percepts.
      \def\PALTrimTrailingAgentMemory{0}
      \resizebox{0.96\linewidth}{!}{%
        \input{pal_miniatures/mini_pal_network.tex}%
      }\par\smallskip
      \PALMemoryCode[17pt]{A}{S}
      \endgroup
    \end{minipage}}

\end{tabular}
\endgroup

\caption{Comparison of Bayesian-network descriptions of percept-action loops (top row) with canonical PAL graphs with matching memory placements (bottom row). In case (a), taken from \citet{fiderer2026information}, light purple nodes jointly generate either an agent-memory and an action, or an environment-memory and a percept. In case (b), \citet{toussaint2006probabilistic} make the modelling choice of representing rewards as standalone random variables (light purple nodes), generated by the environment memory and action. In case (c), agents are modelled as controllers with their own parameters, shown in light purple: one variable parameterizes the memory of the agent, while another one tunes its policy \citep{panella2016bayesian}.}
\label{fig:pal-bayesian-literature}
\end{figure}

A Bayesian network for the reference and memory variables can be composed from a PAL realization by
taking its causal graph, equipped with the conditional probability distribution of each variable
given its parents. But in this representation, arrows and exogenous variables have different
interpretations. Representing conditional independencies in a Bayesian network allows more graphical
freedom than representing the causal mechanisms: different arrow orientations and networks with
auxiliary variables can encode the same conditional independencies on the reference and memory
variables \citep{pearl2004graphical,verma1990equivalence,richardson2002ancestral,ali2009markov}.

However, Bayesian networks and PAL (causal) models can be compared at the level at the conditional
independencies that they entail. In particular, we assess whether alternative Bayesian networks for
percept-action loops share the canonical conditional independencies in PAL models with equivalent
memory placements. We study three models \citet{fiderer2026information, toussaint2006probabilistic} and \citet{
panella2016bayesian}, displayed in Figure \ref{fig:pal-bayesian-literature}.

The first two Bayesian networks are taken from \citet{fiderer2026information} and \citet{toussaint2006probabilistic}. In case (a) in Figure \ref{fig:pal-bayesian-literature}, the auxiliary
variables have been inserted between memory variables on either side. They represent the joint
outputs of Markov kernels that govern the agent's and environment's updates. In contrast, in panel
(b), the auxiliary variables represent rewards. Both networks contain all canonical independence
conditions. In (a), marginalizing out the auxiliary nodes yields joint conditional kernels for each pair of outputs. Factoring each kernel in temporal order produces only dependencies permitted by the corresponding PAL graph.
In (b), canonical independence
conditions are guaranteed because the reward nodes have no children. The second Bayesian network has an
additional independence guarantee: $A_{t+1} \perp M_{t+1} ~|~S_t, M_t$ because $A_{t+1}$ and $M_{t+1}$
have parents $S_t$ and $M_t$, and there is no edge $A_{t+1} \to M_{t+1}$.

In the third Bayesian network \citep{panella2016bayesian}, agents are represented with finite-state
controllers, and the auxiliary variables stand for the unknown controller parameters. They do not
count as memory variables. In this picture, some canonical independence relations are no longer
guaranteed, since the actions are allowed to affect percepts directly. However, an alternative
modelling choice for the memory variables can recover a memory-Markovian structure in the Bayesian
network. For this, the controller variable $\tau$ at the top and the action selection parameter
$\theta$ at the bottom can be directly integrated as a persistent component into the candidate-agent's
memory, such that $\tilde M_t := (M_t, \tau, \theta)$. Further, the environment memory can be augmented with a copy of the action value, $\tilde Z_t := (Z_t, A_{t-1})$, such that each edge $A_{t-1} \rightarrow S_t$ can be redirected via the environment's memory.
A suitable modelling choice for the memory variables and their state spaces can therefore render a
model compatible with a PAL structure.

Next, we relate these statistical independence guarantees to existing individuality criteria for candidate-agents.

\FloatBarrier
\subsection{Markov blanket between histories of memories} \label{sec:Markov-blankets}
Relating percept-action loops back to the problem of identifying systems that may exhibit features
of agency, another point of comparison between PAL models and their Bayesian-networks counterparts
is the presence of a statistical boundary that separates candidate-agent and environment. More
specifically, accounts such as \citep{friston2013life, clark_mb_2017, rosas2020causal} rely on Markov
blankets rather than on primarily spatial criteria to establish the distinction between these two
subsystems. Both support the idea that the two sets of memory variables must be independent,
conditionally on a third set of variables. In the corollary below, we show that PAL models with
separable sets of exogenous variables and after any intervention, contain such a Markov blanket.

\begin{corollary}[Markov blankets for memory histories]
	\label{cor:pal-markov-blanket}
	Let $\mathcal P$ be a canonical PAL model with reference variables $X_1,\ldots,X_n$ and memories
	$M_1,\ldots,M_n$ and $Z_1,\ldots,Z_n$. In its endogenous causal graph,
	\begin{equation} \label{eq:markov-blanket}
		M_{1:t}\perp_d Z_{1:t}\mid X_{1:t},
		\qquad t=1,\ldots,n.
	\end{equation}
	If $E=(E^M,E^Z)$ with $\mathbb P_E=\mathbb P_{E^M}\otimes\mathbb P_{E^Z}$, the agent-memory and
	action mechanisms depend on $E$ only through $E^M$, and the environment-memory and percept
	mechanisms depend on $E$ only through $E^Z$, then every perfect intervention $\iota$ on endogenous
	variables yields
	\begin{equation}
		M_{1:t}\perp Z_{1:t}\mid X_{1:t}
		\quad\text{in }\mathcal P^\iota,
		\qquad t=1,\ldots,n.
		\label{eq:pal-history-blanket}
	\end{equation}
\end{corollary}

We prove this statement in appendix \ref{app:proof-markob-blanket-history} by establishing that no
path remains between the two histories of memory variables once the reference variables are deleted
from the moralized ancestral graph on the relevant nodes. In contrast to the free energy principle \citep{friston2013life} where Markov blankets are a primitive for the distinction between candidate-agents and environments,
the separation property follows in our construction from the canonical PAL structure and suitable
assumptions about exogenous variables. The resulting Markov blanket contains the actions and
percepts. Furthermore, as in \citet{virgo2022embracing}, we find that the complete history of
reference variables provides a sufficient separating set, whereas conditioning on the last reference
variables may not constitute a Markov blanket.

\section{Further examples: interpretation of the PAL structure}
\label{sec:further-examples}

\subsection{When can actions influence the agent's memory?}
% Two-row application figure: belief-predicting robot and bandit controller.
\begin{figure}[htbp]
  \centering
  \begingroup
  \begin{tikzpicture}[x=1cm,y=1cm,
      app panel/.style={draw=black!18,fill=black!1,rounded corners=3pt},
      app title/.style={font=\small\bfseries,anchor=north,align=center,
        text width=43mm,text=black!80},
      app subtitle/.style={font=\scriptsize\bfseries,anchor=north,
        align=center,text width=98mm,text=black!70},
      app label/.style={font=\scriptsize,align=center,text=black!75},
      app node/.style={font=\scriptsize,minimum height=8mm,
        text width=15mm,align=center,inner sep=2pt}]
    \path[use as bounding box] (-0.1,-4.55) rectangle (15.7,4.55);

    % ------------------------------------------------------------------
    % Row 1: action-dependent belief prediction in a mobile robot.
    \filldraw[app panel] (0,0.25) rectangle (4.75,4.40);
    \filldraw[app panel] (5.05,0.25) rectangle (16.,4.40);
    \node[app title] at (2.375,4.18)
      {Robot in a partially observable environment};
    % \node[app title] at (5.27,4.12) {Corresponding PAL network};
    \node[app subtitle] at (10.325,4.14)
      {(a) Action-dependent belief prediction};
    \node[inner sep=0pt] at (2.375,1.90)
      {\includegraphics[width=3.20cm]{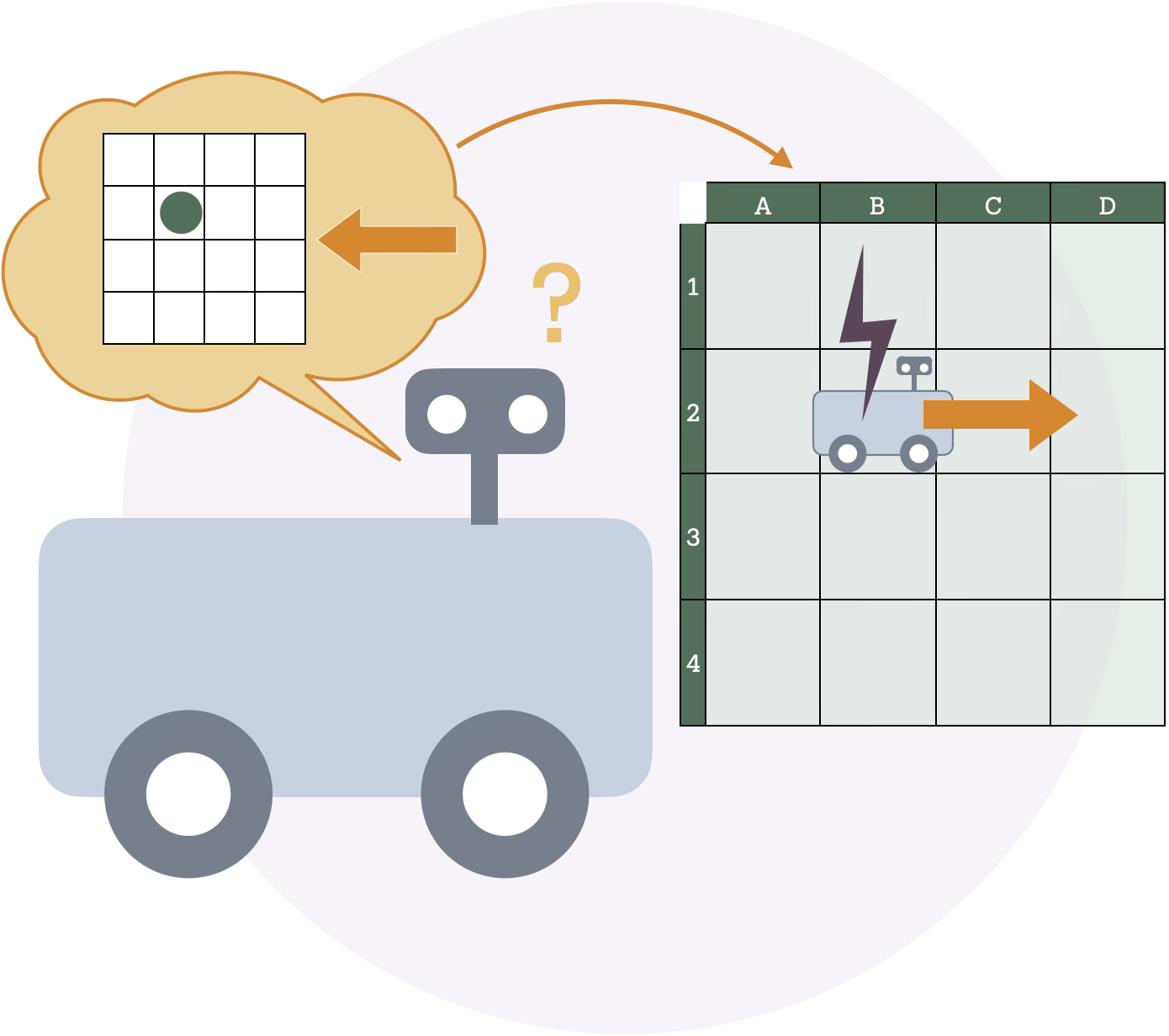}};

    \begin{scope}[xshift=1.5cm]
    \node[PALExampleMemory,app node,text width=14mm] (r-b) at (4.95,3.15)
      {$b_t=\delta_0$\\prior belief};
    % Split action node: the commanded value and the intervention remain one
    % graph vertex, while the two halves distinguish their roles visually.
    \node[PALExampleAction,app node,text width=36mm] (r-a) at (7.50,1.95) {};
    \begin{scope}
      \clip[rounded corners=2pt]
        (r-a.south west) rectangle (r-a.north east);
      \fill[palAction!82!black]
        (r-a.center |- r-a.south) rectangle (r-a.north east);
    \end{scope}
    \draw[white!80,line width=0.45pt] (r-a.north) -- (r-a.south);
    \node[font=\scriptsize,align=center,text=white,inner sep=0pt]
      at ($(r-a.west)!0.5!(r-a.center)$) {$A_t=-1$};
    \node[font=\scriptsize,align=center,text=white,inner sep=0pt]
      at ($(r-a.center)!0.5!(r-a.east)$) {$\operatorname{do}(A_t=+1)$};
    \node[PALExampleMemory,app node,text width=20mm] (r-bp) at (11.00,3.15)
      {$b_{t+1}=T_{A_t}b_t$\\predicted belief};
    \node[PALExampleEnv,app node,text width=12mm] (r-x) at (4.85,0.97)
      {$x_t=0$\\position};
    \node[PALExampleEnv,app node,text width=20mm] (r-xp) at (11.00,0.97)
      {$x_{t+1}=x_t+A_t$\\new position};
    \node[PALExamplePercept,app node,text width=13mm] (r-s) at (13.25,1.95)
      {$S_{t+1}$\\blank};
    % \node[PALExampleAction,app node,text width=17mm] (r-an) at (14.45,1.95)
    %   {$A_{t+1}$\\return command};

    \draw[PALExampleArrow] (r-b) -- node[app label,above,sloped] {$\pi$} (r-a);
    \draw[PALExampleArrow] (r-b) -- (r-bp);
    \draw[PALExampleFocus,draw=palUnlabelled]
      (r-a) -- node[app label,above=4pt,sloped, anchor=center] {predict} (r-bp.south west);
    \draw[PALExampleArrow] (r-x) -- (r-xp);
    \draw[PALExampleArrow] (r-a) -- (r-xp);
        % \draw[PALExampleArrow] (r-a) -- node[app label,anchor=south west] {do$(A_t=+1)$}(r-xp);
    \end{scope}
    % \draw[PALExampleArrow] (r-bp) -- (r-an);
    % ------------------------------------------------------------------
    % Row 2: action input to recurrent memory in a two-armed bandit.
    \filldraw[app panel] (0,-4.40) rectangle (4.75,-0.25);
    \filldraw[app panel] (5.05,-4.40) rectangle (16.,-0.25);
    \node[inner sep=0pt] at (2.375,-2.8)
      {\includegraphics[width=3.70cm]{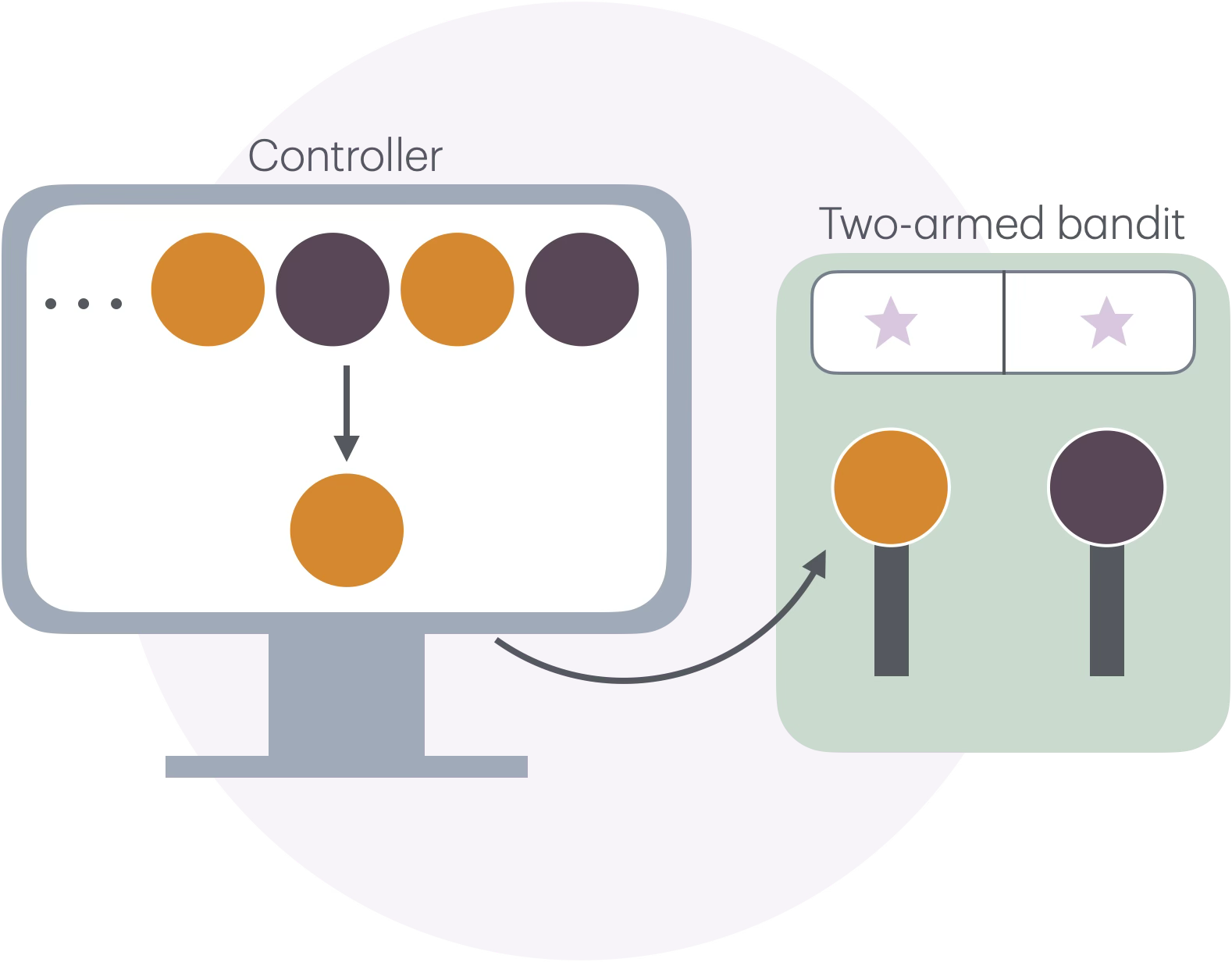}};
    \node[app title] at (2.375,-0.47)
      {Controller and two-armed bandit};
    % \node[app title] at (5.27,-0.53) {Corresponding PAL network};
    \node[app subtitle] at (10.325,-0.51)
      {(b) Recurrent controller and two-armed bandit};

    \node[PALExampleMemory,app node,text width=11mm] (b-h) at (5.85,-1.62)
      {$h_t$\\memory};
    \node[PALExampleAction,app node,text width=12mm] (b-a) at (7.45,-2.72)
      {$A_t$\\arm};
    \node[PALExampleMemory,app node,text width=20mm] (b-k) at (9.20,-1.62)
      {$K_t=(h_t,A_t)$};
    \node[PALExampleEnv,app node,text width=16mm] (b-env) at (9.20,-3.60)
      {two-armed\\bandit};
    \node[PALExamplePercept,app node,text width=17mm] (b-s) at (11.15,-2.72)
      {$S_t$\\$(O_t,R_t,D_t)$};
    \node[PALExampleMemory,app node,text width=13mm] (b-hp) at (13.05,-1.62)
      {$h_{t+1}$\\memory};
    \node[PALExampleAction,app node,text width=15mm] (b-ap) at (14.75,-2.72)
      {$A_{t+1}$\\next arm};

    \draw[PALExampleArrow] (b-h) -- node[app label,above,sloped] {$\pi_\theta$} (b-a);
    \draw[PALExampleArrow] (b-h) -- (b-k);
    \draw[PALExampleFocus,draw=palUnlabelled]
      (b-a) to[bend right=20] node[midway,app label,below=-5pt,anchor=north west,
        text width=12mm,inner sep=0pt] {record} (b-k);
    \draw[PALExampleArrow] (b-a) -- (b-env);
    \draw[PALExampleArrow] (b-env) -- (b-s);
    \draw[PALExampleArrow] (b-k) -- node[app label,above] {$F_\theta$} (b-hp);
    \draw[PALExampleArrow] (b-s) -- (b-hp);
    \draw[PALExampleArrow] (b-hp) -- node[app label,above,sloped] {$\pi_\theta$} (b-ap);
  \end{tikzpicture}
  \endgroup
  \caption{Two examples in which actions feed back into the candidate-agent's memory.
    Row (a) shows a mobile robot whose commanded displacement updates both
    physical position and an internal position prediction $b_t$. Since the robot does not observe the environment, percepts are empty in this environment and information about actions may be communicated to the next memory state via a directed edge between them.  Row (b) shows a controller
    selecting an arm of a two-armed bandit.  The action record
    $K_t=(h_t,A_t)$ and feedback $S_t=(O_t,R_t,D_t)$, composed of observation values, a reward and a termination flag, jointly determine the
    next recurrent state $h_{t+1}$.}
  \label{fig:application-robot-bandit}
\end{figure}

In this section, we complement the examples in section \ref{sec:examples} to examine specific aspects of the structure of PAL models in practice. In particular,
 PAL models differ from previous accounts of percept-action loops 
 in that they allow for direct causal influence of actions on candidate-agent 
 memories, and of percepts on environment's memories. In figure 
 \ref{fig:application-robot-bandit}, we first look at the former case. 
 There, we present two applications where these influences help explain 
 actions. In (a), we represent an application based on \citet{kaelbling1998planning}.
 A robot in a partially observable environment maintains a belief 
 $b$ about its position, which it does not observe. Instead, actions 
 are used as feedback to update its future belief about its location. As we depict in Figure \ref{fig:application-robot-bandit}(a), a do-intervention could be performed on the action of the robot: for the belief to be appropriately updated, the next memory must be informed of this change, which is only possible if the action is a parent of the memory variable. Without this intervention, an alternative representation could omit the arrow from action to memory, and instead encode the action value directly into the previous memory.
 This case is also interesting to the extent that the 
action command can be distinguished from the displacement performed by the actuator. 
This separation helps us understand what a do-intervention on an action variable may 
mean: while the decision of the agent (the action command) is not coerced into a
 chosen value, its outcome on actuators can be changed externally.

Action-to-memory feedback can also represent behavior conditioned on previous actions, 
rather than belief updates. We show such an example, inspired from \citet{duan2016rl2} 
in Figure \ref{fig:application-robot-bandit}(b). A controller, implemented with a 
recurrent neural network, interacts with a two-armed bandit. Its actions consist in 
choosing one of the two arms, and in return, it receives an observation and a reward. 
In this specific case, the controller learns a policy that exactly alternates between 
the two arms, regardless of the percept it received. Therefore, it needs information 
about the last action in its memory to determine its next choice.

% Application figure: abstract human/chatbot scene and corresponding PAL network.
\begin{figure}[htbp]
  \centering
  \begingroup
  \begin{tikzpicture}[x=1cm,y=1cm,
      app panel/.style={draw=black!18,fill=black!1,rounded corners=3pt},
      app title/.style={font=\small\bfseries,anchor=west,text=black!80},
      app label/.style={font=\scriptsize,align=center,text=black!75},
      app node/.style={font=\scriptsize,minimum height=8mm,
        text width=15mm,align=center,inner sep=2pt}]
    \path[use as bounding box] (-0.1,-2.15) rectangle (15.7,3.25);
    \filldraw[app panel] (0,-2.0) rectangle (4.75,3.1);
    \filldraw[app panel] (5.05,-2.0) rectangle (16.,3.1);
    \node[app title] at (0.22,2.82) {Exchange with a chatbot};
    % \node[app title] at (5.27,2.82) {Corresponding PAL network};

    % Supplied abstract illustration.
    \node[inner sep=0pt] at (2.37,0.35)
      {\includegraphics[width=4.18cm]{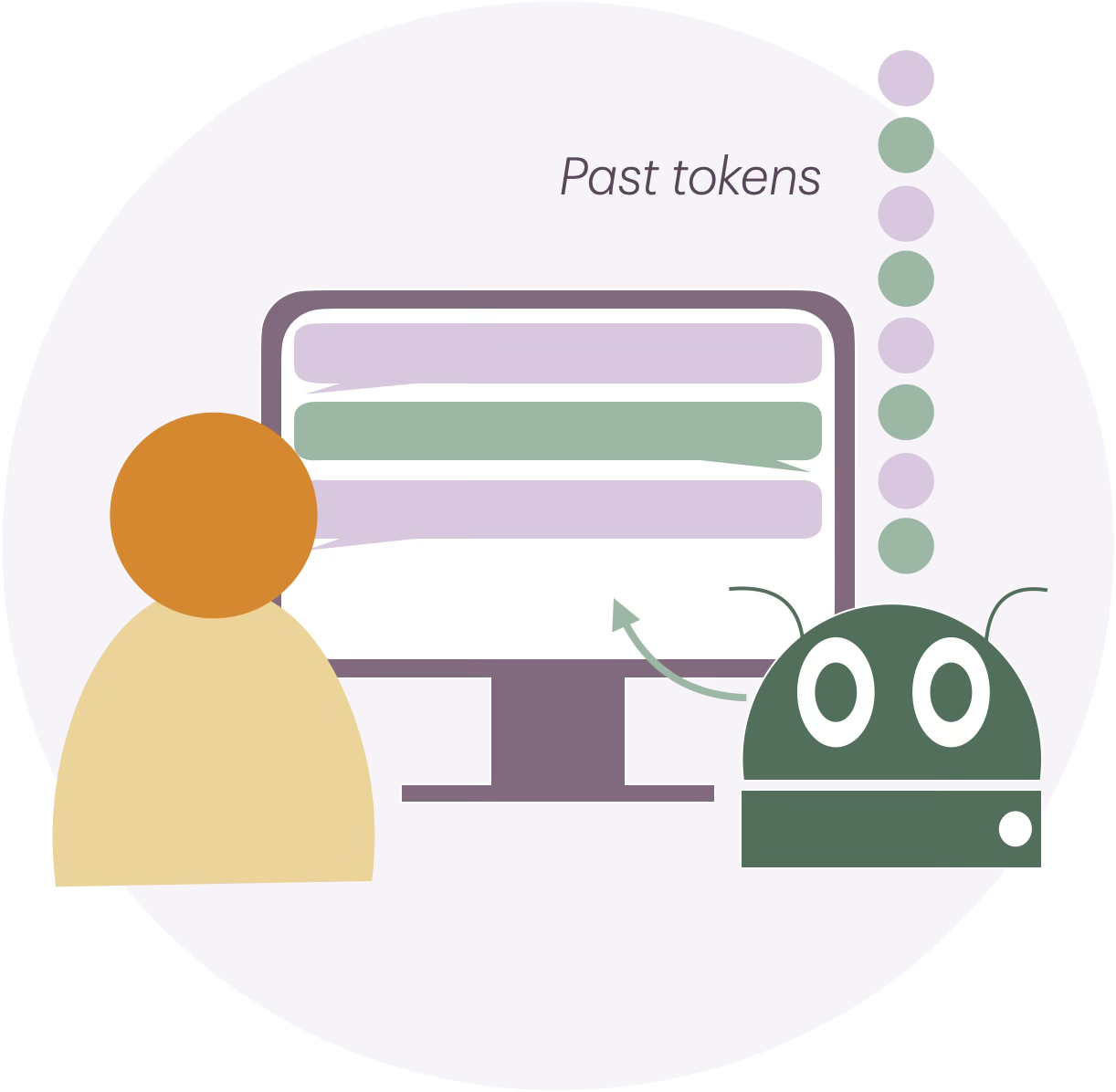}};

    % PAL network.
    \begin{scope}[xshift=0.3cm]
    \node[PALExampleMemory,app node,text width=13mm] (d-m) at (5.80,2.4)
      {$M_t$\\user state};
    \node[PALExampleAction,app node,text width=14mm] (d-a) at (7.30,0.62)
      {$A_t$\\prompt};
    \node[PALExampleEnv,app node,text width=15mm] (d-z) at (8.95,-1.2)
      {$Z_t$\\context};
    \node[PALExamplePercept,app node,text width=15mm] (d-s) at (10.60,0.62)
      {$S_{t+1}$\\reply sequence};
    \node[PALExampleMemory,app node,text width=18mm] (d-mp) at (12.35,2.4)
      {$M_{t+1}$\\received reply};
    \node[PALExampleEnv,app node,text width=22mm] (d-zp) at (12.35,-1.2)
      {$Z_{t+1}$\\updated context};
    \node[PALExampleAction,app node,text width=15mm] (d-ap) at (14.55,0.62)
      {$A_{t+1}$\\follow-up};

    \draw[PALExampleArrow] (d-m) -- (d-a);
    \draw[PALExampleArrow] (d-a) -- (d-z);
    \draw[PALExampleArrow] (d-z) -- (d-s);
    \draw[PALExampleArrow] (d-s) -- (d-mp);
    \draw[PALExampleArrow] (d-mp) -- (d-ap);
    \draw[PALExampleArrow] (d-z) -- (d-zp);
    \draw[PALExampleFocus,draw=palUnlabelled]
      (d-s) -- node[app label,above=4pt,sloped, anchor=center] {append} (d-zp);
    % \draw[PALExampleArrow] (d-zp) to[bend left=10] (d-ap);
    % \node[app label,text width=82mm] at (10.35,-1.55)
    %   {The emitted token is both perceived by the user and appended to the chatbot's context.};
    \end{scope}
  \end{tikzpicture}
  \endgroup
  \caption{A user interacting with an autoregressive chatbot.
    The user prompts the chatbot as actions and the chatbot generates a sequence of tokens to give its answer, based on this entire conversation history, encoded in its memory. Therefore, at each step, the current tokens are appended to the chatbot's memory to contextualize the next answers.}
  \label{fig:application-chatbot}
\end{figure}

Finally, we illustrate a case where edges from percepts to environment's memories are 
meaningful. We consider a scenario where a user or a controller, the candidate-agent, 
interacts with a chatbot that generates replies autoregressively 
\citep{vaswani2017attention}. Actions are messages sent by the user while percepts are 
sequences of tokens emitted by the chatbot. In order to generate its reply tokens, the
chatbot computes the probability of each token given all the preceding ones. Therefore, 
in this representation, generated tokens update the chatbot's context, yielding direct 
percept-to-environment-memory dependencies. This example also illustrates the modelled 
symmetry between candidate-agent and environment in our framework (see Proposition 
\ref{prop:candidate-agent-composition}). The roles of the user and of the chatbot can be 
reversed by selecting the chatbot's replies as actions to be explained, and the user's queries 
as percepts. This reversed picture also justifies the term candidate-agent, as attribution of 
agency to a chatbot remains a controversial question. To settle this question, we posit that 
additional properties need to be evaluated, which our framework does not provide but whose 
evaluation it can support.

\section[Proofs]{Proofs}
\subsection{Proof of Proposition \ref{prop:candidate-agent-composition} (Composition and modularity of candidate agents)}
\label{proof:prop_composition_agents}

Let $\mathcal{M}_X$ be the acyclic reference SCM of proposition
\ref{prop:candidate-agent-composition}. Let $I$ and $J$ be two sets of indices, such that $I
\subseteq \{1, \dots, r\}$, and $J \subseteq I$. Consider pairwise disjoint action subsets $A_1,
\dots, A_r$. We define $A_J = \cup_{a\in J} A_a$ and $M_J = \cup_{a\in J} M^a$.

We will show by induction on $k = |I\setminus J|$ that for all $I$, $J$ satisfying these conditions,
the proposition $\boldsymbol{P}(k)$ is true: \begin{equation}
\boldsymbol{P}(k):  ~\mathcal{P}_I^{X\cup M_J} = \mathcal{P}_J.
\end{equation}
In other words, marginalizing the memory variables that are not part of $M_J$ out of the model
$\mathcal{P}_I$ recovers the model with candidate-agents labeled by $J$.

For $k = 0$, we have $J = I$, the marginalization does not remove any variable from the model. It
follows immediately that:\begin{equation}
k=0 \implies \mathcal{P}_I^{X\cup M_J} = \mathcal{P}_I^{X\cup M_I} = \mathcal{P}_I = \mathcal{P}_J.
\end{equation}
Therefore, $\boldsymbol{P}(0)$ is true.

Next, let us evaluate $\boldsymbol{P}(k+1)$, assuming that $\boldsymbol{P}(k)$ is true for some
$k\geq 0$. Consider any two sets $I$ and $J$, such that $ J \subseteq I$ and $|I \setminus J| = k$.
Assuming that $\boldsymbol{P}(k)$ is true, it holds that $\mathcal{P}_I^{X\cup M_J} =
\mathcal{P}_J$. We add any candidate-agent $a \in \{1, \dots, r\} \setminus I$ to $I$, and consider
$I \cup \{a\}$, such that $|(I \cup \{a\}) \setminus J| = k+1$. We have $A_{I \cup \{a\}} = A_I \cup
A_a$ and $M_{I \cup \{a\}} = M_I \cup M^a$.

Further, since $\mathcal{N}_a$ is a candidate-agent, its structural mechanisms result from a
conservative memory-Markovian extension relative to $A_a$, as in definition
\ref{def:memory-markovian-extension}. Memory-Markovianity of the extension constrains the
parent-child relations as in equation \ref{eq:memory-markov-parents}. The definition of
$\mathcal{P}_{I \cup \{a\}}$ implies that all mechanisms that determine variables in $A_a \cup
M^{(a)}$ are those in $\mathcal{N}_a$, and the remaining mechanisms are those of $\mathcal{P}_I$,
none of the latter depending directly on $M^{(a)}$. Since memory-Markovian extensions do not
introduce cycles, $\mathcal{P}_{I\cup \{a\}}$ is acyclic. Therefore, by the conservativity property
of $\mathcal{N}_a$, substituting each memory in $M^{(a)}$ in the structural mechanisms that
define $A_a$ recovers the original structural mechanism in $\mathcal{P}_I$, and marginalizing $M^a$
does not affect the structural mechanisms on the memory variables or action variables of other
agents and $\mathcal{P}_{I\cup\{a\}}^{X\cup M_I} = \mathcal{P}_I$.

Together with the fact that $M_J \subseteq M_I$ and the induction hypothesis $\boldsymbol{P}(k)$,
this leads to:\begin{equation}
\mathcal{P}^{X\cup M_J}_{I\cup \{a\}} = (\mathcal{P}_{I\cup\{a\}}^{X\cup M_I})^{X\cup M_J}=
\mathcal{P}_I^{X\cup M_J} = \mathcal{P}_J,\end{equation}
where the first step comes from the associativity of marginalization. Therefore,
$\boldsymbol{P}(k+1)$ is also true if $\boldsymbol{P}(k)$ is true. Together with $\boldsymbol{P}(0)$
being true, $\boldsymbol{P}(k)$ is true for any $k\geq 0$.
Taking $J = \emptyset$ and $I = \{1, \dots , r\}$, we have $k = r$ and we recover the initial model:
\begin{equation}
\mathcal{P}^{X\cup M_J}_I = \mathcal{P}^{X}_I  = \mathcal{P}^{X}_\emptyset =\mathcal{M}_X,
\end{equation}
where in the first step, we appealed to the fact that $J$ does not contain any memory variable, then
we used the equation above and replaced $J$ with the empty set, and finally use the definition of
$\mathcal{P}_{\emptyset}^X$ in the last equality. This completes the proof of proposition 1.

\subsection{Canonical PAL graph}
\label{app:canonical-pal-graph}
The canonical PAL graph can be defined for reference nodes $Y$ with
order $Y_1\prec\cdots\prec Y_T$, containing alternating action
variables in $A_Y$ and non-action variables in $S_Y:=Y\setminus A_Y$.
Let $M_t$ and $Z_t$ be the agent and environment memory variables
that precede a reference variable $Y_t$ in the full memory placements.
Then, the canonical PAL graph
$G_\mathrm{can}=(V_\mathrm{can},E_\mathrm{can})$ in
\Cref{fig:canonical-agent-environment-pal} is defined by its sets
of nodes and edges:
\begin{align}
V_\mathrm{can} = &\{Y_t, M_t, Z_t ~|~ 1 \leq t \leq T\}
\label{eq:canonical-pal-vertices} \\
E_\mathrm{can} = &\bigcup_{t=1}^{T-1}\{M_t \rightarrow M_{t+1}, Z_t \rightarrow Z_{t+1}, Y_t
\rightarrow M_{t+1}, Y_t \rightarrow Z_{t+1}\}
\label{eq:canonical-pal-edges} \\
& \cup \{M_t \rightarrow Y_t ~|~Y_t \in A_Y\} \cup \{Z_t \rightarrow Y_t ~|~Y_t \in S_Y\}.\notag
\end{align}

\subsection{Proof of Theorem \ref{thm:canonical-pal-realization} (Canonical PAL realization)}\label{app:proof-canonical-pal-realization}

We start from an acyclic model $\mathcal{M}_X$ with a fixed causal ordering and a non-empty set of
action variables $A \subset X$.
The SCM $\mathcal{M}_Y$ is the corresponding action--non-action consecutive grouping with causal
ordering $Y_1 \prec Y_2 \prec \dots Y_T $, where each $Y_i$ is a vector. $\mathcal{M}_Y$ is also
acyclic, and successive block variables alternate between action variables and non-action variables
due to the consecutive grouping.  We call $Y^A$ and $Y^S$ the sets of all action and non-action
variables in the grouped SCM. We treat indices $\mathcal{T}=\{1, \dots, T\}$ that label each block
as time-indices.

This proof is constructive. We build two memory-Markovian extensions for the agent and the
environment respectively, and show two properties: (1) the combination of these two extensions is a
conservative extension of $\mathcal{M}_Y$, and (2) the resulting model is a canonical PAL model. The
proof will follow these steps:\begin{enumerate}
\item Define the memory extension for the candidate-agent;
\item Define the environment's memory extension;
\item Show that the combination of both extensions is conservative;
\item Show that the resulting extension is a PAL model (its graph is a subgraph of the PAL graph).
\end{enumerate}

 \textit{Extension for the action variables.} First, we construct an extension $\mathcal{M}_{Y\cup
 M}$ to model the action-generating process. In addition to $Y^A$, $\mathcal{M}_{Y\cup M}$ operates
 on memory variables $M = \{M_t\}_{t\in \mathcal{T}}$, such that each time index receives one memory
 variable, and at $t=1$, before the first observable, the memory variable is an empty vector, $M_1 =
 \emptyset$. These memory variables are designed to accumulate the whole history of observables
 prior to the current time index $t$. Formally, the parents of a memory variable $M_{t+1}$ are
 $pa_{\mathcal{N}_A}(M_{t+1}) = \{M_t, Y_t\}$, and each memory variable is the last memory variable
 appended with the last observable block:
 \begin{equation}
 M_{t+1} = \tilde f_{t+1}^{M} (M, Y) = \phi_{t+1}^A(pa_{\mathcal{N}_A}(M_{t+1})) = (M_t, Y_{t}).
 \end{equation}
The structural mechanisms that define the action variables in $\mathcal{M}_Y$ are re-explained via
the memory variables. For any action variable $Y_t \in Y^A$,  we have:\begin{align}
& pa_{\mathcal{N}_A}(Y_t^A) \subseteq \{M_{t}\} \\
& Y_t = \tilde f_{t}(M, E) = h_t(pa_{\mathcal{N}_A}(Y_t), E).
\end{align}
The resulting SCM is an extension of $\mathcal{M}_Y$:\begin{equation}
\mathcal M_{Y\cup M} = (Y \cup M, E, \tilde f \cup \tilde f^{M}, \mathbb{P}_E).\end{equation}
It admits a causal ordering $M_1 \prec Y_1 \prec M_2 \prec \dots\prec M_{T} \prec Y_T $. Therefore,
by definition \ref{def:memory-markovian-extension}, $\mathcal{M}_{Y\cup M}$ is memory-Markovian. By
definition \ref{def:candidate-agent}, the action variables $Y^A$ and memory variables in $M$,
together with the structural mechanisms that define them, constitute a candidate-agent
$\mathcal{N}_A$.

The last step of this construction is that of defining the form of each structural mechanism for
variables in $Y^A$ such that the extension is conservative. The structural mechanisms on variables
in $Y \setminus Y^A$ remain unchanged. We first notice that since the extension does not introduce
cycles, $\mathcal{M}_{Y\cup M}$ is solvable for every variable, including the memory variables
\citep{bongers2021foundations}. Therefore, the memory variables can be substituted by their solutions
in the structural mechanisms $\tilde f$ on $Y$, i.e. for each  $Y_t \in Y^A$, \begin{equation}
Y_t = \tilde f_{t}(\tilde f_{\rightarrow t}^{M} (Y), E)
\end{equation}
where $\tilde f^{M}_{\rightarrow t}$ is the result of recursively substituting every memory variable
up to $t$ by its structural mechanism in the expansion. It depends only on $Y$. Second, because for
each $t \in \mathcal{T}$, $M_t$ contains the full $Y$-history preceding $t$, there exists a mapping
$\pi_t$ that recovers the relevant values of the variables in the parent set for the
next observable $Y_{t} \in Y^A$:

\begin{equation}
    \pi_t : \boldsymbol{M}_{t} \to \boldsymbol{Y}_{pa_{\mathcal{M}_Y}(Y_{t})},
\end{equation}
where $\boldsymbol{M}_t$ is the state space for the memory variable $M_t$ and
$\boldsymbol{Y}_{pa_{\mathcal{M}_Y}(Y_{t})}$ is the cartesian product of the state spaces of the
reference variables in the parent set of $Y_t$.
For each $t\in \mathcal{T}$, we impose:
\begin{equation}\label{eq: f_t form actions}
\tilde f_t(M, E) = f_t (\pi_t( M), E).
\end{equation}

After this definition, it becomes straightforward to find the structural mechanisms on $Y^A$ in the
marginalized model $\mathcal{M}_{Y \cup M}^Y$:\begin{align}
\forall Y_t \in Y^A: ~ Y_t &= \tilde f_t(M, E) \notag \\
&= f_t(\pi_t(M), E) \notag \\
&= f_t(pa_{\mathcal{M}_Y}(Y_t), E).
    \end{align}
The structural mechanisms on $Y_t \not \in Y^A$ are identical in $\mathcal{M}_Y$ and $\mathcal{M}_{Y
\cup M}$. Therefore, we conclude that $\mathcal{M}_{Y \cup M}^{Y} = \mathcal{M}_Y$ and that the
extension $\mathcal{M}_{Y \cup M}$ is conservative.

\textit{Extension for the non-action variables.} Following the insight from
\citet{abel_plasticity_2025} that an environment and an agent can be treated as mirroring structures,
we construct the generating process for variables in $Y^S = Y \setminus Y^A$ on a separate set of
memory variables $Z = \{Z_t\}_{t\in \mathcal{T}}$ in the same way as for the action variables in
$Y^A$. We obtain another candidate-agent $\mathcal{N}_S$ composed of the non-action variables $Y^S$,
the environment-memory variables $Z$ and the structural mechanisms that define them, $ f \cup \tilde
f^Z$. The resulting SCM $\mathcal{M}_{Y\cup Z}$ is a memory-Markovian, conservative extension of
$\mathcal{M}_Y$. Importantly, by construction, the sets of memory variables for the action and
non-action--generating processes are disjoint: $M \cap Z = \emptyset$.

\textit{The extension $\mathcal{M}_{Y\cup M \cup Z}$ is again conservative.} As noticed above, we
can treat both $\mathcal N_A$ and $\mathcal N_{S}$ as candidate-agents, operating on the pairwise
disjoint sets of variables $Y^A$ and $Y^S$. Let $J = \{1,2\}$, with $A_1 = Y^A$ and $A_2 = Y^S$, and
$M_J = M \cup Z$ and corresponding candidate-agents $\mathcal N_A$ and $\mathcal{N}_S$. By
Proposition \ref{prop:candidate-agent-composition}, the resulting model $\mathcal P_J =
\mathcal{M}_{Y \cup M \cup Z}$ is a conservative extension of $\mathcal{M}_Y$:\begin{equation}
\mathcal{M}_{Y \cup M \cup Z}^Y = \mathcal{M}_Y.
 \end{equation}

\textit{$\mathcal{M}_{Y\cup M \cup Z}$ is a canonical PAL model.} Let us assume that for some time
index $t \in \mathcal{T}$, $Y_t \in Y^A$. The canonical PAL graph for variables $Y \cup M \cup Z$ is
the graph $G = (Y \cup M \cup Z, E)$. The corresponding set of edges is:
\begin{align}
E = \{&M_t \rightarrow M_{t+1}, Z_t \rightarrow Z_{t+1}, Y_t \rightarrow M_{t+1}, Y_t \rightarrow
Z_{t+1}\}_{t\in \{1, \dots T-1\}} \notag \\
&\cup\{M_t \rightarrow Y_{t} | Y_t \in Y^A\}_{t\in \mathcal T}\notag \\
&\cup \{Z_t \rightarrow Y_t| Y_t \in Y^S\}_{t\in \mathcal T}.
\end{align}

By construction of $\mathcal M_{Y \cup M \cup Z}$, the model has the following parenthood relations:
\begin{align}
\forall t\in\{1, \dots T-1\}: ~& pa_{\mathcal M_{X \cup M \cup Z}} (M_{t+1} )  = \{M_t, Y_t\} \\
~& pa_{\mathcal M_{X \cup M \cup Z}} (Z_{t+1} )  = \{Z_t, Y_t\} \\
t=1: ~&  pa_{\mathcal M_{X \cup M \cup Z}} (M_{1} )  = \emptyset \\
~&  pa_{\mathcal M_{X \cup M \cup Z}} (Z_{1} )  = \emptyset \\
\forall t\in{\mathcal T}: ~&pa_{\mathcal M_{X \cup M \cup Z}}(Y_t)\subseteq \begin{cases}
\{M_t\}, ~\mathrm{if} ~Y_t \in Y^A,\\
\{Z_t\}, ~\mathrm{if} ~Y_t \in Y^{S}.\\
\end{cases}
\end{align}
The causal graph for $\mathcal M_{Y \cup M \cup Z}$ is therefore $G_\mathcal{M} = (Y \cup M \cup Z,
E_\mathcal{M})$, where a directed edge is drawn for every parent-child relation:\begin{align}
E_\mathcal{M} \subseteq \{&M_t \rightarrow M_{t+1}, Z_t \rightarrow Z_{t+1}, Y_t \rightarrow
M_{t+1}, Y_t \rightarrow Z_{t+1}\}_{t\in \{1, \dots T-1\}} \notag \\
&\cup\{M_t \rightarrow Y_{t} | Y_t \in Y^A\}_{t\in \mathcal T}\notag \\
&\cup \{Z_t \rightarrow Y_t| Y_t \in Y^S\}_{t\in \mathcal T}.
\end{align}
Therefore, $E_\mathcal{M} \subseteq E$, and by definition \ref{def:canonical-pal-model}, the
extension $\mathcal{M}_{Y \cup M \cup Z}$ of $\mathcal{M}_Y$ is a canonical PAL model.

\subsection{{Proof of Proposition \ref{prop:memory-placement-consistency}} (Compatibility with memory
marginalization)} \label{app:proof-compatibility-memory-placements}

\begin{proof}
Let us call $J = (K_M \setminus R_M, K_Z \setminus R_Z)$ the memory-placements that are not shared between $K$ and $R$, and
$L_J = M_{J_M} \cup Z_{J_Z}$ the associated memory variables, that separate into candidate-agent and
environment memory variables: $M_{J_M} = M_{K_M} \setminus M_{R_M}$ and $Z_{J_Z} = Z_{K_Z} \setminus
Z_{R_Z}$.

The goal of this proof is to show that the map from the class of models
$\mathcal{C}_K(\mathcal{M}_X)$ to the class $\mathcal{C}_R(\mathcal{M}_X)$ resulting from
marginalizing out variables in $L_J$ is surjective.

\textit{We first show that $\forall \mathcal N \in \mathcal{C}_K(\mathcal M_X),~ \mathcal{N}^{X\cup
L_R} \in \mathcal{C}_R(\mathcal{M}_X)$.} By construction, models in $\mathcal{C}_K(\mathcal{M}_X)$
are conservative extensions of $\mathcal{M}_X$, and by the associativity property of marginalization
\citep[Proposition 5.4]{bongers2021foundations}, we have:
\begin{equation}
\mathcal{M}_X = \mathcal{N}^X = (\mathcal{N}^{X\cup L_R})^X,
\end{equation}
where in the last step, we first marginalized out $L_J$, and then $L_R$, since $L_K = L_R \cup L_J$
by construction. Therefore, the model that results from the marginalization of $L_J$ in $\mathcal N$
is still a conservative extension of $\mathcal{M}_X$.

Second, we check that the resulting model is memory-Markovian for $A$ at memory-placement $R_M$ (and
similarly for $S$ at memory-placement $R_Z$).

Let $A\subseteq X$ be the set of action variables. Since $R\subseteq K$, marginalization preserves
the ordering $\prec_K$ on the variables that remain in $L_R$ and $X$, yielding the new ordering
$\prec_R$. Next, let us consider a variable $V \in A \cup M_{R_M}$ associated with action variables
and the generating process for actions, and call $M_j \in M_{R_M}$ the most recent memory variable
before $V$. Because by definition, $\mathcal{N} \in \mathcal{C}_K$ is memory-Markovian, the parents
of $V$ in $\mathcal{N}$ are:\begin{equation}
    pa_{\mathcal{N}}(V)\subseteq \{M_l\} \cup \{X_i~|~M_l \prec_K X_i \prec_K V\}
\end{equation}
where $M_l$ is the most recent memory variable in $M_{K_M}$ before $V$. If $M_l \in M_{R_M}$, then
$M_j =M_l$, and the parenthood condition for memory-Markovianity is fulfilled. Otherwise, the causal
ordering imposes $M_j \prec_K M_l$. In this case, implementing the marginalization of variables in
$M_{J_M}$ recursively replaces any memory variable $M_{l'} \in M_{J_M}$, such that $M_j \prec_K
M_{l'} \prec_K M_{l}$, including $M_l$, by its structural equation, until $M_j$ is reached.
Recursive replacement removes the dependence on such $M_{l'}$-variables, and can introduce
dependence only on the retained memory $M_j$ and on reference variables lying between $M_j$ and $V$,
i.e. $\{X_{i'} ~|~M_j \prec_K X_{i'} \prec_K M_l\}$. Furthermore, by definition of the
memory-Markovian process for action variables, $V$ has no parents in $Z_{K_Z}$. Therefore, taking
into account that the causal ordering associated with $K$ is preserved on the remaining variables,
the final parent set of $V$ is:
\begin{equation}
    pa_{\mathcal{N}^{X\cup L_{R} }}(V) \subseteq \{M_j\} \cup \{X_i ~|~ M_j \prec_R X_i \prec_R V\}.
\end{equation}

If no retained memory variable in $M_{R_M}$ preceded $V$, then $pa_{\mathcal{N}^{X\cup L_{R} }}(V)
\subseteq \{X_i ~|X_i \prec_R V\}$. The same argument also holds for non-action variables and
memory-variables in $Z_{R_Z}$. We conclude that $\mathcal{N}^{X\cup L_R}$ is a conservative
memory-Markovian extension of $\mathcal{M}_X$, and therefore, $\mathcal{N}^{X\cup L_R} \in
\mathcal{C}_R(\mathcal{M}_X)$.

\textit{The second step involves proving that each model $\mathcal{L} \in \mathcal{C}_R$ can be
obtained as $\mathcal{N}^{X\cup L_R}$ for some model $\mathcal{N} \in \mathcal{C}_K$.} To this end,
we add memory variables $M_{J_M}$ (and $Z_{J_Z}$) at placements $J_M$ (and $J_Z$) to $\mathcal{L}$
and define the new structural mechanisms in the extension. We first do so for action and
agent-memory variables.

We start by defining every new agent-memory variable $M\in M_{J_M}$ as a tuple containing the
preceding memory state and causally relevant reference variables:
\begin{equation}
    M  = \begin{cases}
    (M_r, X(M_r:M)), &~\mathrm{if }~\exists M_r\in M_{K_M}, M_r \prec_K M,\\
    X(:M), &~\mathrm{otherwise },
    \end{cases}
\end{equation}
  where $M_r$ is the latest agent-memory variable before $M$ in $\prec_K$. We denote $X(M_r:M)$ the
  vector of reference variables contained between $M_r$ and $M$ in $\prec_K$, and $X(:M)$ the vector
  of reference variables until $M$.

  Next, we redefine the structural equations on each variable $V \in A\cup M_{R_M}$ previously
  defined by $V = g_V(pa_\mathcal{L}(V), E)$ in model $\mathcal{L}$, with $E_V$ the corresponding
  exogenous variable:
  \begin{equation}
      V := f_V(pa_\mathcal{N}(V), E).
  \end{equation}
  We distinguish different cases:
  \begin{enumerate}
  \item If $\exists M_r \in M_{R_M}$ such that $M_r$ is the latest agent-memory variable before $V$
  in $\prec_K$, then we set $f_V = g_V$, as no new variable was introduced between $V$ and its
  parents in $\mathcal{L}$;
  \item Similarly, if $\not \exists M_k \in M_{K_M}$ before $V$ in $\prec_K$, then we can also set
  $f_V = g_V$.
  \item Finally, if the latest agent-memory variable $M_k$ before $V$ belongs to $M_{J_M}$, we
  introduce the function $\phi_V$ that maps the value of the memory variable $M_k$ to the value of
  the remaining variables in the set of parents of $V$, $pa_\mathcal{L}(V) \setminus X(M_k:V)$, such
  that for all values $m_k, x(M_k:V), e$ of variables $M_k, X(M_k:V), E$, it
  holds:\begin{equation}
      f_V(m_k, x(M_k:V), e) = g_V(\phi_V(m_k), x(M_k:V), e).
  \end{equation}\end{enumerate}
Thanks to the decoding functions $\{\phi_V\}$, the recursive substitution of every agent-memory
variable $M\in M_{J_M}$ by its structural equation recovers the original structural mechanism on
$V$, making the transformation conservative. Note that the retained memory variables have the same
state space throughout the construction. Furthermore, the parent sets for any variable $V \in A\cup
M_{K_M}$ is now defined by:\begin{equation}
pa_\mathcal{N}(V) \subseteq \begin{cases}
    \{M_r\} \cup \{X_i ~|~M_r \prec_K X_i \prec_K V\}, &\mathrm{if } ~\exists M_r\in M_{K_M} , ~M_r
    \prec_K V,\\
    \{X_i ~|~ X_i \prec_K V\}, &\mathrm{otherwise.}
\end{cases}
\end{equation}
Therefore, the extension that results from introducing agent-memory variables $M_{J_M}$ is
memory-Markovian.

We implement the same procedure on non-action variables and environment-memory variables $Z_{J_Z}$.
We note that by this construction, agent-memory variables are not causal parents of any non-action
variable. Similarly, environment-memory variables are not parents of action variables. Therefore,
agent's and environment's sets of memory variables do not interact and combining both conservative
extensions is again a conservative extension of $\mathcal{L}$, and by transitivity of
$\mathcal{M}_X$. We conclude that $\mathcal{N}^{X} = \mathcal{M}_X$, and that $\mathcal{N} \in
\mathcal{C}_K(\mathcal{M}_X)$. This concludes the proof of proposition 2.
\end{proof}

\subsection{Proof of Theorem \ref{thm:necessity-PAL-paths} (Necessity of PAL causal paths)}\label{app:proof_necessity_causal_paths}

Let $\mathcal{M}_X$ be an acyclic reference SCM as in Theorem \ref{thm:necessity-PAL-paths}, with
$A\subsetneq X$ a non-empty set of actions.
Let $\mathcal{N} \in \mathcal{C}_K(\mathcal{M}_X)$ be a PAL realization over memory variables $L_K =
M \cup Z$ for any memory placement $\boldsymbol{K}=(\boldsymbol{K}_M, \boldsymbol{K}_Z)$, with
causal graph $G_\mathcal{N}$ and ordering $\prec_{\boldsymbol{K}}$. By definition of
$\mathcal{C}_K(\mathcal{M}_X)$, $\mathcal{N}$ is a conservative, memory-Markovian extension of
$\mathcal{M}_X$: $\mathcal{N}^X = \mathcal{M}_X$.

Choose a variable $X_i\in X$ such that $X_i \in pa_{\mathcal{M}_X}(X_j)$, for some $X_j \in X$. Let
$H \in \{M, Z\}$ be the family of memory variables that generates $X_j$.

First, we establish that a path must exist between $X_i$ and $X_j$ based on marginalization and the
conservativity constraints. The structural mechanism that defines $X_j$ in $\mathcal{N}^X$ is
obtained by recursively replacing every variable in $L_K$ by its structural mechanism in the
structural mechanism that defines $X_j$ in $\mathcal{N}$. Because $X_i \in pa_{\mathcal{M}_X}(X_j)$
and $\mathcal{N}^X = \mathcal{M}_X$, the marginalized mechanism retains a nontrivial structural
dependence on $X_i$.

This dependency is conveyed by a path from $X_i$ to $X_j$ in $G_\mathcal{N}$ that must be entirely
supported by memory variables in $L_K$. If such a path did not exist in $G_\mathcal{N}$,
marginalization would not introduce $X_i$ in the structural mechanism for $X_j$.

Second, we characterize the memory variables allowed in the path. Looking closer at the architecture
of $\mathcal{N}$, it is composed of two conservative, memory-Markovian extensions with respect to
two disjoint sets of variables, $A$ and $X\setminus A$. Therefore, the only allowed memory variables
in the structural mechanism for $X_j$ belong to the family $H$ that generates it. Similarly, the
only memory variables allowed to have a direct influence on a memory variable $H_k\in H$ again
belong to $H$. Consequently, all intermediate memory variables in the path between $X_i$ and $X_j$
belong to $H$.

Third, the extended ordering $\prec_K$ and the memory-Markovianity property shape intermediate
structural mechanisms. Let us consider the ordering\begin{equation}
X_i \prec_K H_{k_1} \prec_K \dots \prec_K H_{k_r} \prec_K X_j.
\end{equation}
If $r=0$, then no valid memory variable in $H$ lies between $X_i$ and $X_j$. Therefore, none may enter the structural mechanism for $X_j$, and the
path is the edge $X_i \rightarrow X_j$.

If $r\geq 1$, memory-Markovianity constrains structural mechanisms in the candidate-agent and the
environment. In particular, starting from $X_j$, the path can be reconstructed backwards.
Memory-Markovianity in definition \ref{def:memory-markovian-extension-generalized} allows an edge
from the last memory variable in $H$ to $X_j$, which is $H_{k_r} \rightarrow X_j$. Further, it
forbids the edge $X_i \rightarrow X_j$ because $X_i \prec_K H_{k_r}$. Therefore, $H_{k_r}
\rightarrow X_j$ is the last edge of the path.

If $r > 1$, the same process must be applied recursively to each intermediate memory variable in
$H$. The only memory-variable $H_{k_r}$ can depend on is $H_{k_{r-1}}$. This means that the edge
$H_{k_{r-1}}\rightarrow H_{k_r} $ must precede $H_{k_r} \rightarrow X_j$ in the path. Applying this
condition recursively, the path contains every edge
\begin{equation}
H_{k_{q-1}} \rightarrow H_{k_q}, ~q\in\{2, \dots, r\}.
\end{equation}
Finally, instead of depending on the previous memory variable in $H$, memory-Markovianity allows
that $H_{k_1}$ depends on $X_i$ because there are no intermediate memory variables in $H$ between
them. Therefore, the last  edge in the path $X_i \rightarrow H_{k_1}$.

We conclude that as a result of the conservativity and memory-Markovianity conditions, it holds
that:
\begin{equation}
X_i \in pa_{\mathcal{M}_X}(X_j) \implies X_i \rightarrow H_{k_1} \rightarrow \dots \rightarrow
H_{k_r} \rightarrow X_j \in G_\mathcal{N},
\end{equation}
and it contains all memory variables in $H$ that are between $X_i$ and $X_j$ in $\prec_K$. If it
were not the case, the path would violate the memory-Markovianity condition.

\subsection{Proof of Corollary \ref{cor:complete-pal-graph} (Complete PAL graph)}

Let $X_1 \prec \dots X_m$ be a causal ordering on binary endogenous variables in $X$, with action
set $A\subseteq X$.

We construct a reference SCM $\mathcal{M}_X$ such that each $X_i \in X$ is defined as the parity of
all endogenous variables that precede it, modulated by some independent binary exogenous variable
$E_{X_i}$:
\begin{equation}
X_i = X_1 \oplus X_2 \oplus \dots \oplus X_{i-1} \oplus E_{X_i},
\end{equation}
where $E_{X_i} \sim Bern(1/2)$, and $X_1 = E_{X_1}$.
For every $X_i$, the parent set in $\mathcal{M}_X$ is therefore:\begin{equation}
pa_{\mathcal{M}_X} (X_i) = \{X_j ~|~X_j \prec X_i\}.
\end{equation}
For any $X_j \in pa_{\mathcal{M}_X}(X_i)$ and any memory placement $K$, theorem
\ref{thm:necessity-PAL-paths} asserts that there exists a path\begin{equation}
X_j \longrightarrow H_{k_1} \longrightarrow \dots \longrightarrow H_{k_r} \longrightarrow X_i
\end{equation}
in the causal graph of any extension $\mathcal{N} \in \mathcal{C}_K(\mathcal{M}_X)$, where $H$ is
the memory family that generates $X_i$ and the path contains all memory variables in $H$ that are
ordered between $X_j$ and $X_i$ in the causal ordering associated to memory placement $K$. By
construction, this holds for any $X_i \in X$, and any $X_j \prec X_i$. We conclude that for any pair
of indices $i, j$ such that\begin{equation}
1 \leq j < i \leq m,\end{equation}
there is a path from $X_j$ to $X_i$ that contains all intervening memory variables of the memory
family that generates $X_i$.

\subsection{Proof of Corollary \ref{cor:pal-necessary-independencies} (Necessary conditional independencies)}
\label{app:proof-necessary-conditional-independencies}

Let $\mathcal{N}$ be an SCM on variables $V = Y \cup L_K$ such that $\mathcal{N}\in
\mathcal{C}_K(\mathcal{M}_Y)$ and such that the distribution of the exogenous variables $E =
\{E_{v}~|~ v\in V\}$ factorizes as $\mathbb{P}_E = \prod_{v\in V} \mathbb{P}_{E_v}$. By proposition
\ref{prop:memory-placement-consistency}, $\mathcal{N}$ is obtained by marginalizing out the memory
variables that are not retained in memory placement $K$ out of a model with full memory placement,
corresponding to a canonical PAL model.

Let $G_\mathcal{N}$ be the causal graph for the SCM $\mathcal{N}$. $G$ is the causal graph obtained
from marginalizing out memory variables that are not retained by $K$ in the canonical PAL graph.
$G_\mathcal{N}$ and $G$ have the same set of vertices: $X \cup L_K$. The new edges in $G$ arise only
along directed paths that went through the marginalized variables. Since the causal graph for the
model with full memory placement is a subgraph of the canonical PAL graph, the causal graph of its
marginal over memory placements $K$ is a subgraph of the canonical PAL graph after marginalization
(see proposition 5.11 in \citet{bongers2021foundations}). Therefore, $G_\mathcal{N}$ is a subgraph of
$G$: \begin{equation}
G_\mathcal{N}\subseteq G.
\end{equation}
We then use lemma 2.3 in \citet{bouckaert_chain_1998}, that stipulates that any graphical
independence in a graph $G$ also holds in a graph $G' \subseteq G$. Therefore, for three pairwise
disjoint subsets of nodes $A,B,C \subseteq V$, it holds that:\begin{equation}
A\perp_dB~|~C ~\mathrm{ in }~G \implies A\perp_dB~|~C ~\mathrm{ in }~G_\mathcal{N}.
\end{equation}
Finally, since $G_\mathcal{N}$ is a causal graph for the SCM $\mathcal{N}$ and the exogenous
variables are all independent, the observational distribution that arises from its structural
mechanisms satisfies the global Markov property with respect to $G_\mathcal{N}$. It follows that
d-separation in the causal graph implies conditional independence in the distribution:
\begin{equation}
    A \perp_d B ~|~C \implies A \perp B ~|~C.
\end{equation}

\subsection{Proof of Corollary \ref{cor:pal-markov-blanket} (Markov blankets for memory histories)}
\label{app:proof-markob-blanket-history}

To prove the conditional independence of the two memories $M_{1:t}= (M_1, \dots, M_t)$ and
$Z_{1:t}=(Z_1, \dots, Z_t)$ up to time index $t\in\mathcal{T}$, given the observables $X_{1:t} =
(X_1, \dots, X_t)$ and under any intervention $\iota$ on $X \cup M \cup Z$, we will show that there
exists no undirected path between $M_{1:t}$ and $Z_{1:t}$ in the corresponding moral ancestral graph
restricted to $M_{1:t} \cup Z_{1:t}$ \citep{lauritzen_independence_1990}.

For any SCM with causal graph $G$, we denote $\tilde G$ the causal graph augmented with the
exogenous variables of the model. Let $\tilde G^*_{PAL}$ be the maximal PAL graph on $X \cup M \cup
Z\cup E$, $\tilde G_{PAL}$ an arbitrary PAL graph on the same set of nodes, and $\tilde
G^\iota_\mathrm{PAL}$ the graph that results from pruning, in $\tilde G_\mathrm{PAL}$, all edges
pointing at the nodes intervened upon in $\iota$. Then, we have:\begin{equation}
\tilde G^\iota_\mathrm{PAL} \subseteq \tilde G_\mathrm{PAL} \subseteq \tilde G^*_\mathrm{PAL}.
\end{equation}
By lemma 2.3 in \citet{bouckaert_chain_1998}, any graphical conditional independence relation in
$\tilde G^*_\mathrm{PAL}$ also holds for its subgraphs $\tilde G_\mathrm{PAL}$ and $\tilde
G_{PAL}^\iota$. Therefore, it suffices to show the conditional independence property on the maximal
PAL graph.

Let us consider that the PAL model associated with the PAL graph $\tilde G^*_\mathrm{PAL}$ has
exogenous variables $E = (E_M,E_Z)$, that the corresponding distribution factorizes as $\mathbb P_E
= \mathbb P_{E_M} \otimes \mathbb P_{E_Z}$, and that $E_M$ can only influence variables in $X^A \cup
M$, while $E_Z$ can only influence variables in $X^S \cup Z$. In other words, $E_M \perp E_Z$. Then,
for any time-index $t \in \{1, \dots , T\}$, we call $mor(\tilde G^*_\mathrm{PAL}[V_{1:t}])$ the
moral ancestral graph of $\tilde G^*_\mathrm{PAL}$ with respect to a subset of nodes $V_{1:t} =
X_{1:t} \cup M_{1:t} \cup Z_{1:t}$. In particular, since variables in $\tilde G^*_\mathrm{PAL}$
admit the causal ordering $M_1 \prec Z_1 \prec X_1 \prec \dots \prec M_T \prec Z_T \prec X_T$, the
set of ancestors for $V_{1:t}$ is $V_{1:t}$ together with a subset $E[V_{1:t}] =
(E_M[V_{1:t}],E_Z[V_{1:t}])$ of the exogenous variables. These variables are the nodes of
$mor(\tilde G^*_\mathrm{PAL}[V_{1:t}])$. The set of edges is:
\begin{align}
    \mathcal{E}[V_{1:t}] \subseteq ~
            &\{M_\tau - M_{\tau +1},~ Z_\tau - Z_{\tau +1}\}_{\tau \in \{1, \dots , t-1\} }\notag \\
            &\cup \{X_\tau - M_{\tau +1},~ X_\tau - Z_{\tau +1}, M_\tau - X_{\tau}, Z_\tau -
            X_\tau\}_{\tau \in \{1, \dots , t-1\} }\notag \\
            & \cup \{M_t - X_t|X_t \in X^A\} \cup \{Z_t - X_t|X_t \in X^S\} \notag \\
            & \cup \mathcal{E}(E_M[V_{1:t}], M_{1:t} \cup X_{1:t}) \cup \mathcal{E}(E_Z[V_{1:t}],
            Z_{1:t} \cup X_{1:t})
            \end{align}
where in the second line, moralization adds edges $M_\tau - X_{\tau}$ for all $\tau \in \{1, \dots,
t-1\}$ when $X_\tau \in X^S$ because $M_\tau$ and $X_\tau$ are both parents of $M_{\tau+1}$. The
same applies for edges $Z_\tau - X_\tau$ when $X_\tau \in X^A$. No additional edge is added for the
last time-index $t$ of the slice. In the last line, we used the notation $\mathcal{E}(A,B)$ to
describe a set of undirected edges between variables in $A$ and variables in $B$.

After restricting the graph to $M_{1:t} \cup Z_{1:t}$ and the corresponding exogenous variables
$E[V_{1:t}]$, the remaining edges are:
\begin{align}
 (\mathcal{E}[V_{1:t}])^{M\cup Z} \subseteq
            & \{M_\tau - M_{\tau +1},~ Z_\tau - Z_{\tau +1}\}_{\tau \in \{1, \dots , t-1\} }\\
            & \cup \mathcal{E}(E_M[V_{1:t}], M_{1:t}) \cup \mathcal{E}(E_Z[V_{1:t}], Z_{1:t})\notag
\end{align}
where all edges incident to $X$ have been deleted. $mor(\tilde G^*_\mathrm{PAL}[V_{1:t}])$
restricted to $M_{1:t}\cup Z_{1:t}$ is composed of two disconnected subgraphs on $M_{1:t}\cup
E_M[V_{1:t}]$ variables and $Z_{1:t}\cup E_Z[V_{1:t}]$ variables respectively. Therefore, all
undirected paths between $M_{1:t}$ and $Z_{1:t}$ have been removed and the two sets of memory
variables are d-separated by $X_{1:t}$:
\begin{equation}
M_{1:t}\perp_d Z_{1:t} ~|~X_{1:t}.
\end{equation}
By the Markov property, the conditional independence also holds at the level of distributions in the
corresponding SCM:
\begin{equation}
\forall t\in \{1, \dots, T\}, ~M_{1:t}\perp Z_{1:t} ~|~X_{1:t}.
\end{equation}
By lemma 2.3 in \citet{bouckaert_chain_1998}, this property holds for any PAL model described by a
graph $G_\mathrm{PAL} \subseteq G^*_\mathrm{PAL}$. Similarly, since for any intervention $\iota$ on
the endogenous variables, the graph $G^\iota_\mathrm{PAL} \subseteq G_\mathrm{PAL} \subseteq
G^*_\mathrm{PAL}$ and interventions do not create dependencies between the sets of exogenous
variables, the conditional independence also holds in the intervened SCM.

\end{document}